\documentclass{article} %
\usepackage{iclr2027_conference,times}

\usepackage{amsmath,amsfonts,bm}

\def\eqref#1{equation~\ref{#1}}

\def\1{\bm{1}}

\DeclareMathAlphabet{\mathsfit}{\encodingdefault}{\sfdefault}{m}{sl}
\SetMathAlphabet{\mathsfit}{bold}{\encodingdefault}{\sfdefault}{bx}{n}

\usepackage{hyperref}       %
\usepackage{url}            %
\usepackage{graphicx}
\usepackage{svg}
\usepackage{multirow}
\usepackage{makecell}
\usepackage{subcaption}
\usepackage{algorithm}
\usepackage{algorithmic}
\usepackage{amsmath}
\usepackage{amssymb}
\usepackage{mathtools}
\usepackage{amsthm}
\usepackage[capitalize,noabbrev]{cleveref}
\usepackage{comment}
\usepackage[utf8]{inputenc} %
\usepackage[T1]{fontenc}    %
\usepackage{booktabs}       %
\usepackage{amsfonts}       %
\usepackage{nicefrac}       %
\usepackage{microtype}      %
\usepackage[dvipsnames]{xcolor} %

\theoremstyle{plain}
\newtheorem{theorem}{Theorem}[section]
\newtheorem{proposition}[theorem]{Proposition}
\newtheorem{lemma}[theorem]{Lemma}
\newtheorem{corollary}[theorem]{Corollary}
\theoremstyle{definition}
\newtheorem{definition}[theorem]{Definition}
\newtheorem{assumption}[theorem]{Assumption}
\theoremstyle{remark}
\newtheorem{remark}[theorem]{Remark}

\theoremstyle{plain}
\newtheorem{maintheorem}{Theorem}

\theoremstyle{definition}
\newtheorem{maindefinition}[maintheorem]{Definition}
\newtheorem{mainassumption}[maintheorem]{Assumption}

\title{Layer-wise Adaptive Gradient Compression with Generalized Error Estimation}

\author{%
  \begin{minipage}[t]{\dimexpr\textwidth-2\tabcolsep\relax}
  \centering
  Adrian Duric$^{1,2,3}$ \ Preben Nicholai Castberg$^{1}$ \ Oskar Høgberg Simensen$^{1}$ \ Ola Karlstad$^{1}$ \\
  Kristoffer Knutsen Wickstrøm$^{4}$ \quad Christina Runkel$^{1,2,3}$ \quad Ali Ramezani-Kebrya$^{1,2,3}$ \\[\baselineskip]
  \normalfont
  $^{1}$University of Oslo, $^{2}$Integreat -- Norwegian Centre for Knowledge-driven Machine Learning, \\
  $^{3}$TRUST -- Norwegian Centre for Trustworthy AI, $^{4}$UiT The Arctic University of Norway \\[\baselineskip]
  \texttt{\{adriandu,ali\}@uio.no}
  \end{minipage}
}

\iclrfinalcopy %

\newcommand{\lgreco}{L-GreCo}
\newcommand{\psgd}{PowerSGD}

\newcommand{\rneighteen}{ResNet18}
\newcommand{\rnfifty}{ResNet50}

\newcommand{\txl}{Transformer-XL}

\newcommand{\cifar}{CIFAR-100}
\newcommand{\imagenet}{ImageNet}
\newcommand{\wikitext}{Wikitext-103}

\newcommand{\AlgName}{GenComp}
\newcommand{\AlgNameFull}{Generalized gradient compression}
\newcommand{\AlgNameFullCapitalized}{Generalized Gradient Compression}
\newcommand{\AlgNameAct}{\AlgName{}-A}
\newcommand{\AlgNameGrad}{\AlgName{}-G}

\newcommand{\timedown}[1]{{\setlength{\fboxsep}{2pt}%
  \colorbox{green!15}{#1\,\textcolor{green!55!black}{$\downarrow$}}}}
\newcommand{\timeup}[1]{{\setlength{\fboxsep}{2pt}%
  \colorbox{red!15}{#1\,\textcolor{red!70!black}{$\uparrow$}}}}

\newcommand{\Lc}{\{1,\ldots,L\}}

\newcommand{\lp}{^{(\ell)}} %

\begin{document}

\maketitle

\begin{abstract}

Reducing gradient communication is critical for large-scale data-parallel training. While layer-wise adaptive compression schemes can outperform uniform layer-wise ones, they typically rely on $L_2$ distance in gradient space as the error measure with a fixed measurement schedule. We propose \AlgNameFullCapitalized{} (\AlgName{}), which generalizes layer-wise adaptive compression along three axes: 1) the space in which compression error is measured, on gradients or on latent activations obtained by simulating gradient updates and forward passes; 2) the error measure; 3) the frequency of measurement. We show that gradient- and activation-based error measurements, in tandem with error measures addressing information loss and different frequencies of measurement, induce distinct layer-wise compression dynamics, and can improve task performance and compression ratio. Across sparsification, quantization, and low-rank compression schemes applied to different model architectures, \AlgName{} achieves significantly higher compression ratios than recent layer-wise adaptive schemes while retaining similar performance, which leads to reduced end-to-end training time for larger models. The code is available at \url{https://github.com/adrianduric/GenComp}.
\end{abstract}

\section{Introduction}

Scaling deep neural networks has led to major advances across a wide range of applications, but also to rapidly growing computational and communication costs. In large-scale distributed and data-parallel training, models are replicated across devices, each processing a shard of data and synchronizing gradients via collective operations such as AllReduce~\citep{wang2023compressionsurvey}. While simple and widely adopted, this synchronization introduces significant communication and synchronization overhead, which becomes a major bottleneck for wall-clock time at scale~\citep{ben2019demystifying}. Gradient compression schemes mitigate this bottleneck by reducing the number of communicated bits between devices, using techniques such as quantization, sparsification, and low-rank approximation~\citep{alistarh2017qsgd, vogels2019powersgd, shi2019gtopksparsification}. However, most schemes are used with global compression configurations or with the same configuration uniformly across layers~\citep{alimohammadi2022greco}. This ignores the substantial heterogeneity in layer sizes and sensitivity to approximation error~\citep{achille2019criticallearningperiods, dupuis2020layersensitivity}, which can be exploited to achieve more compression while maintaining model performance.

Recent advances in layer-wise adaptive gradient compression dynamically adapt compression parameters per layer across training~\citep{alimohammadi2022greco, nguyen2025qoda, essoullami2026legacy}. They typically optimize the trade-off between communication cost and compression error by selecting an optimal combination of layer-wise compression configurations. While the communication cost per iteration can be estimated accurately by counting transmitted elements, it is not as clear how to measure the compression error. Methods such as \lgreco{}~\citep{alimohammadi2022greco} and Quantized Optimistic Dual Averaging (QODA)~\citep{nguyen2025qoda} measure layer-wise compression error as the squared $L_2$ norm between compressed and uncompressed gradients. This heuristic error measure captures the magnitude of the gradient perturbation, but not its direction or distribution discrepancy. It also does not address the information loss in the layer's activations due to compression.

We study how the choice of compression error measurement affects layer-wise adaptive compression along three axes: the space in which error is measured, the error measure, and how often it is measured. First, in addition to measuring error on gradients, we introduce online error measurement on latent activations by simulating gradient updates and forward passes at different compression levels. Activations retain per-sample structure and expose distributional discrepancies in latent features that are averaged out in minibatch gradients. Second, beyond the $L_2$ norm, we consider information loss error measures, applied both in the gradient and activation space. Third, we vary how often errors are measured, from cyclic, frequent measurements down to a single measurement early in training. Building on compression parameter selection with dynamic programming, we compare these combinations in terms of their resulting compression profiles, compression ratio, task performance, and training time.

Our contributions are the following: \textbf{1)} We propose \AlgName{}, a framework for layer-wise adaptive compression that generalizes existing schemes in the space where compression error is measured, on gradients or on latent activations, the error measure, and the frequency of measurement. \textbf{2)} We demonstrate that compression errors can be measured once early in training, rather than cyclically throughout, while still achieving full accuracy recovery compared to cyclic measurement and high compression ratios at a reduced computational cost, depending on the choice of measure and measurement space. \textbf{3)} We experimentally evaluate \AlgName{} in data-parallel training, and achieve improvements over existing baselines in task performance, compression ratios and training time. \textbf{4)} We theoretically motivate layer-wise activation-based distributional discrepancy measures as an upper bound on model output distribution discrepancies, and establish convergence guarantees for layer-wise contracting compression operators such as those used in \AlgName{}.

\begin{figure}[t]
  \centering
  \includegraphics[width=\textwidth]{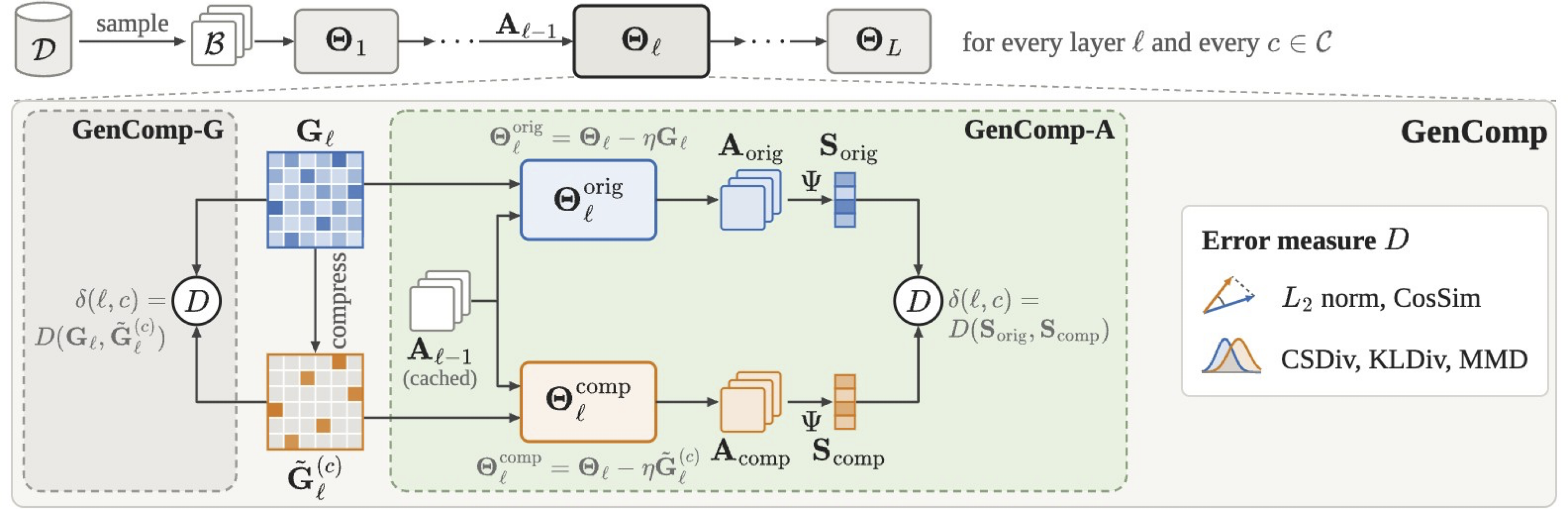}
  \caption{Overview of \AlgName{} and its activation- and gradient-based variants. For layer $\ell$ and compression configuration $c$, \AlgName{} estimates the compression error $\delta(\ell,c)$ either directly on the uncompressed and compressed gradients (\AlgNameGrad{}), or by simulating parameter updates with both gradients, passing the cached input $\mathbf{A}_{\ell-1}$ through each updated copy of the layer, and measuring the discrepancy between the resulting activations (\AlgNameAct{}). The notation is introduced in \cref{sec:methods}.}
  \label{fig:overview}
\end{figure}

\section{Related work}

\paragraph{Layer-wise adaptive gradient compression.}
Gradient compression schemes are typically applied uniformly across all layers of the neural network. This neglects the inherent heterogeneity of deep learning models, where layers differ vastly in parameter count and sensitivity to noise. \citet{shi2020layerwiseadaptivegradientsparsification} identified this limitation and proposed LAGS-SGD, which selects different sparsification thresholds for different layers. Accordion~\citep{agarwal2021accordion} adapts compression parameters to critical learning regimes in which compression-induced gradient errors can have irrecoverable detrimental impact on model training~\citep{achille2019criticallearningperiods}. \citet{alimohammadi2022greco} introduced \lgreco{}, which applies to quantization, sparsification and low-rank approximation schemes, and can be combined with other methods. It formulates the compression parameter selection as a convex optimization problem; however, it relies on the $L_2$ norm of the gradient error as its optimization measure, which may not preserve the functional behavior of the layer. \citet{nguyen2025qoda} proposed QODA, which incorporates the statistical heterogeneity across layers to dynamically adapt quantization levels. \citet{essoullami2026legacy} proposed LEGACY, an inexpensive but non-adaptive layer-wise compression parameter scheduler based on layer size and training step heuristics.~\footnote{A complete list of related work with detailed descriptions is provided in Appendix~\ref{app:related_work}.}

\section{Problem setup and layer-wise adaptive gradient compression}
\label{sec:problem_setup}

Let $[n]$ denote the set $\{1,\ldots, n\}$ with $n\in\mathbb{N}$. We consider a distributed and synchronous data-parallel learning setting with $P\in\mathbb{N}$ distinct computation nodes. At each iterate $x_t$, each node $p\in[P]$ computes  a stochastic gradient $G^p(x_t)$ of a deep neural network on a local batch of data. These gradients are then compressed by a compression operator $S:\mathbb{R}^d\to\mathbb{R}^d$, and averaged to perform one stochastic gradient update across nodes. For the rest of this work, except for \cref{sec:theory} and Appendix~\ref{app:proof_convergence}, we drop the index $p$ and iteration $x_t$ for notational simplicity. For a deep neural network with $L$ layers, building on layer-wise and adaptive compression frameworks~\citep{agarwal2021accordion, alimohammadi2022greco, nguyen2025qoda, essoullami2026legacy} each layer $\ell$ along with a compression configuration $c \in \mathcal{C}$ incurs some communication cost $\omega(\ell, c)$, {\it i.e., compressed gradient size}; and compression error $\delta(\ell, c)$, {\it i.e., information loss with respect to the uncompressed layer activation}. Our goal is to optimize per-layer compression schemes to minimize communication cost under a bound on cumulative compression error across layers. Given a global error budget $\mathcal{E}_{\max} > 0$, we address the following constrained optimization problem:
\begin{equation}
\label{eq:constrained_optimization_problem}
\min_{\mathbf{c}} 
\;\sum_{\ell=1}^L \omega(\ell, c_\ell)
\quad\text{s.t.}\quad
\sum_{\ell=1}^L \delta(\ell, c_\ell) \le \mathcal{E}_{\max}. 
\end{equation}
The error budget is anchored to a reference, uniformly applied compression configuration $c_{\mathrm{ref}}$ that is known to preserve model accuracy~\citep{alistarh2017qsgd, lin2018deep, renggli2019sparcml, vogels2019powersgd, markov2022cgx}, setting $\mathcal{E}_{\max} = \sum_{\ell=1}^L \delta(\ell, c_{\mathrm{ref}})$ to guarantee that any heterogeneous per-layer scheme does not exceed a validated error level. By discretizing the errors, an optimal solution can be found using dynamic programming~\citep{alimohammadi2022greco}. Further details are provided in Appendix~\ref{app:method_details}.

\section{\AlgNameFull{}}
\label{sec:methods}

In the following, we present two variants of the \AlgName{} framework: \AlgNameAct{} and \AlgNameGrad{}, which measure layer-wise error on activations and gradients, respectively. While solving \cref{eq:constrained_optimization_problem} guarantees an optimal solution for \textit{selecting} $\mathbf{c}^*$ given an error constraint, it remains agnostic to how the error values are calculated. To adapt layer-wise configurations to the learning dynamics of uncompressed updates, \AlgNameAct{} quantifies information loss on latent representations within the model. It simulates a parameter update via SGD on each layer, and uses cached latent features to simulate a forward pass through each updated layer. \AlgNameAct{} measures {\it compression error as a discrepancy between the resulting layer activations with and without compression}. In contrast, \AlgNameGrad{} estimates information loss by {\it directly measuring the discrepancy between compressed and uncompressed gradients}. For both \AlgName{} variants, we introduce new error measures to capture {\it geometric and distributional discrepancies}.

\paragraph{\AlgNameAct{}: activation-based compression error measurement.} Let $\mathcal{B} \subset \mathcal{D}$ denote a minibatch sampled from the dataset. To minimize computational overhead, \AlgNameAct{} leverages activations from the forward pass of the final training step prior to compression error estimation. Let $\mathbf{A}_{\ell-1}$ denote the output activations of layer $\ell-1$ (and thus the input to layer $\ell$) during a forward pass of minibatch $\mathcal{B}$. \AlgNameAct{} uses cached activations $\mathbf{A}_{\ell-1}$ as input to simulate a forward pass through layer $\ell$. For layer $\ell$ with parameters $\mathbf{\Theta}_\ell$ and learning rate $\eta$, let $\mathbf{G}_\ell$ denote the accumulated uncompressed gradient and $\mathbf{\tilde{G}}_\ell^{(c)}$ denote its compressed-decompressed variant. We simulate the two distinct updates:
\begin{equation*}
    \mathbf{\Theta}_\ell^\mathrm{orig} = \mathbf{\Theta}_\ell - \eta \mathbf{G}_\ell,\quad \mathbf{\Theta}_\ell^\mathrm{comp} = \mathbf{\Theta}_\ell - \eta \mathbf{\tilde{G}}_\ell^{(c)}.
\end{equation*}
We then compute the latent features of layer $\ell$ by applying the updated parameters on cached inputs:
\begin{equation*}
    \mathbf{A}_\mathrm{orig} = f_{\mathbf{\Theta}_\ell^\mathrm{orig}}(\mathbf{A}_{\ell-1}),\quad
    \mathbf{A}_\mathrm{comp} = f_{\mathbf{\Theta}_\ell^\mathrm{comp}}(\mathbf{A}_{\ell-1}).
\end{equation*}
\AlgNameAct{}'s compression error $\delta(\ell, c)$ efficiently estimates the discrepancy between $\mathbf{A}_\mathrm{orig}$ and $\mathbf{A}_\mathrm{comp}$.

\paragraph{Error measures and error normalization.} In addition to the $L_2$ norm, \AlgName{} works with a general nonparametric and parametric discrepancy measure between tensors. Let ${D}(\cdot, \cdot)$ denote a generic discrepancy measure between two activation tensors. Suppose layer $\ell$ is convolutional and outputs $\mathbf{A}_\mathrm{orig}$ and $\mathbf{A}_\mathrm{comp}$ are high-dimensional feature maps. We apply a downsampling operator $\Psi$, specifically, the average pooling operator, to fully downsample the feature maps along the height and width dimensions. This reduces each sample to a vector of activation scores in the channel dimension, the scores being averaged over the height and width dimensions: $\mathbf{S}_\mathrm{orig} = \Psi(\mathbf{A}_\mathrm{orig})$, $\mathbf{S}_\mathrm{comp} = \Psi(\mathbf{A}_\mathrm{comp})$. We do this to 1) reduce dimensionality of the activations and speed up compression error computations during training, and to 2) flatten activations to per-sample vectors. Such a mapping allows us to interpret the activation scores $\mathbf{S}_\mathrm{orig}$ and $\mathbf{S}_\mathrm{comp}$ as samples drawn from two distributions of per-channel activations. $D(\mathbf{S}_\mathrm{orig}, \mathbf{S}_\mathrm{comp})$ measures {\it how the distribution of averaged responses across channels in one layer changes due to gradient compression with a given configuration compared to that of the communication-heavy uncompressed baseline}. For other types of layers, we flatten the activations along all except the batch dimension to obtain per-sample activation scores: $\mathbf{S}_\mathrm{orig} = \mathrm{Flatten}(\mathbf{A}_\mathrm{orig})$, $\mathbf{S}_\mathrm{comp} = \mathrm{Flatten}(\mathbf{A}_\mathrm{comp})$.

\begin{figure}[t]
    \centering
    \includegraphics[width=\linewidth]{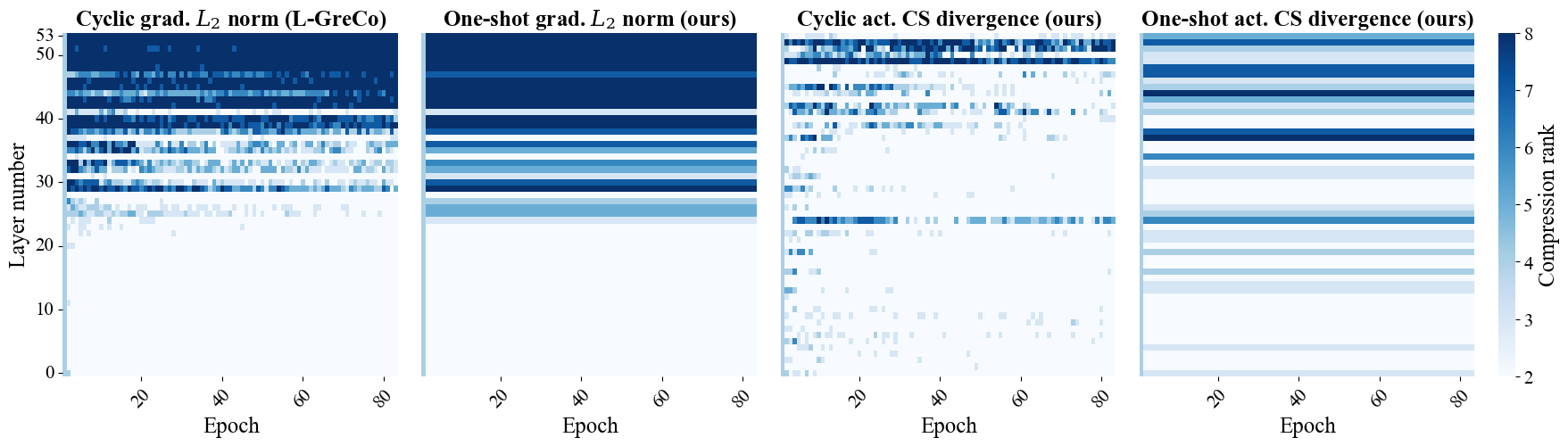}
    \caption{Evolution of compression profiles from training \rnfifty{} on \imagenet{} with low-rank gradient compression. We demonstrate visually that different choices of activation vs. gradient measurement, error measure, and cyclic vs. one-shot estimation produce significantly different profiles.}
    \label{fig:compression_profiles}
\end{figure}

We consider a number of popular measures with various appealing properties to measure the amount of information loss for output prediction (see \cref{fig:compression_profiles}). With \AlgNameGrad{}, we evaluate the same measures applied directly on gradients; given the original and compressed-decompressed gradients $\mathbf{G}$ and $\mathbf{\tilde{G}}$, we then compute $D(\mathbf{G},\mathbf{\tilde{G}})$ instead of $D(\mathbf{S}_\mathrm{orig}, \mathbf{S}_\mathrm{comp})$. We evaluate the following measures to compare the outputs of our simulated SGD updates and forward passes: $L_2$ norm, cosine similarity, Cauchy-Schwarz (CS) divergence~\citep{yu2024cauchy}, maximum mean discrepancy (MMD)~\citep{gretton2012kerneltwosampletest}, and Kullback-Leibler (KL) divergence~\citep{kullbackleibler1951information}. Their full definitions are given in Appendix~\ref{app:error_measures}. For layer $\ell$ and configuration $c$, the activation-based and gradient-based \AlgName{} variants are given by $\delta(\ell, c) = D(\mathbf{S}_\mathrm{orig}^\ell, \mathbf{S}_\mathrm{comp}^{\ell, c})$ and $\delta(\ell, c) = D(\mathbf{G}_\ell,\mathbf{\tilde{G}}_\ell^{(c)})$, respectively.

\paragraph{One-shot parameter selection schedule.} Current layer-wise compression schemes select an optimal compression profile $\mathbf{c}^*$ at scheduled training steps to dynamically adapt compression to how layer-wise compression sensitivity evolves across training~\citep{alimohammadi2022greco,  essoullami2026legacy}. Performing the simulated SGD step and forward pass in \AlgName{} for every candidate configuration $c \in \mathcal{C}$ introduces additional computational overhead compared to measuring compression error on gradients directly, making such per-epoch profiling more computationally expensive. We analyze how the compression profile evolves across training and observe that when using gradient $L_2$ norm as error measure, the configurations selected are highly stationary throughout training (see \cref{fig:compression_profiles}). Motivated by this observation, we argue that infrequent profile updates, ranging from lowering the update frequency to even a single, \textit{one-shot} profile selection, can be sufficient in practice. We show experimentally that performing a one-shot compression profile selection after an early warmup phase, and reusing the resulting compression profile for the remainder of training, can attain compression characteristics comparable to, and in some cases better than, those obtained by cyclic profile updates (\cref{sec:experimental_evaluation}). This sparse scheduling substantially reduces the total computational cost of \AlgName{}, which is especially important for \AlgNameAct{} which requires a simulated SGD step and forward pass. It is also important when using more computationally demanding error measures, like KDE-based measures. At the same time, we find that some of our proposed measures, e.g., CS divergence on activation scores, induce compression profiles that change more dynamically over the course of training (\cref{fig:compression_profiles}). For these highly dynamic measures, one-shot profile selection can be less advantageous, as it sacrifices the benefit of maintaining a compression profile that closely tracks the model’s learning dynamics. In such settings, a cyclic selection schedule may be preferable, though it may still be sufficient to schedule selections much less frequently than once every epoch.

\paragraph{Algorithmic overview.} Each step of calculating the activation-based compression error $\delta(\ell, c)$ to optimize a compression profile is detailed in \cref{alg:activation_profiling}. \AlgNameGrad{} is obtained by computing $\mathbf{E}_{\ell, c} \leftarrow {D}(\mathbf{G}_\ell,\mathbf{\tilde{G}}_\ell^{(c)})$ instead of activation scores. We assume we have chosen a discrepancy measure $D$, and that we have already computed a cost matrix $\mathbf{W} \in \mathbb{R}^{\Lc \times \mathcal{C}}$ containing the communication cost $\omega(\ell_i, c_j)$ of each layer $\ell_i$ when compressed with configuration $c_j$. We apply dynamic programming to find an optimal configuration profile $\mathbf{c}^*$. Note that $\mathbf{S}_\mathrm{orig}$ is only computed once per layer, regardless of the number of compression choices $|\mathcal{C}|$. This algorithm can be run cyclically across training, or in a few-shot or one-shot manner as described earlier.

\AlgName{} can be viewed as a generalization of layer-wise adaptive baselines including \lgreco{}: it is recovered as the special case where (i) the error measure $D$ is the $L_2$ norm, (ii) compression error is measured on gradients $\mathbf{G}_\ell$ rather than on activations, and (iii) the compression profile is updated once every epoch. Moreover, non-adaptive, uniform layer-wise compression schemes, are also  special cases of \AlgName{}. Consider the class of methods that fix a single compression configuration $c$ and apply it uniformly across all layers across training (e.g., uniform per-layer quantization, uniform per-layer top-$k$ sparsification, and uniform per-layer low-rank approximation). 
Within our framework, such schemes apply a uniform configuration $\mathbf{c}^* = (c,\dots,c)$ across layers with a single compression profile $|\mathcal{C}|=1$.

\paragraph{Layer-wise error propagation.}
In the standard setting described above, \AlgNameAct{} measures $\delta(\ell, c)$ for each layer in isolation: the cached input $\mathbf{A}_{\ell-1}$ stems from a forward pass of the uncompressed model, so the estimate does not reflect that layers $1,\ldots,\ell-1$ are updated with compressed gradients. \AlgNameAct{} offers a variant that estimates this propagated error. Instead of caching per-layer activations, we cache the minibatch $\mathcal{B}$ and simulate updating every layer $\ell' < \ell$ with its gradient compressed uniformly at the reference configuration, $\mathbf{\Theta}_{\ell'} - \eta \mathbf{\tilde{G}}_{\ell'}^{(c_{\mathrm{ref}})}$ for every $\ell' < \ell$. A single forward pass through this simulated model yields the input $\mathbf{\tilde{A}}_{\ell-1}$ to layer $\ell$ where all previous layers are updated with uniformly compressed gradients, and $\delta(\ell, c)$ is computed as before with $\mathbf{\tilde{A}}_{\ell-1}$ in place of $\mathbf{A}_{\ell-1}$. Measuring the exact layer-wise propagation error for each possible configuration $c$ would require simulating a forward pass for every combination of per-layer choices. The computational cost would then scale exponentially with $L$. Assuming uniformly compressed layers up to layer $\ell - 1$ instead yields a cheap proxy, costing only one additional forward pass per profile selection, that captures the effect of all preceding layers being compressed closer to the effect of the final profile $\mathbf{c}^*$. Since $c_{\mathrm{ref}}$ is assumed to preserve model accuracy (\cref{sec:problem_setup}), the simulated error propagation represents a plausible, non-degrading compression error estimation of the earlier layers.

\section{Theoretical motivation and guarantees}
\label{sec:theory}

\paragraph{Layer-wise distributional activation errors bound output distribution discrepancy.}
Our motivation for using distributional measures stems from knowledge distillation, in which the objective is typically to match the output distributions of student and teacher models~\citep{hinton2015distilling}. By measuring layer-wise discrepancies in \AlgNameAct{}, we approximate the discrepancy on output distributions imposed by gradient perturbations due to compression. In Appendix~\ref{app:layerwise_discrepancy_bounds}, we show that for a given profile $\mathbf{c}$, the MMD between models updated with compressed vs. uncompressed gradients is upper-bounded by the layer-wise MMD between activations, with CS divergence controlling the angular component (\cref{thm:layerwise-output-mmd}). These are the exact activation-based discrepancies \AlgNameAct{} measures. \AlgNameAct{} thus provides an empirical estimate of the upper bound on output distributional perturbation caused by gradient compression given $\mathbf{c}$. Furthermore, the total variation distance of the marginal predicted class probabilities between models updated with compressed vs. uncompressed gradients is upper-bounded by the MMD between model outputs updated as described above, and thus also by the layer-wise discrepancies measured in \AlgNameAct{} (\cref{cor:total_variation_distance}).

\paragraph{Convergence guarantees for layer-wise gradient compression.} We provide convergence guarantees for layer-wise contracting compression operators used with \AlgName{}, including layer-wise sparsification operators~\citep{shi2020layerwiseadaptivegradientsparsification, alimohammadi2022greco} and quantization operators~\citep{alistarh2017qsgd, nguyen2025qoda} under appropriate scaling, as well as exact low-rank approximation operators~\citep{vogels2019powersgd}, in a distributed data-parallel setting as described in~\cref{sec:problem_setup}. In this section, we provide the key theoretical result and defer detailed theory and proofs to Appendix~\ref{app:proof_convergence}.

\begin{maindefinition}[Contracting compression operator]
    A possibly randomized operator $S:\mathbb{R}^d\to \mathbb{R}^d$ is a \textit{contracting compression operator} if there exists a $c \geq 1$ such that $
        \mathbb{E}\lVert v - S(v)\rVert^2 \leq \left(1-{1}/{c}\right)\lVert v\rVert^2$ for all $v\in\mathbb{R}^d$.
\end{maindefinition}
\begin{maindefinition}[Layer-wise contracting compression operator]
    A possibly randomized operator $S:\mathbb{R}^d\to \mathbb{R}^d$ is a \textit{layer-wise contracting compression operator} if 1) there exists a partition of the parameter space dimension $\{1, \dots, d\}$ into disjoint subsets $I_1 \,\dot\cup\, \dots \,\dot\cup\, I_L$, such that for each layer $\ell$, there is an operator $S\lp:\mathbb{R}^{I_l} \to \mathbb{R}^{I_l}$ with $S\lp(x_{I_\ell}) = S(x)_{I_\ell}$ for all $x \in \mathbb{R}^d$, and
     2) $S\lp$ is a contracting compression operator with constant $c\lp \geq 1$. 
\end{maindefinition}

In Proposition~\ref{prop:topk_contracting} and Proposition~\ref{prop:quantization_contracting}, we establish that {\it layer-wise top-$k$ sparsification, layer-wise random-$k$
 sparsification, and, under appropriate scaling, layer-wise quantization are layer-wise contracting compression operators}. It can also be established that exact low-rank projection is a contracting compression operator; see~\citet[Remark 1]{vogels2019powersgd}. We establish convergence results for {\it convex and non-convex optimization with layer-wise contracting compression operators} in Appendix~\ref{app:proof_convergence}. To ensure convergence while using biased compression operators, each computation node stores the accumulated differences between the compressed and uncompressed gradients in an error feedback term $m^p$~\citep{karimireddy2019error}. It is also necessary to make some analytical assumptions on the compressed gradients, to ensure that the mean of the transmitted compressed gradients is not too dissimilar to the compressed mean of their uncompressed counterparts. Such assumptions are key in proving that a general compression scheme converges, as they rule out the unlikely cases where compression errors at different computation nodes amplify compared to the compressed mean~\citep{alistarh_convergence_2018}. There are two possible choices of assumptions that lead to our results (Assumption~\ref{ass:error_diff} and Assumption~\ref{ass:error_variance}); we provide one {\it assumption choice} here for the non-convex optimization,  which {\it generalizes that of \citet{alistarh_convergence_2018}.}

\begin{mainassumption} \label{ass:main_assumption}
    There exists some $\xi > 0$ such that for the iterates $(x_t)$ of the algorithm it holds for each layer $\ell\in[L]$ that
    \begin{equation*}
        \mathbb{E}\Big\lVert S^{(\ell)}\Big(\frac{1}{P}\sum_{p=1}^P (m_t^{p, (\ell)} + \alpha_t G^{p, (\ell)}(x_t))\Big) - \frac{1}{P}\sum_{p=1}^P S^{(\ell)}(m_t^{p, (\ell)} + \alpha_t G^{p, (\ell)}(x_t))\Big\rVert^2 \leq \xi^2 \lVert\alpha_t G^{(\ell)}(x_t)\rVert^2,
    \end{equation*}
    with the expectation taken with respect to the randomness in $S^{(\ell)}$. For deterministic operators such as top-$k$ sparsification, this is equivalent to the assumption of \citet{alistarh_convergence_2018}; for randomized operators, it is stronger than the corresponding first-moment condition.
\end{mainassumption}

\begin{maintheorem} [\textbf{Non-convex and smooth optimization}]
\label{th:main_theorem}
    Let $f:\mathbb{R}^d\to\mathbb{R}$ be a $\beta$-smooth objective function with a global minimum at $x^*$. Suppose the stochastic gradients are unbiased, and the layer-wise gradients of the iterates $x_t$ of an error feedback compensated SGD in a distributed setting with a  compression profile $\mathbf{c}^*$ as an output of \AlgName{} uniformly satisfy $\mathbb{E}\lVert G\lp(x_t)\rVert^2 \leq M\lp$ for all $\ell\in [L]$. Let the learning rate $(\alpha_t)_{t\in\mathbb{N}_0}$ satisfy $\alpha_t^2/\alpha_{t+1}^2\leq 4/(4-1/c_\mathrm{max})$ where  $c_\mathrm{max} := \underset{\ell\in[L]}{\max}\, c\lp$ denotes the maximal compression rate across layers. Under Assumption~\ref{ass:main_assumption} or Assumption~\ref{ass:error_variance}, the iterates satisfy
    \begin{equation*}
    \begin{aligned}
        \frac{\sum_{t=0}^{T-1}\alpha_t\mathbb{E}\lVert \nabla f(x_t)\rVert^2}{\sum_{t=0}^{T-1}\alpha_t} &\leq\frac{4(f(x_0) - f(x^*))}{3\sum_{t=0}^{T-1}\alpha_t} + \frac{2\beta\sum_{t=0}^{T-1}\alpha_t^2\sum_{\ell=1}^LM\lp}{3\sum_{t=0}^{T-1}\alpha_t} \\
        & \quad + \frac{\Tilde{B}\beta^2\sum_{t=0}^{T-1}\alpha_t^3\sum_{\ell=1}^Lc^{(\ell)2}M\lp}{3\sum_{t=0}^{T-1}\alpha_t},
    \end{aligned}
    \end{equation*}
    where $\Tilde{B} = 16(6\xi^2+7)$ under Assumption~\ref{ass:main_assumption} and $\Tilde{B} = 32$ under Assumption~\ref{ass:error_variance}.
\end{maintheorem}

Theorem~\ref{th:main_theorem} proves that any fixed compression profile $\mathbf{c}^*$, in particular one that is an output of~\cref{alg:activation_profiling}, yields iterates $x_t$ which converge with the rates given in Corollary~\ref{cor:nonconvex_bound}. The guarantee holds for any admissible profile, independently of how it is selected, extends to profiles that are updated during training, and applies to plain SGD with error feedback; see Remark~\ref{rem:scope}. The rates on these bounds {\it improve on the previously published result of \citet[Corollary 2]{shi2020layerwiseadaptivegradientsparsification} in that the third term in our bounds depends on the square of the maximal compression ratio instead of the cube}. Our result for convex objectives (Theorem~\ref{th:main}) is also {\it under weaker assumptions than \citet{stich2018sparsified}}, whose results were obtained under the additional assumption of $\beta$-smoothness. Furthermore, our results {\it generalize to the layer-wise structure} that $S$ is applied on. We use that different layers can have different values of $c^{(\ell)}$ to obtain tighter bounds depending on the value of $M^{(\ell)}$. We provide the convergence theorem for convex problems in Theorem~\ref{th:main}, as well as upper bound rates for both theorems in Corollary~\ref{cor:convex_bound} and Corollary~\ref{cor:nonconvex_bound}, and proofs in Appendix~\ref{app:theorem1_proof} and Appendix~\ref{app:theorem2_proof}.

\section{Experimental evaluation}
\label{sec:experimental_evaluation}

\paragraph{Setup and metrics.}  
We evaluate \AlgName{} in distributed data-parallel training with layer-wise adaptive low-rank approximation, sparsification, and unbiased quantization. We train on several combinations of models and datasets: \rneighteen{}~\citep{he2016resnet} on \cifar{}~\citep{krizhevsky2009cifar} (60,000 samples, 100 classes) for 200 epochs, \rnfifty{} on \imagenet{}~\citep{deng2009imagenet} (1.2M samples, 1,000 classes) for 90 epochs, and \txl{} on \wikitext{}~\citep{wikitext} (103M tokens) for 15,000 iterations. Unless explicitly stated otherwise, all runs are performed in a distributed setting with 4 nodes of 4 GPUs each. We provide details of the hardware and hyperparameter configurations used in Appendix~\ref{app:experiment_details}. We report the following metrics (all results are given as mean $\pm$ standard deviation over 3 runs, unless stated otherwise): \textit{Task performance:} top-1 accuracy for all image datasets, top-5 accuracy for \imagenet{} (reported in \%), and perplexity for \wikitext{}. \textit{Compression ratio:} cumulative uncompressed over compressed gradient size ({\scriptsize $\dfrac{\#\text{Uncompressed elements}}{\#\text{Compressed elements}}$}) which measures communication savings. \textit{Total time:} end-to-end wall-clock training time measured in seconds. \textit{$\Delta$Time:} change in training time relative to the gradient $L_2$ norm baseline. In the following, we use the standard non-error propagation setup of \AlgName{}, and provide results for the error propagation counterpart in Appendix~\ref{app:additional_results}.

\paragraph{Compression schemes, baselines and parameter ranges.}  
We evaluate \AlgName{} with low-rank approximation, sparsification, and unbiased quantization. As concrete instances, we use \psgd{}~\citep{vogels2019powersgd} for low-rank approximation, top-$k$ sparsification~\citep{stich2018sparsified} for sparsification, and QSGD~\citep{alistarh2017qsgd} for unbiased quantization. Baselines use uniform layer-wise compression and cyclic error estimation with the gradient $L_2$ norm. For both baselines, we use the default compression parameters of \citet{alimohammadi2022greco}: rank 4 and 32 on the image datasets and \wikitext{}, respectively, for low-rank approximation, top 1\% on image datasets and 10\% on \wikitext{} for top-$k$ sparsification, and 4 bits on all datasets for unbiased quantization. After a fixed warm-up, cyclic error measurements are performed once per epoch for ResNet models, and once every 5,000 steps for \txl{}; one-shot variants estimate errors once after the same warm-up time. We include results without compression in Appendix~\ref{app:additional_results}. For low-rank approximation and unbiased quantization, we use the parameter ranges of \citet{alimohammadi2022greco}. For layer-wise top-$k$ sparsification, we restrict to a smaller, evenly spaced subset of values, listed in Appendix~\ref{app:experiment_details}.

\begin{table*}[t]
\centering
\caption{Results for \AlgName{} with low-rank approximation training \txl{} on \wikitext{}. The best results are highlighted in bold, and the second best results are underlined.}
\label{tab:txl_results}

\resizebox{\textwidth}{!}{%
\begin{tabular}{lllcccc}
\toprule
& Selection & Error measure & Perplexity $\downarrow$ & Comp. ratio $\uparrow$ & Total time (s) $\downarrow$ & $\Delta$Time \\
\midrule

\multirow{2}{*}{Baseline}
& --- & Uniform
& 28.12 $\pm$ 0.16 & 14.1 $\pm$ 0.0 & 34510 $\pm$ 298 & \timeup{2.5\%} \\
& Cyclic & $L_2$ Norm
& \textbf{28.02 $\pm$ 0.04} & 23.3 $\pm$ 0.1 & 33660 $\pm$ 1141 & --- \\

\midrule

\multirow{12}{*}{\AlgNameAct{}}
& \multirow{5}{*}{Cyclic}
& $L_2$ Norm & 28.31 $\pm$ 0.14 & 33.1 $\pm$ 0.1 & 32997 $\pm$ 200 & \timedown{2.0\%} \\
& & CosSim   & \underline{28.03 $\pm$ 0.19} & 16.2 $\pm$ 0.1 & 32543 $\pm$ 75 & \timedown{3.3\%} \\
& & CSDiv    & 28.55 $\pm$ 0.06 & 20.9 $\pm$ 0.1 & 32069 $\pm$ 234 & \timedown{4.7\%} \\
& & KLDiv    & 28.53 $\pm$ 0.02 & 37.7 $\pm$ 0.3 & 30693 $\pm$ 153 & \timedown{8.8\%} \\
& & MMD      & 28.22 $\pm$ 0.18 & 16.0 $\pm$ 0.2 & 32835 $\pm$ 223 & \timedown{2.5\%} \\
\cmidrule(lr){2-7}
& \multirow{5}{*}{One-shot}
& $L_2$ Norm & 28.27 $\pm$ 0.20 & 32.1 $\pm$ 0.1 & 32107 $\pm$ 121 & \timedown{4.6\%} \\
& & CosSim   & \textbf{28.02 $\pm$ 0.14} & 15.8 $\pm$ 0.2 & 33033 $\pm$ 414 & \timedown{1.9\%} \\
& & CSDiv    & 28.81 $\pm$ 0.18 & 49.0 $\pm$ 4.0 & \underline{30092 $\pm$ 456} & \timedown{10.6\%} \\
& & KLDiv    & 28.38 $\pm$ 0.24 & 38.9 $\pm$ 1.5 & 32497 $\pm$ 2221 & \timedown{3.5\%} \\
& & MMD      & 28.05 $\pm$ 0.21 & 16.5 $\pm$ 0.3 & 33002 $\pm$ 2015 & \timedown{2.0\%} \\

\midrule

\multirow{11}{*}{\AlgNameGrad{}}
& \multirow{4}{*}{Cyclic}
& CosSim   & 28.30 $\pm$ 0.10 & 27.6 $\pm$ 0.1 & 32724 $\pm$ 364 & \timedown{2.8\%} \\
& & CSDiv  & 28.37 $\pm$ 0.09 & 26.5 $\pm$ 1.0 & 32223 $\pm$ 779 & \timedown{4.3\%} \\
& & KLDiv  & 28.81 $\pm$ 0.19 & \underline{51.2 $\pm$ 0.4} & \textbf{29987 $\pm$ 250} & \timedown{10.9\%} \\
& & MMD    & 28.26 $\pm$ 0.20 & 27.9 $\pm$ 0.0 & 32751 $\pm$ 718 & \timedown{2.7\%} \\
\cmidrule(lr){2-7}
& \multirow{5}{*}{One-shot}
& $L_2$ Norm & 28.24 $\pm$ 0.11 & 24.6 $\pm$ 0.0 & 33294 $\pm$ 400 & \timedown{1.1\%} \\
& & CosSim   & 28.33 $\pm$ 0.14 & 27.4 $\pm$ 0.1 & 32138 $\pm$ 828 & \timedown{4.5\%} \\
& & CSDiv    & 28.22 $\pm$ 0.10 & 25.0 $\pm$ 2.0 & 33511 $\pm$ 340 & \timedown{0.4\%} \\
& & KLDiv    & 28.82 $\pm$ 0.04 & \textbf{52.2 $\pm$ 0.0} & 30279 $\pm$ 293 & \timedown{10.0\%} \\
& & MMD      & 28.26 $\pm$ 0.07 & 27.9 $\pm$ 0.1 & 32777 $\pm$ 440 & \timedown{2.6\%} \\

\bottomrule
\end{tabular}%
}
\end{table*}

\paragraph{Layer-wise adaptive low-rank approximation.}
We present results from using \AlgName{} with \psgd{} low-rank approximation when training \txl{} on \wikitext{} in~\cref{tab:txl_results}. In Appendix~\ref{app:additional_results}, we also show results from low-rank approximation experiments training \rneighteen{} on \cifar{}, where we add Accordion and LEGACY results for comparison (\cref{tab:cifar_rn18_results}), and \rnfifty{} on \imagenet{} (\cref{tab:imagenet_rn50_results}), as well as results for \AlgNameAct{}'s error propagation-aware variant (\cref{tab:compounding_error_results}), and \txl{}/\wikitext{} results in 8-node experiments (\cref{tab:txl_results_8n2g}). From~\cref{tab:txl_results}, we observe that most \AlgName{} variants increase the \textit{compression ratio} beyond both baselines, while \textit{perplexity} generally remains similar or within 0.5 points of them. The largest gains come from KL divergence and from activation-based CS divergence in the one-shot setting, which roughly double the compression ratio of \lgreco{}, whereas activation-based CosSim and MMD are more conservative, selecting compression ratios between the two baselines while matching the best perplexity. One-shot variants perform on par with their cyclic counterparts in both compression and perplexity. The higher compression ratios generally translate into measurable reductions in \textit{training time}: for \txl{}, every \AlgName{} variant trains faster than both baselines, and the most aggressive ones reduce total training time by more than $10\%$ relative to the gradient $L_2$ norm baseline, giving significantly increased timing gains compared to ResNet models. We attribute this to \txl{} being a considerably larger model (192M parameters) than the ResNet models (\rneighteen{} and \rnfifty{} have 12M and 26M parameters, respectively), making the amount of uncompressed gradient elements to communicate much larger. As a consequence, reducing communication volume here shortens training more substantially. We also observe similar timing gains in our 8 nodes $\times$ 2 GPUs \txl{}/\wikitext{} experiment (\cref{tab:txl_results_8n2g}), suggesting that the improvement carries over to settings with higher inter-node communication, even for the same number of GPUs. We note that at higher GPU counts with a fixed global batch size, communication takes up a larger share of each step compared to computation, and one would expect even higher proportional timing gains with \AlgName{}. Our top-$k$ results on \txl{} point to the same improvement from the other direction: given a constant communication bottleneck, the heavier compression achieved by \AlgName{} leads to time savings of up to 39\% over the less aggressively compressing gradient $L_2$ norm baseline.

\begin{figure}[t]
    \centering
    \begin{subfigure}[b]{0.70\linewidth}
        \includegraphics[width=\linewidth]{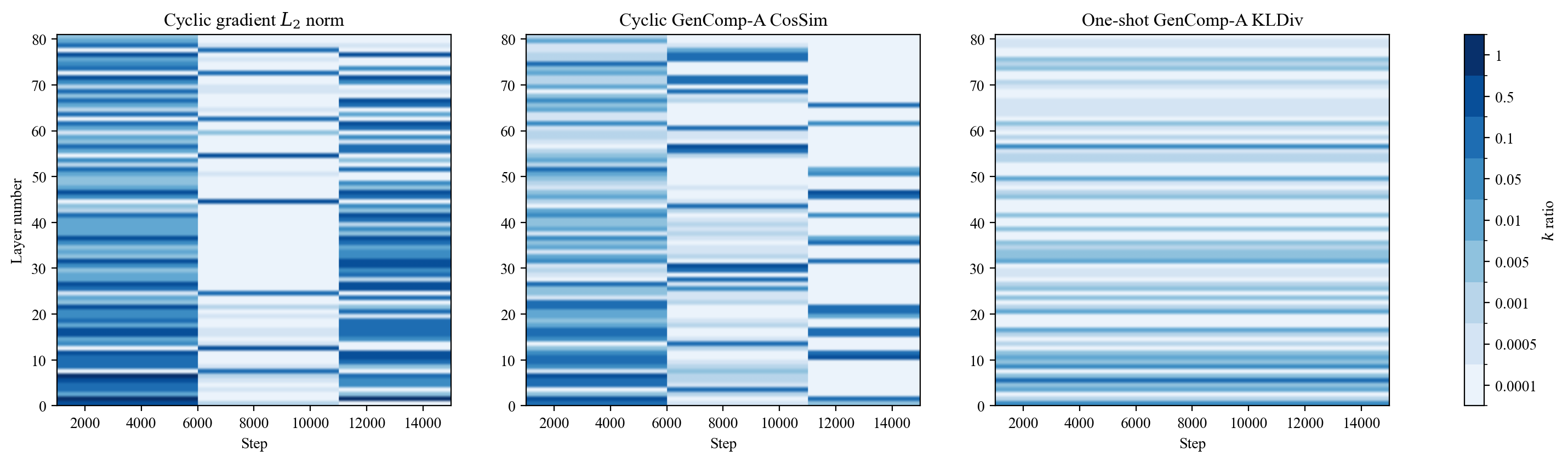}
        \caption{Selected compression profiles.}
        \label{fig:txl_topk_profiles}
    \end{subfigure}
    \hfill
    \begin{subfigure}[b]{0.29\linewidth}
        \includegraphics[width=\linewidth]{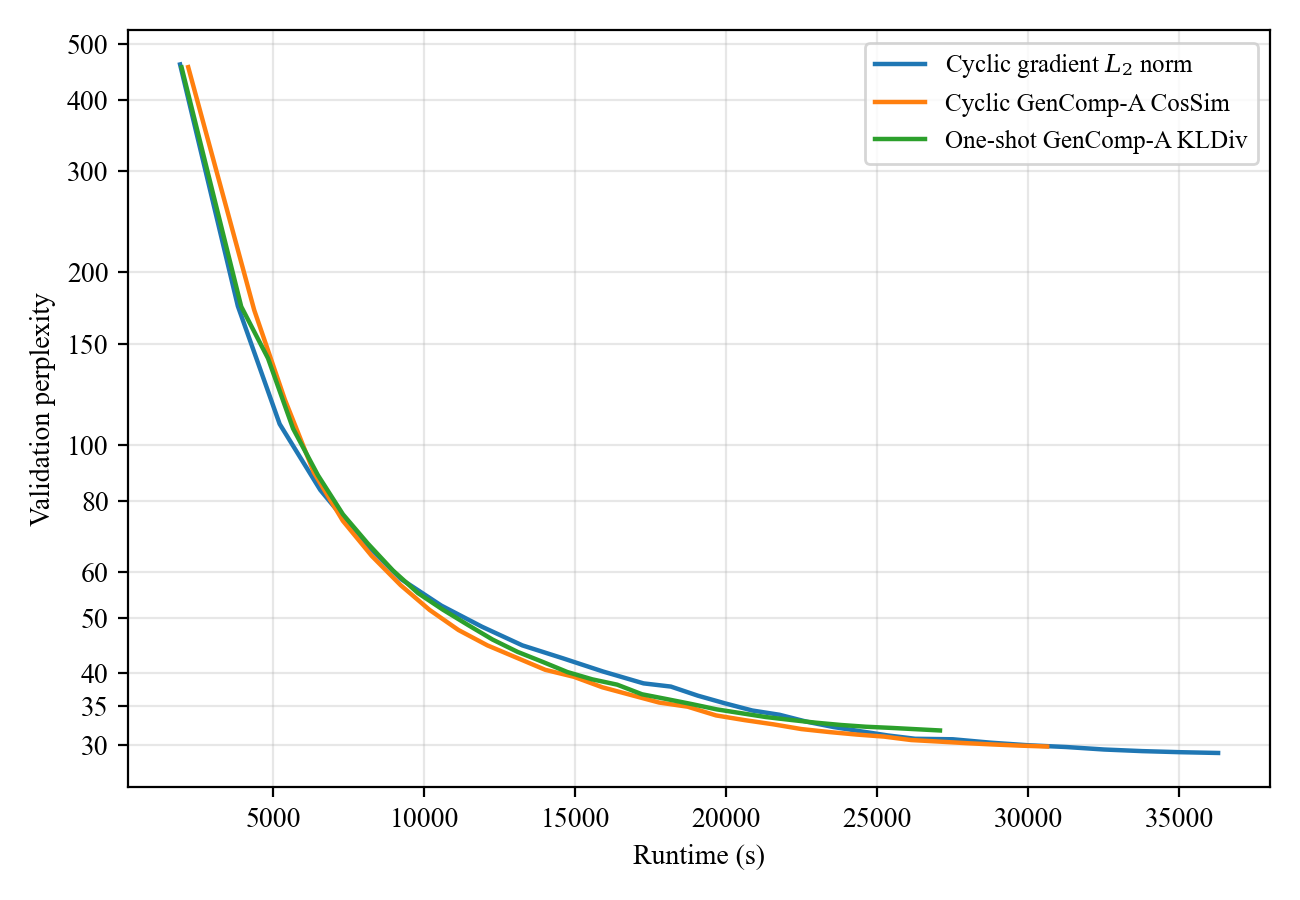}
        \caption{Validation perplexity.}
        \label{fig:txl_topk_acc_time}
    \end{subfigure}
    \caption{Top-$k$ sparsification with \txl{} on \wikitext{}. \textbf{(a)} Per-layer $k$ ratio chosen for each of the 81 layers at every training step for the gradient $L_2$ baseline, and \AlgNameAct{} with cyclic CosSim and one-shot KLDiv. \textbf{(b)} Validation perplexity against wall-clock runtime.}
    \label{fig:txl_topk}
\end{figure}

\paragraph{Layer-wise adaptive sparsification and unbiased quantization.}
We also use \AlgName{} with layer-wise adaptive sparsification and unbiased quantization; we present \txl{}/\wikitext{} results for top-$k$ sparsification in~\cref{tab:wt103_txl_topk_results}, and \rneighteen{}/\cifar{} results for both top-$k$ sparsification and unbiased quantization in~\cref{tab:cifar_rn18_topk_qsgd_results}, with experiment details in Appendix~\ref{app:additional_results}. For top-$k$ sparsification with \txl{}, in an otherwise equal setting as the \txl{} low-rank approximation results listed above, \AlgName{} improves the \textit{compression ratio} of the gradient $L_2$ norm baseline by factors of 2.4$\times$ to 18$\times$ while cutting \textit{training time} by 19--39\%. As shown in~\cref{fig:txl_topk_acc_time}, cyclic \AlgNameAct{} with CosSim strikes a balance that beats the gradient $L_2$ norm on both convergence and total training time: it converges ahead of the baseline for most of its training at $2.5\times$ its compression ratio and thus spending almost 1.5 hours less time. One-shot \AlgNameAct{} with KL divergence reaches a compression ratio of $195.4$, while also staying ahead of the baseline through large parts of training and finishing in roughly 2.5 hours less training time. Other methods achieve even higher compression ratios, though at a cost of higher perplexity. Interestingly, the one-shot variant of the gradient $L_2$ achieves the best perplexity, but was also the only method slower than its baseline counterpart, which demonstrates the trade-off between convergence and throughput. However, for a higher number of GPUs and assuming a fixed global batch size, or given a larger model, we extrapolate that the same compression ratios would yield improved timing gains, though with similar convergence behavior, in which case faster throughput becomes dominant in the convergence-throughput trade-off.

\begin{table*}[t]
\centering
\caption{Results for \AlgName{} with top-$k$ sparsification training \txl{} on \wikitext{}. The best results are highlighted in bold, and the second best results are underlined.}
\label{tab:wt103_txl_topk_results}

\resizebox{\textwidth}{!}{%
\begin{tabular}{lllcccc}
\toprule
& Selection
& Error measure
& Perplexity $\downarrow$ & Comp. ratio $\uparrow$ & Total time (s) $\downarrow$ & $\Delta$Time \\
\midrule

\multirow{2}{*}{Baseline}
& --- & Uniform
& \underline{28.19 $\pm$ 0.12} & 5.0 $\pm$ 0.0 & 91567 $\pm$ 4992 & \timeup{152.2\%} \\
& Cyclic & Gradient $L_2$ Norm
& 29.02 $\pm$ 0.00 & 24.6 $\pm$ 0.1 & 36311 $\pm$ 605 & --- \\

\midrule

\multirow{7}{*}{\AlgNameAct{}}
& \multirow{3}{*}{Cyclic}
& CosSim & 30.23 $\pm$ 0.44 & 59.7 $\pm$ 6.2 & 29541 $\pm$ 1017 & \timedown{18.6\%} \\
& & CSDiv & 42.59 $\pm$ 2.07 & 100.2 $\pm$ 10.0 & 27063 $\pm$ 785 & \timedown{25.5\%} \\
& & KLDiv & 34.10 $\pm$ 0.60 & 66.5 $\pm$ 1.6 & 28494 $\pm$ 1065 & \timedown{21.5\%} \\
\cmidrule(lr){2-7}
& \multirow{3}{*}{One-shot}
& CosSim & 29.41 $\pm$ 0.15 & 62.2 $\pm$ 3.0 & 28491 $\pm$ 163 & \timedown{21.5\%} \\
& & CSDiv & 47.95 $\pm$ 6.45 & \textbf{465.6 $\pm$ 3.2} & \textbf{22283 $\pm$ 5672} & \timedown{38.6\%} \\
& & KLDiv & 32.27 $\pm$ 0.44 & 195.4 $\pm$ 38.2 & 26655 $\pm$ 649 & \timedown{26.6\%} \\

\midrule

\multirow{4}{*}{\AlgNameGrad{}}
& Cyclic
& KLDiv & 45.26 $\pm$ 0.61 & 465.0 $\pm$ 0.2 & \underline{24558 $\pm$ 765} & \timedown{32.4\%} \\
\cmidrule(lr){2-7}
& \multirow{2}{*}{One-shot}
& $L_2$ Norm & \textbf{28.02 $\pm$ 0.03} & 16.8 $\pm$ 0.3 & 44638 $\pm$ 488 & \timeup{22.9\%} \\
& & KLDiv & 47.53 $\pm$ 6.03 & \underline{465.2 $\pm$ 0.5} & 25218 $\pm$ 1200 & \timedown{30.5\%} \\

\bottomrule
\end{tabular}%
}
\end{table*}

\section{Limitations, future work and conclusion}
\label{sec:conclusion}

Compression profile selection schemes related to \AlgName{} measure the error imposed on each layer individually~\citep{alimohammadi2022greco}, or do not measure it at all~\citep{essoullami2026legacy}. In either case, such schemes do not account explicitly for the likely case that compression in an early layer may induce an error that compounds to subsequent layers, especially under heavy compression. While the error propagation-aware variant of \AlgNameAct{} alleviates this by compounding the effect of simulated uniform compression in earlier layers than the one being measured, it still does not capture the exact propagated error for all possible compression profiles in those layers. Future work in compression error estimation should aim at more precisely capturing the compounding effect of layer‑wise compression for specific per-layer configurations.

We presented \AlgName, a layer-wise adaptive compression framework that generalizes how compression error is measured during profile selection: on gradients or on latent activations, with different error measures, and at different frequencies. Empirically, across multiple models, datasets, and three families of compressors (layer-wise adaptive low‑rank approximation, layer-wise adaptive sparsification, layer-wise adaptive unbiased quantization), \AlgName{} achieves significantly higher compression rates than the layer-wise adaptive scheme baselines while retaining similar task performance on low-rank approximation and sparsification experiments, which leads to improved end-to-end training time for larger models. Moreover, we show that for suitable combinations of error measure and measurement space, \emph{one-shot} profile selection can match or surpass cyclic selection in compression ratio and task performance, eliminating overhead of cyclic measurements.

\section*{AI use statement}

In this work, we used generative AI tools for assisting in developing and writing the claims and proof in Appendix~\ref{app:layerwise_discrepancy_bounds}. We have not used generative AI tools for developing conceptual frameworks, proposing or refining hypotheses, designing or providing feedback on research methodology or experiments, implementing methods, and interpreting results. Generating synthetic datasets, assisting with translation, cleaning and reformatting datasets, and supporting qualitative and thematic data analysis are not applicable tasks to this work.  Additionally, we used generative AI tools for creating scientific figures or images, creating and editing software code, drafting and editing some parts of the paper, summarizing and analyzing existing literature, brainstorming, identifying relevant literature, and proposing titles for the paper. Here, ``implementing methods'' refers to the core components of our framework such as those illustrated in \cref{fig:overview}, which we did not use generative AI tools to conceptualize, write down or implement, whereas ``creating and editing software code'' refers to general assistance with other coding tasks in this project. We have reviewed all AI-assisted work, including verification and testing of LLM-generated code for correctness. We take responsibility for the final content of this work, including text, claims or artifacts produced with the aid of generative AI.

\section*{Reproducibility statement}

We provide an overarching description of our experimental evaluation, with implementation details including models and datasets, distributed training configuration, measured metrics, used compression schemes and baselines, and parameter ranges, to facilitate reproducibility in~\cref{sec:experimental_evaluation}. Additionally, Appendix~\ref{app:experiment_details} further details hardware and hyperparameter configurations, and experiment-specific configurations and other details. Our code is available at \url{https://github.com/adrianduric/GenComp}.

\section*{Acknowledgements}
The authors would like to thank Tobias Oskar Müller for his contributions to the convergence analysis as well as helpful discussions during the rebuttal, and Arnoldo Frigessi for insightful discussions.

This work was supported by the Research Council of Norway through FRIPRO Grant under project number 356103 and its Centres of Excellence scheme, Integreat - Norwegian Centre for knowledge-driven machine learning under project number 332645. The computations were performed on resources provided by the Research Council of Norway through the Norwegian Artificial Intelligence Cloud (322336), and by Sigma2 -- the National Infrastructure for High-Performance Computing and Data Storage in Norway (Project NN8104K).

\bibliography{refs}

@STRING{TNNLS = "{IEEE} Transactions on Neural Networks and Learning Systems (T-NN)"}

@STRING{JMLR = "Journal of Machine Learning Research (JMLR)"}

@STRING{SAIT = "{IEEE} Journal on Selected Areas in Information Theory"}

@string{ICASSP = "{IEEE} International Conference on Acoustics, Speech and Signal Processing"}

@STRING{CVPR = "Conference on Computer Vision and Pattern Recognition (CVPR)"}

@STRING{ICML = "International Conference on Machine Learning (ICML)"}

@STRING{ICLR = "International Conference on Learning Representations (ICLR)"}

@STRING{NIPS = "Advances in Neural Information Processing Systems (NeurIPS)"}

@STRING{AAAI = "AAAI Conference on Artificial Intelligence"}

@STRING{INTERSPEECH = "INTERSPEECH"}

@STRING{ACL = "Annual Meeting of the Association for Computational Linguistics (ACL)"}

@STRING{MLSys = "Conference on Machine Learning and Systems
 (MLSys)"}

@inproceedings{nguyen2025qoda,
  title={{Layer-wise Quantization for Quantized Optimistic Dual Averaging}},
  author={Nguyen, Anh Duc and Markov, Ilia and Wu, Frank Zhengqing and Ramezani-Kebrya, Ali and Antonakopoulos, Kimon and Alistarh, Dan and Cevher, Volkan},
  booktitle=ICML,
  year={2025}
}

@inproceedings{
ramezanikebrya2023qgenx,
title={{Distributed Extra-gradient with Optimal Complexity and Communication Guarantees}},
author={Ali Ramezani-Kebrya and Kimon Antonakopoulos and Igor Krawczuk and Justin Deschenaux and Volkan Cevher},
booktitle=ICLR,
year={2023},
url={https://openreview.net/forum?id=b3itJyarLM0}
}

@inproceedings{alimohammadi2022greco,
      title={{L-GreCo: Layerwise-adaptive Gradient Compression For Efficient Data-parallel Deep Learning}}, 
      author={Mohammadreza Alimohammadi and Ilia Markov and Elias Frantar and Dan Alistarh},
      booktitle=MLSys,
      year={2024}
}

@inproceedings{essoullami2026legacy,
    title={{LEGACY: A Lightweight Dynamic Gradient Compression Strategy for Distributed Deep Learning}},
    author={Mostapha Essoullami and El houcine Bergou and Aritra Dutta},
    booktitle=ICLR,
    year={2026},
    url={https://openreview.net/forum?id=DsBYEO3B8O}
}

@article{wang2023compressionsurvey,
title = {{Communication compression techniques in distributed deep learning: A survey}},
journal = {Journal of Systems Architecture},
volume = {142},
pages = {102927},
year = {2023},
issn = {1383-7621},
doi = {https://doi.org/10.1016/j.sysarc.2023.102927},
url = {https://www.sciencedirect.com/science/article/pii/S1383762123001066},
author = {Zeqin Wang and Ming Wen and Yuedong Xu and Yipeng Zhou and Jessie Hui Wang and Liang Zhang}
}

@inproceedings{alistarh2017qsgd,
 author = {Alistarh, Dan and Grubic, Demjan and Li, Jerry and Tomioka, Ryota and Vojnovic, Milan},
 booktitle = NIPS,
 editor = {I. Guyon and U. Von Luxburg and S. Bengio and H. Wallach and R. Fergus and S. Vishwanathan and R. Garnett},
 publisher = {Curran Associates, Inc.},
 title = {{QSGD: Communication-Efficient SGD via Gradient Quantization and Encoding}},
 url = {https://proceedings.neurips.cc/paper_files/paper/2017/file/6c340f25839e6acdc73414517203f5f0-Paper.pdf},
 volume = {30},
 year = {2017}
}

@inproceedings{vogels2019powersgd,
 author = {Vogels, Thijs and Karimireddy, Sai Praneeth and Jaggi, Martin},
 booktitle = NIPS,
 editor = {H. Wallach and H. Larochelle and A. Beygelzimer and F. d\textquotesingle Alch\'{e}-Buc and E. Fox and R. Garnett},
 pages = {},
 publisher = {Curran Associates, Inc.},
 title = {{PowerSGD: Practical Low-Rank Gradient Compression for Distributed Optimization}},
 url = {https://proceedings.neurips.cc/paper_files/paper/2019/file/d9fbed9da256e344c1fa46bb46c34c5f-Paper.pdf},
 volume = {32},
 year = {2019}
}

@INPROCEEDINGS{shi2019gtopksparsification,
  author={Shi, Shaohuai and Wang, Qiang and Zhao, Kaiyong and Tang, Zhenheng and Wang, Yuxin and Huang, Xiang and Chu, Xiaowen},
  booktitle={2019 IEEE 39th International Conference on Distributed Computing Systems (ICDCS)}, 
  title={{A Distributed Synchronous SGD Algorithm with Global Top-k Sparsification for Low Bandwidth Networks}}, 
  year={2019},
  pages={2238-2247},
  doi={10.1109/ICDCS.2019.00220}}

@INPROCEEDINGS{dupuis2020layersensitivity,
  author={Dupuis, Etienne and Novo, David and O’Connor, Ian and Bosio, Alberto},
  booktitle={2020 23rd International Symposium on Design and Diagnostics of Electronic Circuits \& Systems (DDECS)}, 
  title={{Sensitivity Analysis and Compression Opportunities in DNNs Using Weight Sharing}}, 
  year={2020},
  pages={1-6},
  doi={10.1109/DDECS50862.2020.9095658}}

@inproceedings{achille2019criticallearningperiods,
  author={Alessandro Achille and Matteo Rovere and Stefano Soatto},
  title={{Critical Learning Periods in Deep Networks}},
  year={2019},
  url={https://openreview.net/forum?id=BkeStsCcKQ},
  booktitle=ICLR
}

@inproceedings{frantar2023gptqaccurateposttrainingquantization,
title={{OPTQ: Accurate Quantization for Generative Pre-trained Transformers}},
author={Elias Frantar and Saleh Ashkboos and Torsten Hoefler and Dan Alistarh},
booktitle=ICLR,
year={2023},
url={https://openreview.net/forum?id=tcbBPnfwxS}
}

@inproceedings{arai2025qep,
  title     = {{Quantization Error Propagation: Revisiting Layer-Wise Post-Training Quantization}},
  author    = {Arai, Yamato and Ichikawa, Yuma},
  booktitle = NIPS,
  year      = {2025}
}

@inproceedings{
ramos20272ptq,
title={{Two-pass Trajectory Calibration for Post-training Quantization}},
author={Josep Peiró Ramos and Ola Karlstad and Adrian Duric and Christina Runkel and Ali Ramezani-Kebrya},
booktitle=ICLR,
year={2027}
}

@inproceedings{shi2020layerwiseadaptivegradientsparsification,
title={{Layer-wise Adaptive Gradient Sparsification for Distributed Deep Learning with Convergence Guarantees}},
author={Shaohuai Shi and Zhenheng Tang and Qiang Wang and Kaiyong Zhao and Xiaowen Chu},
year = "2020",
doi = "10.3233/FAIA200253",
series = "Frontiers in Artificial Intelligence and Applications",
publisher = "IOS Press BV",
pages = "1467--1474",
editor = "\{De Giacomo\}, Giuseppe and Alejandro Catala and Bistra Dilkina and Michela Milano and Senen Barro and Alberto Bugarin and Jerome Lang",
booktitle = "ECAI 2020 - 24th European Conference on Artificial Intelligence, including 10th Conference on Prestigious Applications of Artificial Intelligence, PAIS 2020 - Proceedings"
}

@inproceedings{micikevicius2018mixed,
  title={{Mixed Precision Training}},
  author={Micikevicius, Paulius and Narang, Sharan and Alben, Jonah and Diamos, Gregory and Elsen, Erich and Garcia, David and Ginsburg, Boris and Houston, Michael and Kuchaiev, Oleksii and Venkatesh, Ganesh and others},
  booktitle=ICLR,
  year={2018}
}

@inproceedings{dettmers20158,
  author={Tim Dettmers},
  title={{8-Bit Approximations for Parallelism in Deep Learning}},
  year={2016},
  cdate={1451606400000},
  url={http://arxiv.org/abs/1511.04561},
  booktitle=ICLR,
}

@inproceedings{seide20141,
  title={{1-Bit Stochastic Gradient Descent and its Application to Data-Parallel Distributed Training of Speech DNNs.}},
  author={Seide, Frank and Fu, Hao and Droppo, Jasha and Li, Gang and Yu, Dong},
  booktitle={Interspeech},
  volume={2014},
  pages={1058--1062},
  year={2014},
  organization={Singapore}
}

@inproceedings{bernstein2018signsgd,
  title={{signSGD: Compressed Optimisation for Non-Convex Problems}},
  author={Bernstein, Jeremy and Wang, Yu-Xiang and Azizzadenesheli, Kamyar and Anandkumar, Animashree},
  booktitle=ICML,
  pages={560--569},
  year={2018},
  organization={PMLR}
}

@inproceedings{karimireddy2019error,
  title={{Error Feedback Fixes SignSGD and other Gradient Compression Schemes}},
  author={Karimireddy, Sai Praneeth and Rebjock, Quentin and Stich, Sebastian and Jaggi, Martin},
  booktitle=ICML,
  pages={3252--3261},
  year={2019},
  organization={PMLR}
}

@article{deng2021signgd,
  title={{SignGD with error feedback meets lazily aggregated technique: Communication-efficient algorithms for distributed learning}},
  author={Deng, Xiaoge and Sun, Tao and Liu, Feng and Li, Dongsheng},
  journal={Tsinghua Science and Technology},
  volume={27},
  number={1},
  pages={174--185},
  year={2021},
  publisher={TUP}
}

@inproceedings{tang20211,
  title={{1-bit Adam: Communication Efficient Large-Scale Training with Adam’s Convergence Speed}},
  author={Tang, Hanlin and Gan, Shaoduo and Awan, Ammar Ahmad and Rajbhandari, Samyam and Li, Conglong and Lian, Xiangru and Liu, Ji and Zhang, Ce and He, Yuxiong},
  booktitle=ICML,
  pages={10118--10129},
  year={2021},
  organization={PMLR}
}

@inproceedings{wu2018error,
  title={{Error Compensated Quantized SGD and its Applications to Large-scale Distributed Optimization}},
  author={Wu, Jiaxiang and Huang, Weidong and Huang, Junzhou and Zhang, Tong},
  booktitle=ICML,
  pages={5325--5333},
  year={2018},
  organization={PMLR}
}

@article{wen2017terngrad,
  title={{TernGrad: Ternary Gradients to Reduce Communication in Distributed Deep Learning}},
  author={Wen, Wei and Xu, Cong and Yan, Feng and Wu, Chunpeng and Wang, Yandan and Chen, Yiran and Li, Hai},
  journal=NIPS,
  volume={30},
  year={2017}
}

@article{mishchenko2025distributed,
  title={{Distributed learning with compressed gradient differences}},
  author={Mishchenko, Konstantin and Gorbunov, Eduard and Tak{\'a}{\v{c}}, Martin and Richt{\'a}rik, Peter},
  journal={Optimization Methods and Software},
  volume={40},
  number={5},
  pages={1181--1196},
  year={2025},
  publisher={Taylor \& Francis}
}

@inproceedings{li2020acceleration,
  title={{Acceleration for Compressed Gradient Descent in Distributed and Federated Optimization}},
  author={Li, Zhize and Kovalev, Dmitry and Qian, Xun and Richtarik, Peter},
  booktitle=ICML,
  pages={5895--5904},
  year={2020},
  organization={PMLR}
}

@article{li2021canita,
  title={{CANITA: Faster Rates for Distributed Convex Optimization with Communication Compression}},
  author={Li, Zhize and Richt{\'a}rik, Peter},
  journal=NIPS,
  volume={34},
  pages={13770--13781},
  year={2021}
}

@inproceedings{gorbunov2021marina,
  title={{MARINA: Faster Non-Convex Distributed Learning with Compression}},
  author={Gorbunov, Eduard and Burlachenko, Konstantin P and Li, Zhize and Richt{\'a}rik, Peter},
  booktitle=ICML,
  pages={3788--3798},
  year={2021},
  organization={PMLR}
}

@inproceedings{lim20193lc,
 author = {Lim, Hyeontaek and Andersen, David G and Kaminsky, Michael},
 booktitle = MLSys,
 editor = {A. Talwalkar and V. Smith and M. Zaharia},
 pages = {53--64},
 title = {{3LC: Lightweight and Effective Traffic Compression for Distributed Machine Learning}},
 url = {https://proceedings.mlsys.org/paper_files/paper/2019/file/03004620ea802b9118dd44d69f07af56-Paper.pdf},
 volume = {1},
 year = {2019}
}

@article{cao2022federated,
  title={{A federated deep learning framework for privacy preservation and communication efficiency}},
  author={Cao, Tien-Dung and Truong-Huu, Tram and Tran, Hien and Tran, Khanh},
  journal={Journal of Systems Architecture},
  volume={124},
  pages={102413},
  year={2022},
  publisher={Elsevier}
}

@inproceedings{yu2021cd,
  title={{CD-SGD: Distributed Stochastic Gradient Descent with Compression and Delay Compensation}},
  author={Yu, Enda and Dong, Dezun and Xu, Yemao and Ouyang, Shuo and Liao, Xiangke},
  booktitle={Proceedings of the 50th International Conference on Parallel Processing},
  pages={1--10},
  year={2021}
}

@article{jiang2018linear,
  title={{A Linear Speedup Analysis of Distributed Deep Learning with Sparse and Quantized Communication}},
  author={Jiang, Peng and Agrawal, Gagan},
  journal=NIPS,
  volume={31},
  year={2018}
}

@article{sun2019communication,
  title={{Communication-Efficient Distributed Learning via Lazily Aggregated Quantized Gradients}},
  author={Sun, Jun and Chen, Tianyi and Giannakis, Georgios and Yang, Zaiyue},
  journal=NIPS,
  volume={32},
  year={2019}
}

@article{wang2018atomo,
  title={{ATOMO: Communication-efficient Learning via Atomic Sparsification}},
  author={Wang, Hongyi and Sievert, Scott and Liu, Shengchao and Charles, Zachary and Papailiopoulos, Dimitris and Wright, Stephen},
  journal=NIPS,
  volume={31},
  year={2018}
}

@inproceedings{guo2020accelerating,
  title={{Accelerating Distributed Deep Learning By Adaptive Gradient Quantization}},
  author={Guo, Jinrong and Liu, Wantao and Wang, Wang and Han, Jizhong and Li, Ruixuan and Lu, Yijun and Hu, Songlin},
  booktitle=ICASSP,
  pages={1603--1607},
  year={2020},
  organization={IEEE}
}

@inproceedings{cui2018mqgrad,
  title={{MQGrad: Reinforcement Learning of Gradient Quantization in Parameter Server}},
  author={Cui, Guoxin and Xu, Jun and Zeng, Wei and Lan, Yanyan and Guo, Jiafeng and Cheng, Xueqi},
  booktitle={Proceedings of the 2018 ACM SIGIR International Conference on Theory of Information Retrieval},
  pages={83--90},
  year={2018}
}

@article{mao2022communication,
  title={{Communication-Efficient Federated Learning with Adaptive Quantization}},
  author={Mao, Yuzhu and Zhao, Zihao and Yan, Guangfeng and Liu, Yang and Lan, Tian and Song, Linqi and Ding, Wenbo},
  journal={ACM Transactions on Intelligent Systems and Technology (TIST)},
  volume={13},
  number={4},
  pages={1--26},
  year={2022},
  publisher={ACM New York, NY}
}

@inproceedings{horvoth2022natural,
  title={{Natural Compression for Distributed Deep Learning}},
  author={Horv{\'o}th, Samuel and Ho, Chen-Yu and Horvath, Ludovit and Sahu, Atal Narayan and Canini, Marco and Richt{\'a}rik, Peter},
  booktitle={Mathematical and Scientific Machine Learning},
  pages={129--141},
  year={2022},
  organization={PMLR}
}

@article{ramezani2021nuqsgd,
  title={{NUQSGD: Provably Communication-efficient Data-parallel SGD via Nonuniform Quantization}},
  author={Ramezani-Kebrya, Ali and Faghri, Fartash and Markov, Ilya and Aksenov, Vitalii and Alistarh, Dan and Roy, Daniel M},
  journal=JMLR,
  volume={22},
  number={114},
  pages={1--43},
  year={2021}
}

@inproceedings{lia2020dditive,
  title={{Additive Powers-of-Two Quantization: An Efficient Non-uniform Discretization for Neural Networks}},
  author={Li, Yuhang and Dong, Xin and Wang, Wei},
  booktitle=ICLR,
  year={2020}
}

@article{faghri2020adaptive,
  title={{Adaptive Gradient Quantization for Data-Parallel SGD}},
  author={Faghri, Fartash and Tabrizian, Iman and Markov, Ilia and Alistarh, Dan and Roy, Daniel M and Ramezani-Kebrya, Ali},
  journal=NIPS,
  volume={33},
  pages={3174--3185},
  year={2020}
}

@article{cui2021slashing,
  title={{Slashing Communication Traffic in Federated Learning by Transmitting Clustered Model Updates}},
  author={Cui, Laizhong and Su, Xiaoxin and Zhou, Yipeng and Pan, Yi},
  journal={IEEE Journal on Selected Areas in Communications},
  volume={39},
  number={8},
  pages={2572--2589},
  year={2021},
  publisher={IEEE}
}

@article{stich2018sparsified,
  title={{Sparsified SGD with Memory}},
  author={Stich, Sebastian U and Cordonnier, Jean-Baptiste and Jaggi, Martin},
  journal=NIPS,
  volume={31},
  year={2018}
}

@article{eghlidi2020sparse,
  title={{Sparse Communication for Training Deep Networks}},
  author={Eghlidi, Negar Foroutan and Jaggi, Martin},
  journal={arXiv preprint arXiv:2009.09271},
  year={2020}
}

@article{wangni2018gradient,
  title={{Gradient Sparsification for Communication-Efficient Distributed Optimization}},
  author={Wangni, Jianqiao and Wang, Jialei and Liu, Ji and Zhang, Tong},
  journal=NIPS,
  volume={31},
  year={2018}
}

@article{luo2021novel,
  title={{A Novel Adaptive Gradient Compression Scheme: Reducing the Communication Overhead for Distributed Deep Learning in the Internet of Things}},
  author={Luo, Peng and Yu, F Richard and Chen, Jianyong and Li, Jianqiang and Leung, Victor CM},
  journal={IEEE Internet of Things Journal},
  volume={8},
  number={14},
  pages={11476--11486},
  year={2021},
  publisher={IEEE}
}

@article{barnes2020rtop,
  title={{rTop-k: A Statistical Estimation Approach to Distributed SGD}},
  author={Barnes, Leighton Pate and Inan, Huseyin A and Isik, Berivan and {\"O}zg{\"u}r, Ayfer},
  journal=SAIT,
  volume={1},
  number={3},
  pages={897--907},
  year={2020},
  publisher={IEEE}
}

@inproceedings{shi2019distributed,
  title={{A Distributed Synchronous SGD Algorithm with Global Top-k Sparsification for Low Bandwidth Networks}},
  author={Shi, Shaohuai and Wang, Qiang and Zhao, Kaiyong and Tang, Zhenheng and Wang, Yuxin and Huang, Xiang and Chu, Xiaowen},
  booktitle={2019 IEEE 39th International Conference on Distributed Computing Systems (ICDCS)},
  pages={2238--2247},
  year={2019},
  organization={IEEE}
}

@article{chen2020scalecom,
  title={{ScaleCom: Scalable Sparsified Gradient Compression for Communication-Efficient Distributed Training}},
  author={Chen, Chia-Yu and Ni, Jiamin and Lu, Songtao and Cui, Xiaodong and Chen, Pin-Yu and Sun, Xiao and Wang, Naigang and Venkataramani, Swagath and Srinivasan, Vijayalakshmi Viji and Zhang, Wei and others},
  journal=NIPS,
  volume={33},
  pages={13551--13563},
  year={2020}
}

@article{abrahamyan2021learned,
  title={{Learned Gradient Compression for Distributed Deep Learning}},
  author={Abrahamyan, Lusine and Chen, Yiming and Bekoulis, Giannis and Deligiannis, Nikos},
  journal=TNNLS,
  volume={33},
  number={12},
  pages={7330--7344},
  year={2021},
  publisher={IEEE}
}

@inproceedings{dutta2020discrepancy,
  title={{On the Discrepancy between the Theoretical Analysis and Practical Implementations of Compressed Communication for Distributed Deep Learning}},
  author={Dutta, Aritra and Bergou, El Houcine and Abdelmoniem, Ahmed M and Ho, Chen-Yu and Sahu, Atal Narayan and Canini, Marco and Kalnis, Panos},
  booktitle=AAAI,
  volume={34},
  pages={3817--3824},
  year={2020}
}

@inproceedings{lin2018deep,
  title={{Deep Gradient Compression: Reducing the Communication Bandwidth for Distributed Training}},
  author={Lin, Yujun and Han, Song and Mao, Huizi and Wang, Yu and Dally, Bill},
  booktitle=ICLR,
  year={2018}
}

@inproceedings{aji2017sparse,
  title={{Sparse Communication for Distributed Gradient Descent}},
  author={Aji, Alham and Heafield, Kenneth},
  booktitle={EMNLP 2017: Conference on Empirical Methods in Natural Language Processing},
  pages={440--445},
  year={2017},
  organization={Association for Computational Linguistics (ACL)}
}

@article{fang2019redsync,
  title={{RedSync: Reducing synchronization bandwidth for distributed deep learning training system}},
  author={Fang, Jiarui and Fu, Haohuan and Yang, Guangwen and Hsieh, Cho-Jui},
  journal={Journal of Parallel and Distributed Computing},
  volume={133},
  pages={30--39},
  year={2019},
  publisher={Elsevier}
}

@article{shi2021towards,
  title={{Towards Scalable Distributed Training of Deep Learning on Public Cloud Clusters}},
  author={Shi, Shaohuai and Zhou, Xianhao and Song, Shutao and Wang, Xingyao and Zhu, Zilin and Huang, Xue and Jiang, Xinan and Zhou, Feihu and Guo, Zhenyu and Xie, Liqiang and others},
  journal=MLSys,
  volume={3},
  pages={401--412},
  year={2021}
}

@inproceedings{kuang2019entropy,
  title={{Entropy-Based Gradient Compression for Distributed Deep Learning}},
  author={Kuang, Di and Chen, Mengqiang and Xiao, Danyang and Wu, Weigang},
  booktitle={2019 IEEE 21st International Conference on High Performance Computing and Communications; IEEE 17th International Conference on Smart City; IEEE 5th International Conference on Data Science and Systems (HPCC/SmartCity/DSS)},
  pages={231--238},
  year={2019},
  organization={IEEE}
}

@inproceedings{liu2020gradsa,
  title={{GradSA: Gradient Sparsification and Accumulation for Communication-Efficient Distributed Deep Learning}},
  author={Liu, Bo and Jiang, Wenbin and Zhao, Shaofeng and Jin, Hai and He, Bingsheng},
  booktitle={International Conference on Green, Pervasive, and Cloud Computing},
  pages={77--91},
  year={2020},
  organization={Springer}
}

@inproceedings{chen2020standard,
  title={{Standard Deviation Based Adaptive Gradient Compression For Distributed Deep Learning}},
  author={Chen, Mengqiang and Yan, Zijie and Ren, Jiangtao and Wu, Weigang},
  booktitle={2020 20th IEEE/ACM International Symposium on Cluster, Cloud and Internet Computing (CCGRID)},
  pages={529--538},
  year={2020},
  organization={IEEE}
}

@article{m2021efficient,
  title={{An Efficient Statistical-based Gradient Compression Technique for Distributed Training Systems}},
  author={M Abdelmoniem, Ahmed and Elzanaty, Ahmed and Alouini, Mohamed-Slim and Canini, Marco},
  journal=MLSys,
  volume={3},
  pages={297--322},
  year={2021}
}

@article{ivkin2019communication,
  title={{Communication-efficient Distributed SGD with Sketching}},
  author={Ivkin, Nikita and Rothchild, Daniel and Ullah, Enayat and Stoica, Ion and Arora, Raman and others},
  journal=NIPS,
  volume={32},
  year={2019}
}

@inproceedings{rothchild2020fetchsgd,
  title={{FetchSGD: Communication-Efficient Federated Learning with Sketching}},
  author={Rothchild, Daniel and Panda, Ashwinee and Ullah, Enayat and Ivkin, Nikita and Stoica, Ion and Braverman, Vladimir and Gonzalez, Joseph and Arora, Raman},
  booktitle=ICML,
  pages={8253--8265},
  year={2020},
  organization={PMLR}
}

@article{yu2018gradiveq,
  title={{GradiVeQ: Vector Quantization for Bandwidth-Efficient Gradient Aggregation in Distributed CNN Training}},
  author={Yu, Mingchao and Lin, Zhifeng and Narra, Krishna and Li, Songze and Li, Youjie and Kim, Nam Sung and Schwing, Alexander and Annavaram, Murali and Avestimehr, Salman},
  journal=NIPS,
  volume={31},
  year={2018}
}

@inproceedings{strom2015scalable,
  title     = {{Scalable Distributed DNN Training Using Commodity GPU Cloud Computing}},
  author    = {Nikko Strom},
  year      = {2015},
  booktitle = {{Interspeech 2015}},
  pages     = {1488--1492},
  doi       = {10.21437/Interspeech.2015-354},
  issn      = {2958-1796},
}

@article{basu2019qsparse,
  title={{Qsparse-local-SGD: Distributed SGD with Quantization, Sparsification and Local Computations}},
  author={Basu, Debraj and Data, Deepesh and Karakus, Can and Diggavi, Suhas},
  journal=NIPS,
  volume={32},
  year={2019}
}

@inproceedings{sattler2019sparse,
  title={{Sparse Binary Compression: Towards Distributed Deep Learning with minimal Communication}},
  author={Sattler, Felix and Wiedemann, Simon and M{\"u}ller, Klaus-Robert and Samek, Wojciech},
  booktitle={2019 International Joint Conference on Neural Networks (IJCNN)},
  pages={1--8},
  year={2019},
  organization={IEEE}
}

@inproceedings{hu2021hgc,
  title={{HGC: Hybrid Gradient Compression in Distributed Deep Learning}},
  author={Hu, Kaifan and Wu, Chengkun and Zhu, En},
  booktitle={International Conference on Artificial Intelligence and Security},
  pages={15--27},
  year={2021},
  organization={Springer}
}

@article{malekijoo2021fedzip,
  title={{FEDZIP: A Compression Framework for Communication-Efficient Federated Learning}},
  author={Malekijoo, Amirhossein and Fadaeieslam, Mohammad Javad and Malekijou, Hanieh and Homayounfar, Morteza and Alizadeh-Shabdiz, Farshid and Rawassizadeh, Reza},
  journal={arXiv preprint arXiv:2102.01593},
  year={2021}
}

@article{tsuzuku2018variance,
  title={{Variance-based Gradient Compression for Efficient Distributed Deep Learning}},
  author={Tsuzuku, Yusuke and Imachi, Hiroto and Akiba, Takuya},
  journal={arXiv preprint arXiv:1802.06058},
  year={2018}
}

@inproceedings{chen2018adacomp,
  title={{AdaComp: Adaptive Residual Gradient Compression for Data-Parallel Distributed Training}},
  author={Chen, Chia-Yu and Choi, Jungwook and Brand, Daniel and Agrawal, Ankur and Zhang, Wei and Gopalakrishnan, Kailash},
  booktitle=AAAI,
  volume={32},
  year={2018}
}

@inproceedings{lu2018multi,
  title={{Multi-stage Gradient Compression: Overcoming the Communication Bottleneck in Distributed Deep Learning}},
  author={Lu, Qu and Liu, Wantao and Han, Jizhong and Guo, Jinrong},
  booktitle={International Conference on Neural Information Processing},
  pages={107--119},
  year={2018},
  organization={Springer}
}

@article{xu2021deepreduce,
  title={{DeepReduce: A Sparse-tensor Communication Framework for Federated Deep Learning}},
  author={Xu, Hang and Kostopoulou, Kelly and Dutta, Aritra and Li, Xin and Ntoulas, Alexandros and Kalnis, Panos},
  journal=NIPS,
  volume={34},
  pages={21150--21163},
  year={2021}
}

@inproceedings{jiang2018sketchml,
  title={{SketchML: Accelerating Distributed Machine Learning with Data Sketches}},
  author={Jiang, Jiawei and Fu, Fangcheng and Yang, Tong and Cui, Bin},
  booktitle={Proceedings of the 2018 International Conference on Management of Data},
  pages={1269--1284},
  year={2018}
}

@article{tang2018communication,
  title={{Communication Compression for Decentralized Training}},
  author={Tang, Hanlin and Gan, Shaoduo and Zhang, Ce and Zhang, Tong and Liu, Ji},
  journal=NIPS,
  volume={31},
  year={2018}
}

@inproceedings{koloskova2019decentralized,
  title={{Decentralized Stochastic Optimization and Gossip Algorithms with Compressed Communication}},
  author={Koloskova, Anastasia and Stich, Sebastian and Jaggi, Martin},
  booktitle=ICML,
  pages={3478--3487},
  year={2019},
  organization={PMLR}
}

@inproceedings{zhang2020communication,
  title={{Communication-Efficient Network-Distributed Optimization with Differential-Coded Compressors}},
  author={Zhang, Xin and Liu, Jia and Zhu, Zhengyuan and Bentley, Elizabeth S},
  booktitle={IEEE INFOCOM 2020-IEEE Conference on Computer Communications},
  pages={317--326},
  year={2020},
  organization={IEEE}
}

@inproceedings{alistarh_convergence_2018,
 author = {Alistarh, Dan and Hoefler, Torsten and Johansson, Mikael and Konstantinov, Nikola and Khirirat, Sarit and Renggli, Cedric},
 booktitle = NIPS,
 editor = {S. Bengio and H. Wallach and H. Larochelle and K. Grauman and N. Cesa-Bianchi and R. Garnett},
 publisher = {Curran Associates, Inc.},
 title = {{The Convergence of Sparsified Gradient Methods}},
 url = {https://proceedings.neurips.cc/paper_files/paper/2018/file/314450613369e0ee72d0da7f6fee773c-Paper.pdf},
 volume = {31},
 year = {2018}
}

@inproceedings{rakhlin2012making,
author = {Rakhlin, Alexander and Shamir, Ohad and Sridharan, Karthik},
title = {{Making Gradient Descent Optimal for Strongly Convex Stochastic Optimization}},
year = {2012},
isbn = {9781450312851},
publisher = {Omnipress},
address = {Madison, WI, USA},
booktitle = ICML,
pages = {1571–1578},
numpages = {8},
location = {Edinburgh, Scotland},
series = {ICML'12}
}

@article{beznosikov2023biased,
	title = {{On Biased Compression for Distributed Learning}},
	language = {en},
	author = {Beznosikov, Aleksandr and Horváth, Samuel and Richtárik, Peter and Safaryan, Mher},
    journal = JMLR,
    year = {2023},
    volume = {24},
    pages = {1-50}
}

@inproceedings{yu2024cauchy,
  title={{Cauchy-Schwarz Divergence Information Bottleneck for Regression}},
  author={Yu, Shujian and Yu, Xi and L{\o}kse, Sigurd and Jenssen, Robert and Principe, Jose C},
  booktitle=ICLR,
  year={2024}
}

@article{gretton2012kerneltwosampletest,
  author  = {Arthur Gretton and Karsten M. Borgwardt and Malte J. Rasch and Bernhard Sch{{\"o}}lkopf and Alexander Smola},
  title   = {{A Kernel Two-Sample Test}},
  journal = JMLR,
  year    = {2012},
  volume  = {13},
  number  = {25},
  pages   = {723-773},
  url     = {http://jmlr.org/papers/v13/gretton12a.html}
}

@inproceedings{markov2022cgx,
author = {Markov, Ilia and Ramezanikebrya, Hamidreza and Alistarh, Dan},
title = {{CGX: Adaptive System Support for Communication-Efficient
Deep Learning}},
year = {2022},
isbn = {9781450393409},
publisher = {Association for Computing Machinery},
address = {New York, NY, USA},
url = {https://doi.org/10.1145/3528535.3565248},
doi = {10.1145/3528535.3565248},
booktitle = {Proceedings of the 23rd ACM/IFIP International Middleware Conference},
pages = {241–254},
numpages = {14},
location = {Quebec, QC, Canada},
series = {Middleware '22}
}

@inproceedings{renggli2019sparcml,
author = {Renggli, Cedric and Ashkboos, Saleh and Aghagolzadeh, Mehdi and Alistarh, Dan and Hoefler, Torsten},
title = {{SparCML: High-Performance Sparse Communication
for Machine Learning}},
year = {2019},
isbn = {9781450362290},
publisher = {Association for Computing Machinery},
address = {New York, NY, USA},
url = {https://doi.org/10.1145/3295500.3356222},
doi = {10.1145/3295500.3356222},
booktitle = {Proceedings of the International Conference for High Performance Computing, Networking, Storage and Analysis},
articleno = {11},
numpages = {15},
location = {Denver, Colorado},
series = {SC '19}
}

@inproceedings{agarwal2021accordion,
 author = {Agarwal, Saurabh and Wang, Hongyi and Lee, Kangwook and Venkataraman, Shivaram and Papailiopoulos, Dimitris},
 booktitle = MLSys,
 editor = {A. Smola and A. Dimakis and I. Stoica},
 pages = {55--80},
 title = {{Adaptive Gradient Communication via Critical Learning Regime Identification}},
 url = {https://proceedings.mlsys.org/paper_files/paper/2021/file/acd593d2db87a799a8d3da5a860c028e-Paper.pdf},
 volume = {3},
 year = {2021}
}

@inproceedings{frankle2020early,
    title={{The Early Phase of Neural Network Training}},
    author={Jonathan Frankle and David J. Schwab and Ari S. Morcos},
    booktitle=ICLR,
    year={2020},
    url={https://openreview.net/forum?id=Hkl1iRNFwS}
}

@article{ben2019demystifying,
  title={{Demystifying Parallel and Distributed Deep Learning: An In-depth Concurrency Analysis}},
  author={Ben-Nun, Tal and Hoefler, Torsten},
  journal={ACM Computing Surveys (CSUR)},
  volume={52},
  number={4},
  pages={1--43},
  year={2019},
  publisher={ACM New York, NY, USA}
}

@article{kullbackleibler1951information,
 ISSN = {00034851},
 URL = {http://www.jstor.org/stable/2236703},
 author = {S. Kullback and R. A. Leibler},
 journal = {The Annals of Mathematical Statistics},
 number = {1},
 pages = {79--86},
 publisher = {Institute of Mathematical Statistics},
 title = {{On Information and Sufficiency}},
 urldate = {2026-05-04},
 volume = {22},
 year = {1951}
}

@InProceedings{he2016resnet,
author = {He, Kaiming and Zhang, Xiangyu and Ren, Shaoqing and Sun, Jian},
title = {{Deep Residual Learning for Image Recognition}},
booktitle = CVPR,
month = {June},
year = {2016}
}

@article{krizhevsky2009cifar,
  title={{Learning Multiple Layers of Features from Tiny Images}},
  author={Krizhevsky, Alex},
  year={2009},
  journal = {University of Toronto},
}

@INPROCEEDINGS{deng2009imagenet,
  author={Deng, Jia and Dong, Wei and Socher, Richard and Li, Li-Jia and Kai Li and Li Fei-Fei},
  booktitle=CVPR, 
  title={{ImageNet: A Large-Scale Hierarchical Image Database}}, 
  year={2009},
  doi={10.1109/CVPR.2009.5206848}}

@misc{nvidia2020dle,
  author       = {{NVIDIA}},
  title        = {{NVIDIA Deep Learning Examples for Tensor Cores}},
  year         = {2020},
  howpublished = {\url{https://github.com/NVIDIA/DeepLearningExamples}}
}

@inproceedings{wikitext,
title={{Pointer Sentinel Mixture Models}},
author={Stephen Merity and Caiming Xiong and James Bradbury and Richard Socher},
booktitle=ICLR,
year={2017},
url={https://openreview.net/forum?id=Byj72udxe}
}

@misc{hinton2015distilling,
      title={{Distilling the Knowledge in a Neural Network}}, 
      author={Geoffrey Hinton and Oriol Vinyals and Jeff Dean},
      year={2015},
      eprint={1503.02531},
      archivePrefix={arXiv},
      primaryClass={stat.ML},
      url={https://arxiv.org/abs/1503.02531}, 
}
\bibliographystyle{iclr2027_conference}

\appendix
\newpage

\section{Related work}\label{app:related_work}

\subsection{Gradient compression schemes}

To alleviate the communication bottleneck in distributed data-parallel training, a wide variety of gradient compression techniques have been proposed \citep{wang2023compressionsurvey}. Communication compression techniques are grouped into quantization, sparsification, low-rank matrix decomposition, hybrid compression and context specific schemes.

\textbf{Quantization.} Communication quantization reduces the accuracy of each element that is communicated and therefore reduces communication overhead. Quantization techniques include truncated expressions like FP16~\citep{micikevicius2018mixed}, 8-bit approximations~\citep{dettmers20158}, 1-Bit SGD~\citep{seide20141}, SignSGD~\citep{bernstein2018signsgd}, SignNUM~\citep{bernstein2018signsgd}, EFSignSGD~\citep{karimireddy2019error}, LE-SignSGD~\citep{deng2021signgd} and 1-Bit Adam~\citep{tang20211}. In the family of uniform quantization schemes, 
\citet{alistarh2017qsgd} introduced QSGD, a family of quantization schemes that balance communication bandwidth and convergence rate, giving a theoretically grounded trade-off between the two. Other uniform quantization techniques include ECQ-SGD~\citep{wu2018error}, TernGrad~\citep{wen2017terngrad}, DIANA~\citep{mishchenko2025distributed}, ADIANA~\citep{li2020acceleration}, CANITA~\citep{li2021canita}, MARINA~\citep{gorbunov2021marina}, 3LC~\citep{lim20193lc}, FedPC~\citep{cao2022federated}, CD-SGD~\citep{yu2021cd}, PQASGD~\citep{jiang2018linear}, LAQ~\citep{sun2019communication}, ATOMO~\citep{wang2018atomo}, AdaQS~\citep{guo2020accelerating}, MQGRad~\citep{cui2018mqgrad} and AQG~\citep{mao2022communication}. As the normalized gradient distribution is usually not uniform, non-uniform quantization schemes like NC~\citep{horvoth2022natural}, NUQSGD~\citep{ramezani2021nuqsgd}, APoT~\citep{lia2020dditive}, ALQ~\citep{faghri2020adaptive}, MUSCS~\citep{cui2021slashing}, and Q-GenX~\citep{ramezanikebrya2023qgenx} have been developed. Related methods have also been developed in post-training model quantization~\citep{frantar2023gptqaccurateposttrainingquantization, arai2025qep, ramos20272ptq}.

\textbf{Sparsification.} Sparsification schemes reduce communication by transmitting only a subset of gradient coordinates. Probabilistic sparsification schemes like random-K~\citep{stich2018sparsified}, Block-Random-K~\citep{eghlidi2020sparse}, GradSparse~\citep{wangni2018gradient} and Probcomp-LPAC~\citep{luo2021novel} select each element according to its probability. Magnitude sparsification in contrast selects gradients based on their absolute value. Magnitude based sparsification schemes include rTop-k~\citep{barnes2020rtop}, gTop-k~\citep{shi2019distributed}, Scalecom~\citep{chen2020scalecom}, LGC~\citep{abrahamyan2021learned}, Threshold-v~\citep{dutta2020discrepancy}, DGC~\citep{lin2018deep}, GradDrop~\citep{aji2017sparse}, RedSync~\citep{fang2019redsync}, MSTop-k~\citep{shi2021towards}, EGC~\citep{kuang2019entropy}, GradSA~\citep{liu2020gradsa}, SDAGC~\citep{chen2020standard}, SIDCo~\citep{m2021efficient}, Sketched-SGD~\citep{ivkin2019communication} and FetchSGD~\citep{rothchild2020fetchsgd}.

\textbf{Low-rank approximation.} Low-rank approximation schemes, such as PowerSGD~\citep{vogels2019powersgd} and GradiVeQ~\citep{yu2018gradiveq}, project the gradient matrix into a lower-dimensional subspace. PowerSGD assumes the gradient matrix is low-rank and decomposes it into two smaller matrices using power iteration, significantly reducing the number of parameters transmitted. 

\textbf{Hybrid compression schemes.} To minimize both communication overhead and maintain performance, approaches like Sparse one-bit quantization~\citep{strom2015scalable}, Qsparse-local-SGD~\citep{basu2019qsparse}, SBC~\citep{sattler2019sparse}, HGC~\citep{hu2021hgc}, FEDZIP~\citep{malekijoo2021fedzip}, Variance-based Compression~\citep{tsuzuku2018variance} and AdaComp~\citep{chen2018adacomp} combine sparsification and quantization schemes. Other hybrid compression schemes include MGC~\citep{lu2018multi} which uses dynamic combination with training, DeepReduce~\citep{xu2021deepreduce} where sparse gradients are approximated and SketchML~\citep{jiang2018sketchml} with sketch-based quantization on no-zero gradients.

\textbf{Context-specific compression.} In addition to the previously mentioned compression schemes, there exist schemes tailored towards specific environments such as communication architecture, resource environment and application (see e.g., \citet{tang2018communication}, \citet{koloskova2019decentralized}, \citet{zhang2020communication}).

Crucially, many lossy compression techniques rely on \emph{error feedback} \citep{karimireddy2019error}, where the compression error is accumulated locally and added to the gradient in the next step to ensure convergence.

\subsection{Layer-wise adaptive compression}

While the aforementioned methods are effective, they are typically applied uniformly across all layers of the neural network. This neglects the inherent heterogeneity of deep learning models, where layers differ vastly in parameter count and sensitivity to noise. \citet{shi2020layerwiseadaptivegradientsparsification} identified this limitation and proposed Layer-wise Adaptive Gradient Sparsification (LAGS-SGD), which selects different sparsification thresholds for different layers. Accordion~\citep{agarwal2021accordion} identifies critical learning regimes in which compression-induced gradient errors can have irrecoverable detrimental impact on model training~\citep{achille2019criticallearningperiods, frankle2020early}, and sets layer-wise compression parameters to adaptively avoid too much compression while in such critical regimes. \citet{alimohammadi2022greco} introduced \lgreco{}, a rigorous framework for layer-wise adaptive compression applicable to both quantization, sparsification and low-rank approximation approaches. Unlike heuristic approaches, \lgreco{} formulates the selection of compression parameters (e.g., bit-width or sparsity level) as a convex optimization problem. It uses a dynamic programming algorithm to automatically determine the optimal per-layer compression settings that maximize the compression ratio subject to a global error constraint. They also show that \lgreco{} can be combined with Accordion by using Accordion's selected compression parameters as a basis for the global error constraint. However, \lgreco{} relies on the $L_2$ norm of the gradient error ($\|\mathbf{G}_\ell - \mathbf{\tilde{G}}_\ell^{(c)}\|_2^2$) as its optimization measure. While this minimizes numerical deviation, it may not preserve the functional behavior of the layer after updating it with compressed gradients. \citet{nguyen2025qoda} proposed Quantized Optimistic Dual Averaging (QODA), a layer-wise quantization framework which incorporates the statistical heterogeneity across layers to dynamically adapt the quantization level per layer over the course of training, which they incorporate with \lgreco{} in their experiments. Most recently, \citet{essoullami2026legacy} proposed LEGACY, a lightweight framework that performs rule-based scheduling of layer-wise compression parameters during training, based on two heuristic observations: the model tends to be more sensitive to compression earlier in training, and larger, over-parameterized layers tend to be better candidates for aggressive compression. However, to precisely decide a combination of per-layer compression levels, this approach requires beforehand knowledge of at which points during training one expects compression sensitivity to change, as well as how layer size correlates to compression sensitivity (it is not given that these perfectly correlate). This is highly individual for different model architectures and layers, and requires extensive hyperparameter tuning, while several of the aforementioned methods detect this automatically.

\newpage
\section{Proof of convergence of layer-wise gradient compression schemes}
\label{app:proof_convergence}
\subsection{Preliminaries}
In the following, the notation $[i]$ for any $i\in\mathbb{N}$ abbreviates the set $\{1,\ldots, i\}$.
 
We consider a distributed data-parallel learning setting, with $P\in\mathbb{N}$ separate computation nodes. At each iterate $x_t$, each node $p\in[P]$ computes  a stochastic gradient $G^p(x_t)$. These gradients are then compressed by the compression operator $S:\mathbb{R}^d\to\mathbb{R}^d$, and averaged to perform the step in stochastic gradient descent. To ensure convergence while using biased compression operators, each computation node stores the accumulated differences between the compressed and uncompressed gradients in an error feedback term $m^p$. More precisely, given an objective function $f:\mathbb{R}^d\to\mathbb{R}$, and a starting point $x_0\in\mathbb{R}^d$, and initial error feedback $m_0^{p,(\ell)}=0$, the LAGS-SGD performs the following steps.
\begin{equation*}
    \begin{split}
        g^p_t &= m_t^p + \alpha_tG^p(x_t)\\
        x_{t+1} &= x_t - \frac{1}{P}\sum_{p=1}^P S(g_t^p)\\
        m_{t+1}^p &= g_t^p - S(g_t^p)
    \end{split}
\end{equation*}
Let $\mathcal{F}_t$ denote the $\sigma$-algebra generated by all randomness up to and including the computation of $x_t$ and $m_t^p$, $p\in[P]$, and write $\mathbb{E}_t := \mathbb{E}[\,\cdot\mid\mathcal{F}_t]$. Throughout, the stochastic gradients are assumed to be unbiased, i.e., $\mathbb{E}_t G^p(x_t) = \nabla f(x_t)$ for all $p\in[P]$. Moreover, $\mathbb{E}_S$ denotes the expectation with respect to the randomness of the compression operator at step $t$, conditional on $\mathcal{F}_t$ and the stochastic gradients $G^p(x_t)$, $p\in[P]$.
 
\begin{definition}[Contracting compression operator]
    A possibly randomized operator $S:\mathbb{R}^d\to \mathbb{R}^d$ is a \textit{contracting compression operator} if there exists a $c \geq 1$ such that for all $v\in\mathbb{R}^d$
    \begin{equation*}
        \mathbb{E}\lVert v - S(v)\rVert^2 \leq \left(1-\frac{1}{c}\right)\lVert v\rVert^2.
    \end{equation*}
\end{definition}
\begin{definition}[Layer-wise contracting compression operator]
    A possibly randomized operator $S:\mathbb{R}^d\to \mathbb{R}^d$ is a \textit{layer-wise contracting compression operator} if
    \begin{itemize}
        \item there exists a partition of the parameter space dimension $\{1, \dots, d\} = I_1 \,\dot\cup\, \dots \,\dot\cup\, I_L$, such that for each layer $\ell$, there is an operator $S\lp:\mathbb{R}^{I_l} \to \mathbb{R}^{I_l}$ with $S\lp(x_{I_\ell}) = S(x)_{I_\ell}$ for all $x \in \mathbb{R}^d$,
        \item and $S\lp$ is a contracting compression operator with constant $c\lp \geq 1$.
    \end{itemize}
    Let $c_\mathrm{max} := \underset{\ell\in[L]}{\max}\, c\lp$ denote the maximal compression rate among the layers.
\end{definition}
 
We now establish that both layer-wise top-$k$ sparsification, layer-wise Rand-k sparsification, and, under appropriate scaling, layer-wise quantization are layer-wise contracting compression operators.
\begin{proposition} \label{prop:topk_contracting}
    Let $S$ be the layer-wise top-$k$ sparsification operator, or the layer-wise Rand-k sparsification operator that keeps $k\lp>0$ elements from the $d\lp$-dimensional layer $\ell$ for all layers $\ell\in [L]$. Defining the compression constant $c\lp := d\lp/k\lp$, $S$ is a layer-wise contracting compression operator with compression levels $(c\lp)_{\ell\in [L]}$.
\end{proposition}
\begin{proof}
    $S$ is compressing layer-wise as it is constructed from sparsification operators for each individual layer. A proof of the contraction property of each operator $S\lp$ with constant $c\lp$ can be found in \citep[Lemma A.1]{stich2018sparsified}.
\end{proof}
Next, we discuss the quantization operator for a single layer. As introduced by \citet{alistarh2017qsgd}, the quantization operator $S$ with quantization level $s\in\mathbb{N}$ compresses a vector $x\in\mathbb{R}^d$ by setting
\begin{equation*}
    S(x)_i = \lVert x\rVert\cdot \mathrm{sgn}(x_i)\cdot \zeta_i(x, s),
\end{equation*}
where $\zeta_i(x, s)$ is a random variable defined as follows. For $x\neq 0$, we find an integer $0\leq k< s$ such that $\lvert x_i\rvert/\lVert x\rVert\in [k/s, (k+1)/s]$. With that, we define
\begin{equation*}
    \zeta_i(x, s) := \begin{cases}
        \frac{k}{s} &\text{with probability } 1 - p(\frac{\lvert x_i\rvert}{\lVert x\rVert}, s)\\
        \frac{k+1}{s} &\text{with probability } p(\frac{\lvert x_i\rvert}{\lVert x\rVert}, s)
    \end{cases}
\end{equation*}
where $p(a,s) := as-k$, and we set $S(0) := 0$. This operation rounds each normalized absolute coordinate at random to the next higher or lower quantization step, with a probability that ensures that the expectation remains the original absolute coordinate.
 
\citet[Lemma 3.1]{alistarh2017qsgd} prove that $S$ is unbiased, i.e. $\mathbb{E}(S(x)) = x$, and for the variance it holds that
\begin{equation*}
    \mathbb{E}\lVert S(x) - x\rVert^2\leq\varepsilon\lVert x \rVert^2.
\end{equation*}
where
\begin{equation*}
    \varepsilon := \min\left(\frac{d}{s^2}, \frac{\sqrt{d}}{s}\right).
\end{equation*}
A layer-wise quantization operator $S$ is constructed by assigning each layer $\ell$ a quantization operator $S\lp$. As the next proposition shows, after appropriate scaling of each layer-individual operator, the quantization operator becomes a layer-wise contracting compression operator, consisting of $L$ operators $S\lp$.
\begin{proposition} \label{prop:quantization_contracting}
    Let $S$ be the operator that applies quantization individually to each layer, using quantization levels $s\lp$. We define
    \begin{equation*}
        \varepsilon\lp := \min\left(\frac{d\lp}{s^{(\ell)2}}, \frac{\sqrt{d\lp}}{s\lp}\right).
    \end{equation*}
    Then, the operator $\Tilde{S}$ that results from scaling each layer operator $S\lp$ by $1/(\varepsilon\lp + 1)$ is a layer-wise contracting compression operator with compression levels $c\lp = \varepsilon\lp + 1$.
\end{proposition}
\begin{proof}
    The operator acts layer-wise by its definition. Let $S\lp$ be the operator for layer $\ell$. We have
    \begin{equation*}
        \begin{split}
            \mathbb{E}\lVert S\lp(x)\rVert^2 \leq (\varepsilon\lp + 1)\lVert x\rVert^2
        \end{split}
    \end{equation*}
    Applying Theorem 7 from \citep{beznosikov2023biased} with $\lambda = 1/(\varepsilon\lp + 1)$ to $S\lp$ proves that $\Tilde{S}\lp := \lambda S\lp$ is a contracting compression operator with constant $c\lp = \varepsilon\lp + 1$, as 
    \begin{equation*}
        \frac{1}{\lambda(2 - \lambda (\varepsilon\lp+1))} = \frac{1}{\lambda} = \varepsilon\lp + 1.
    \end{equation*}
\end{proof}
 
The fact that the compression takes place at each node separately complicates the theoretical analysis of the algorithm. The key difficulty in the proof is that the compression operator is applied locally instead of to the full stochastic gradient. It is therefore necessary to make some analytical assumptions on the compressed gradients, to ensure that the arithmetic mean of the transmitted compressed vectors is not too dissimilar to the compressed mean of their uncompressed counterparts. Such assumptions are key in proving that a general compression scheme converges. The first assumption is generalized from \citep{alistarh_convergence_2018}.
\begin{assumption}\label{ass:error_diff}
    There exists some $\xi > 0$ such that for the iterates $(x_t)$ of the algorithm it holds for each layer $\ell\in[L]$ that
    \begin{equation*}
        \begin{split}
            &\,\mathbb{E}_S\Big\lVert S^{(\ell)}\left(\frac{1}{P}\sum_{p=1}^P (m_t^{p,(\ell)} + \alpha_t G^{p,(\ell)}(x_t))\right) - \frac{1}{P}\sum_{p=1}^P S^{(\ell)}(m_t^{p,(\ell)} + \alpha_t G^{p,(\ell)}(x_t))\Big\rVert^2 \\ \leq& \,\xi^2 \lVert\alpha_t G^{(\ell)}(x_t)\rVert^2,
        \end{split}
    \end{equation*}
    with the expectation taken with respect to the randomness in $S$.
\end{assumption}
For deterministic operators such as top-$k$ sparsification, the expectation in Assumption~\ref{ass:error_diff} is trivial, and the assumption is equivalent to that of \citet{alistarh_convergence_2018}. For randomized operators, it is stronger than the corresponding first-moment condition $\mathbb{E}_S\lVert\cdot\rVert\leq\xi\lVert\alpha_tG^{(\ell)}(x_t)\rVert$, by Jensen's inequality.
Alternatively, we prove the theorems under the following assumption, which is based on \citet{shi2020layerwiseadaptivegradientsparsification}.
\begin{assumption}\label{ass:error_variance}
    For the sequence of iterates $(x_t)$ that are computed by the algorithm and for each layer $\ell \in [L]$, it holds that
    \begin{equation*}
        \begin{split}
            &\mathbb{E}_S\Big\lVert \frac{1}{P} \sum_{p=1}^P(m_t^{p, (\ell)} + \alpha_tG^{p, (\ell)}(x_t)) - \frac{1}{P}\sum_{p=1}^P S\lp(m_t^{p, (\ell)} + \alpha_t G^{p, (\ell)}(x_t))\Big\rVert^2\\
            \leq
            &\mathbb{E}_S \Big\lVert \frac{1}{P} \sum_{p=1}^P(m_t^{p, (\ell)} + \alpha_tG^{p, (\ell)}(x_t)) - S\lp\left(\frac{1}{P}\sum_{p=1}^P (m_t^{p, (\ell)} + \alpha_t G^{p, (\ell)}(x_t))\right)\Big\rVert^2.
        \end{split}
    \end{equation*}
\end{assumption}

Having established the preliminaries, we state the main theorem.
\begin{theorem}\label{th:main}
    Let $f:\mathbb{R}^d\to \mathbb{R}$ be a $\mu$-strongly convex objective function with minimizer $x^*$, where the layer-wise gradients of the iterates $x_t$ uniformly satisfy $\mathbb{E}\lVert G\lp(x_t)\rVert^2 \leq M\lp$ for all $\ell\in [L]$. Let the learning rates be given by $\alpha_t=8/(\mu(t+a))$ for some $a\geq 8c_\mathrm{max}$. Let $(\delta_t)_{t=0}^{T-1}$ be defined as $\delta_t = (t+a)^2/S_T$ where $S_T = \sum_{t=0}^{T-1}(t+a)^2$. Let the average iterate be defined as $\Bar{x}_T = \sum_{t=0}^{T-1}\delta_tx_t$. If Assumption~\ref{ass:error_diff} or Assumption~\ref{ass:error_variance} holds, the iterates satisfy
    \begin{equation*}
    \begin{aligned}
            \mathbb{E}f(\Bar{x}_T) - f(x^*)
            &\leq  \frac{a^3\sum_{\ell=1}^LM\lp}{4\mu S_T} + \frac{4T(T+2a)}{\mu S_T} \left(\frac{B}{2}\sum_{\ell=1}^Lc\lp M\lp + \frac{1}{2}\sum_{\ell=1}^LM\lp\right) \\ 
            &  + \frac{CT}{\mu S_T}\left(\sum_{\ell=1}^Lc^{(\ell)2}M\lp\right),
    \end{aligned}
    \end{equation*}
    where $B = 9$ and $C = 256$ if Assumption~\ref{ass:error_variance} holds, and $B= 4(6\xi^2 + 7) + 1$ and $C = 128(6\xi^2+7) $ if Assumption~\ref{ass:error_diff} holds.
\end{theorem}
 
An immediate consequence of Theorem~\ref{th:main} is the following corollary.
\begin{corollary} \label{cor:convex_bound}
    Let the assumptions of Theorem~\ref{th:main} be met with $a=8c_\mathrm{max}$. Then, it holds that
    \begin{equation*}
        \begin{split}
            \mathbb{E}f(\Bar{x}_T) - f(x^*)
            &\leq \mathcal{O}\left(\frac{\sum_{\ell=1}^LM\lp}{\mu T}\right) + \mathcal{O}\left(\frac{\sum_{\ell=1}^Lc\lp M\lp}{\mu T}\right) \\
            &+ \mathcal{O}\left(\frac{c_\mathrm{max}\sum_{\ell=1}^Lc\lp M\lp}{\mu T^2}\right)
            + \mathcal{O}\left(\frac{\sum_{\ell=1}^Lc^{(\ell)2} M\lp}{\mu T^2}\right)\\
            &+ \mathcal{O}\left(\frac{c_\mathrm{max}^3\sum_{\ell=1}^LM\lp}{\mu T^3}\right).
        \end{split}
    \end{equation*}
\end{corollary}
As shown by \citet{stich2018sparsified}, this follows from the fact that $S_T\geq T^3/3$; the term of order $c_\mathrm{max}\sum_{\ell=1}^LM\lp/(\mu T^2)$ arising from the second summand of Theorem~\ref{th:main} is dominated by the third term above, since $c\lp\geq1$.
 
\begin{theorem}\label{th:smooth_function}
    Let $f:\mathbb{R}^d\to\mathbb{R}$ be a $\beta$-smooth objective function with a global minimum at $x^*$ where the layer-wise gradients of the iterates $x_t$ uniformly satisfy $\mathbb{E}\lVert G\lp(x_t)\rVert^2 \leq M\lp$ for all $\ell\in [L]$. Let the learning rate $(\alpha_t)_{t\in\mathbb{N}_0}$ satisfy $\alpha_t^2/\alpha_{t+1}^2\leq 4/(4-1/c_\mathrm{max})$. If Assumption~\ref{ass:error_diff} or Assumption~\ref{ass:error_variance} holds, the iterates satisfy
    \begin{equation*}
    \begin{aligned}
        \frac{\sum_{t=0}^{T-1}\alpha_t\mathbb{E}\lVert \nabla f(x_t)\rVert^2}{\sum_{t=0}^{T-1}\alpha_t}&\leq\frac{4(f(x_0) - f(x^*))}{3\sum_{t=0}^{T-1}\alpha_t} + \frac{2\beta\sum_{t=0}^{T-1}\alpha_t^2\sum_{\ell=1}^LM\lp}{3\sum_{t=0}^{T-1}\alpha_t} \\
        &+ \frac{\Tilde{B}\beta^2\sum_{t=0}^{T-1}\alpha_t^3\sum_{\ell=1}^Lc^{(\ell)2}M\lp}{3\sum_{t=0}^{T-1}\alpha_t},
    \end{aligned}
    \end{equation*}
    where $\Tilde{B} = 32$ if Assumption~\ref{ass:error_variance} holds, and $\Tilde{B} = 16(6\xi^2+7)$ if Assumption~\ref{ass:error_diff} holds.
\end{theorem}
Using this theorem, we get the following rates on the upper bounds.
\begin{corollary} \label{cor:nonconvex_bound}
    Let the assumptions of Theorem~\ref{th:smooth_function} be met, and the learning rates be chosen as $\alpha_t = \theta/\sqrt{T}$ for some $\theta > 0$. Then, we have that
    \begin{equation*}
        \frac{1}{T}\sum_{t=0}^{T-1}\mathbb{E}\lVert \nabla f(x_t)\rVert^2\leq\mathcal{O}\left(\frac{1}{\theta\sqrt{T}}\right) + \mathcal{O}\left(\frac{\beta\theta\sum_{\ell=1}^LM\lp}{\sqrt{T}}\right) + \mathcal{O}\left(\frac{\Tilde{B}\beta^2\theta^2\sum_{\ell=1}^Lc^{(\ell)2}M\lp}{T}\right).
    \end{equation*}
\end{corollary}
This result is unsurprising in light of the analysis in \citep[Theorem 2]{karimireddy2019error}, which established the same rate for SGD variants with error feedback.

\begin{remark}[Scope of the convergence guarantees]\label{rem:scope}
Theorems~\ref{th:main} and~\ref{th:smooth_function} apply to distributed SGD with error feedback as defined above, with unbiased stochastic gradients, initial error feedback $m_0^p = 0$, and a fixed profile of layer-wise contracting compression operators. This covers layer-wise top-$k$ and random-$k$ sparsification (Proposition~\ref{prop:topk_contracting}) and scaled layer-wise quantization (Proposition~\ref{prop:quantization_contracting}). It also covers exact rank-$r$ truncation of an $m\times n$ gradient matrix, which by the Eckart--Young theorem is contracting with $c = \min(m,n)/r$. \psgd{} with a single power iteration, as used in our experiments, only approximates this truncation and is not covered.

The bounds hold for any admissible profile and do not depend on the error measure, the measurement space, or the error budget used to select it. They should therefore be read as a guarantee that the profiles selected by \AlgName{} lead to convergence in this setting, not as a justification of a particular error measure.

These guarantees extend to profiles that change during training. Suppose that at step $t$, the operator $S_t^{(\ell)}$ applied to layer $\ell$ is contracting with constant $c_t^{(\ell)}$ and is chosen based only on information available before step $t$, i.e., its choice is $\mathcal{F}_t$-measurable, and that Assumption~\ref{ass:error_diff} or Assumption~\ref{ass:error_variance} holds for the operators in use at each step. Let $\bar c^{(\ell)}$ denote the largest contraction constant among the finitely many configurations available to layer $\ell$, so that $c_t^{(\ell)}\leq\bar c^{(\ell)}$ for all $t$. The identity relating the averaged error feedback to $x_t - \Tilde{x}_t$ in the proof of Lemma~\ref{lemma:bound_on_m_error_variance} does not use that $S$ is fixed, and Lemma~\ref{lemma:averaged_contraction} applies conditionally on $\mathcal{F}_t$ with the operator in use at step $t$. Since the coefficients in the resulting recursions for $\mathbb{E}\lVert x_t\lp - \Tilde{x}_t\lp\rVert^2$ are nondecreasing in the contraction constant, the recursions hold with $c_t^{(\ell)}$ replaced by $\bar c^{(\ell)}$. Hence, Lemmas~\ref{lemma:bound_on_m_error_variance} and~\ref{lemma:bound_on_m_error_diff}, and thus Theorems~\ref{th:main} and~\ref{th:smooth_function}, hold with $c\lp$ replaced by $\bar c^{(\ell)}$ and $c_\mathrm{max}$ replaced by $\max_{\ell\in[L]}\bar c^{(\ell)}$. This covers one-shot and cyclic \AlgName{}, whose profiles are selected from gradients and activations of previous steps, as well as the warm-up phase, where uncompressed steps correspond to the identity operator with $c = 1$.

Our experimental setup departs from these assumptions in that we train with momentum SGD and LAMB rather than plain SGD. Finally, the step-size condition in Theorem~\ref{th:smooth_function} only prevents the learning rate from decreasing too quickly. Constant and increasing schedules satisfy it, whereas the drops of a step-decay schedule do not.
\end{remark}
 
\subsection{Proof of Theorem~\ref{th:main}}
\label{app:theorem1_proof}
The proof of~\Cref{th:main} holds along the lines of \citep[Theorem 2.4]{stich2018sparsified}. Different from \citep{stich2018sparsified}, in this paper, we do not use the maximal compression parameter $c_\mathrm{max}$ uniformly over all layers, but derive an upper bound that entails all layer-individual compression parameters $c\lp$.
 
A crucial part of the proof is to define a sequence of iterates $(\Tilde{x}_t)_{t\in\mathbb{N}}$ with
\begin{equation*}
    \begin{split}
        \Tilde{x}_0 :&= x_0,\\
        \Tilde{x}_{t+1} :&= \Tilde{x}_t - \alpha_tG(x_t),
    \end{split}
\end{equation*}
where $G(\cdot):= 1/P\sum_{p=1}^PG^p(\cdot)$ is the full stochastic gradient.

\begin{lemma}\label{lemma:averaged_contraction}
    Let $\ell\in [L]$ and let $v^{1, (\ell)}, \ldots, v^{P, (\ell)}\in \mathbb{R}^{I_\ell}$ be such that
    \begin{equation*}
        \mathbb{E}\left\lVert {\frac{1}{P}}\sum_{p=1}^Pv^{p, (\ell)} - {\frac{1}{P}}\sum_{p=1}^P S\lp(v^{p, (\ell)}) \right\rVert^2
        \leq
        \mathbb{E}\left\lVert {\frac{1}{P}}\sum_{p=1}^Pv^{p, (\ell)} - S\lp\left({\frac{1}{P}}\sum_{p=1}^P v^{p, (\ell)}\right) \right\rVert^2,
    \end{equation*}
    where the expectation is taken with respect to the randomness in $S\lp$. Then
    \begin{equation*}
        \mathbb{E}\left\lVert {\frac{1}{P}}\sum_{p=1}^Pv^{p, (\ell)} - {\frac{1}{P}}\sum_{p=1}^P S\lp(v^{p, (\ell)}) \right\rVert^2
        \leq
        \left(1-\frac{1}{c\lp}\right) \left\lVert {\frac{1}{P}}\sum_{p=1}^Pv^{p, (\ell)}\right\rVert^2{.}
    \end{equation*}
\end{lemma}
\begin{proof}
    This statement follows directly from the contracting property of the compression operator $S\lp$, applied to $\frac{1}{P}\sum_{p=1}^Pv^{p, (\ell)}$.
\end{proof}
We prove the convergence first under Assumption~\ref{ass:error_variance}. For the next two lemmas in the proof, we need a technical proposition.
\begin{proposition}\label{prop:sequences}
    Let $(s_t)_{t=0}^\infty$ and $(\alpha_t)_{t=0}^\infty$ be sequences of nonnegative real numbers which satisfy
    \begin{equation*}
        \begin{split}
            s_0 &= 0,\\
            s_{t+1} &\leq \rho s_t + K\alpha_t^2 \qquad\forall t\in\mathbb{N}_0,\\
            \alpha_t^2 &\leq \frac{2}{1+\rho}\alpha_{t+1}^2\qquad\forall t\in\mathbb{N}_0,
        \end{split}
    \end{equation*}
    for constants $K> 0$ and $0 < \rho < 1$. Then, it holds for all $t\in\mathbb{N}_0$
    \begin{equation}\label{eq:claim_prop_s_alpha}
        s_t\leq \frac{2K}{1-\rho}\alpha_t^2.
    \end{equation}
\end{proposition}
\begin{proof}
    We prove the claim by induction. For $t=0$ the claim holds as $s_0=0$ and the right hand side of \eqref{eq:claim_prop_s_alpha} is nonnegative.
 
    For the inductive step, we observe that
    \begin{equation*}
        \begin{split}
            s_{t+1} &\leq \rho s_t + K\alpha_t^2\\
            &\leq \rho\frac{2K}{1-\rho}\alpha_t^2 + K\alpha_t^2\\
            &\leq \frac{1+\rho}{1-\rho}K\alpha_t^2\\
            &\leq \frac{1+\rho}{1-\rho}\frac{2}{1+\rho}K\alpha_{t+1}^2\\
            &=\frac{2K}{1-\rho}\alpha_{t+1}^2.
        \end{split}
    \end{equation*}
\end{proof}
\begin{lemma}\label{lemma:bound_on_m_error_variance}
    If Assumption~\ref{ass:error_variance} holds and we have that $\mathbb{E}\lVert G\lp(x_t)\rVert^2\leq M\lp$, we get 
    \begin{equation*}
        \mathbb{E}\lVert \Tilde{x}_{t+1}\lp - x_{t+1}\lp\rVert^2 \leq \left(1-\frac{1}{2c\lp}\right)\mathbb{E}\lVert \Tilde{x}_t\lp - x_t\lp\rVert^2 + 2c\lp M\lp\alpha_t^2.
    \end{equation*}
    If furthermore the learning rate satisfies $\alpha_t > 0$ for all $t$ and $\alpha_t^2/\alpha_{t+1}^2\leq 4/(4-1/c^\mathrm{max})$, we get that
    \begin{equation*}
        \mathbb{E}\lVert \Tilde{x}_t\lp - x_t\lp\rVert^2 \leq 8 c^{(\ell)2} M\lp\alpha_t^2.
    \end{equation*}
\end{lemma}
 
\begin{proof}
    By the definition of the algorithm, we get
    \begin{equation*}
        m_{t+1}^{p, (\ell)} = m_t^{p, (\ell)} + \alpha_tG^{p, (\ell)}(x_t) - S\lp\left(m_t^{p, (\ell)} + \alpha_tG^{p, (\ell)}(x_t)\right).
    \end{equation*}
    Iterating yields
    \begin{equation*}
        m_{t+1}^{p, (\ell)} = \sum_{j=0}^t \alpha_jG^{p, (\ell)}(x_j) - S\lp\left(m_j^{p, (\ell)} + \alpha_jG^{p, (\ell)}(x_j)\right).
    \end{equation*}
    By averaging over the different machines, we get
    \begin{equation*}
        \begin{split}
            \frac{1}{P}\sum_{p=1}^Pm_{t+1}^{p,(\ell)} &= \sum_{j=0}^t\frac{1}{P}\sum_{p=1}^P \left\{\alpha_jG^{p, (\ell)}(x_j) - S\lp\left(m_j^{p, (\ell)} + \alpha_jG^{p, (\ell)}(x_j)\right)\right\}\\
            &= x_0\lp - \sum_{j=0}^t\frac{1}{P}\sum_{p=1}^P S\lp\left(m_j^{p, (\ell)} + \alpha_jG^{p, (\ell)}(x_j)\right) \\
            & \quad - \left\{ x_0\lp - \sum_{j=0}^t\frac{1}{P}\sum_{p=1}^P \alpha_jG^{p, (\ell)}(x_j) \right\}\\
            &= x_{t+1}\lp - \Tilde{x}_{t+1}\lp.
        \end{split}
    \end{equation*}
    With that, we derive an upper bound on the expected distances between the iterates $x_t$ and the perturbed iterates $\Tilde{x}_t$ individually for each layer.
    \begin{equation*}
    \begin{split}
        \mathbb{E}\lVert x_{t+1}\lp - \Tilde{x}_{t+1}\lp\rVert^2
        &= \mathbb{E}\left\lVert \frac{1}{P} \sum_{p=1}^P m_{t+1}^{p,(\ell)}\right\rVert^2\\
        &=\mathbb{E}\left\lVert \frac{1}{P} \sum_{p=1}^P(m_t^{p, (\ell)} + \alpha_tG^{p, (\ell)}(x_t)) - \frac{1}{P}\sum_{p=1}^P S\lp(m_t^{p, (\ell)} + \alpha_t G^{p, (\ell)}(x_t))\right\rVert^2\\
        &\leq \left(1-\frac{1}{c\lp}\right){\mathbb{E}}\left\lVert \frac{1}{P} \sum_{p=1}^P(m_t^{p, (\ell)} + \alpha_tG^{p, (\ell)}(x_t)) \right\rVert^2\\
        &= \left(1-\frac{1}{c\lp}\right){\mathbb{E}}\left\lVert x_t\lp - \Tilde{x}_t\lp  + \alpha_tG\lp(x_t) \right\rVert^{2},
    \end{split}
    \end{equation*}
    where the inequality follows from Assumption~\ref{ass:error_variance} and Lemma~\ref{lemma:averaged_contraction}, applied conditionally on $\mathcal{F}_t$ and the stochastic gradients at step $t$, together with the tower property of expectation. For all $\gamma > 0$ it holds that $\lVert a + b\rVert^2\leq (1+\gamma)\lVert a\rVert^2 + (1+\gamma^{-1})\lVert b\rVert^2$. Choosing $\gamma = 1/(2c\lp)$, we deduce
    \begin{equation*}
        \begin{split}
            \mathbb{E}\lVert x_{t+1}\lp - \Tilde{x}_{t+1}\lp\rVert^2
            &\leq \left(1-\frac{1}{c\lp}\right)\left\{ \left( 1+\frac{1}{2c\lp}\right){\mathbb{E}}\lVert x_t\lp - \Tilde{x}_t\lp\rVert^2 + (1 + 2c\lp)\alpha_t^2{\mathbb{E}}\lVert G\lp(x_t)\rVert^2  \right\}\\
            &\leq \left( 1-\frac{1}{2c\lp}\right){\mathbb{E}}\lVert x_t\lp - \Tilde{x}_t\lp\rVert^2 + 2c\lp\alpha_t^2{\mathbb{E}}\lVert G\lp(x_t)\rVert^2,
        \end{split}
    \end{equation*}
    where we used that $(1-1/c\lp)(1+1/(2c\lp)) = 1 - 1/(2c\lp) - 1/(2c^{(\ell)2}) \leq 1-1/(2c\lp)$ and $(1-1/c\lp)(1+2c\lp) = 2c\lp - 1 - 1/c\lp\leq 2c\lp$. Using $\mathbb{E}\lVert G\lp(x_t)\rVert^2\leq M\lp$, we arrive at the first claim of the lemma.
 
    For the second part, we use $\rho := 1-1/(2c\lp)$ and $K = 2c\lp M\lp$ to see that the sequences $s_t := \mathbb{E}\lVert x_t\lp - \Tilde{x}_t\lp\rVert^2$ and $\alpha_t$ satisfy the assumptions of Proposition \ref{prop:sequences} due to the first claim of this lemma, and the fact that
    \begin{equation*}
        \frac{2}{1+\rho} = \frac{2}{1+1-1/(2c\lp)} = \frac{4}{4-1/c\lp},
    \end{equation*}
    which shows that 
    \begin{equation*}
        \frac{\alpha_t^2}{\alpha_{t+1}^2} \leq \frac{4}{4-1/c^\mathrm{max}}\leq \frac{4}{4-1/c\lp} = {\frac{2}{1+\rho}}.
    \end{equation*}
    Thus, applying Proposition~\ref{prop:sequences} yields 
    \begin{equation*}
        \mathbb{E}\lVert x_t\lp - \Tilde{x}_t\lp\rVert^2 \leq \frac{2\cdot2c\lp M\lp}{1-(1-1/(2c\lp))}\alpha_t^2 = 8c^{(\ell)2} M\lp\alpha_t^2,
    \end{equation*}
    which completes the proof of the lemma.
\end{proof}
Also, using Assumption~\ref{ass:error_diff}, we prove a similar bound on the difference between the iterates.
\begin{lemma}\label{lemma:bound_on_m_error_diff}
    If Assumption~\ref{ass:error_diff} holds and we have that $\mathbb{E}\lVert G\lp(x_t)\rVert^2\leq M\lp$, we get 
    \begin{equation*}
        \mathbb{E}\lVert \Tilde{x}_{t+1}\lp - x_{t+1}\lp\rVert^2 \leq \left(1-\frac{1}{2c\lp}\right)\mathbb{E}\lVert \Tilde{x}_t\lp - x_t\lp\rVert^2 + (6\xi^2+7)c\lp M\lp\alpha_t^2.
    \end{equation*}
    If furthermore the learning rate satisfies $\alpha_t > 0$ for all $t$ and $\alpha_t^2/\alpha_{t+1}^2\leq 4/(4-1/c^\mathrm{max})$, we get that
    \begin{equation*}
        \mathbb{E}\lVert \Tilde{x}_t\lp - x_t\lp\rVert^2 \leq 4(6\xi^2 + 7) c^{(\ell)2} M\lp\alpha_t^2.
    \end{equation*}
\end{lemma}
\begin{proof}
    For any $\gamma_1 > 0$, we have
    \begin{equation}\label{eq:young_split}
        \begin{split}
            {\mathbb{E}_S}\lVert x_{t+1}\lp - \Tilde{x}_{t+1}\lp \rVert^2 &=
            \mathbb{E}_S\left\lVert \frac{1}{P} \sum_{p=1}^P(m_t^{p, (\ell)} + \alpha_tG^{p, (\ell)}(x_t)) - \frac{1}{P} \sum_{p=1}^P S\lp(m_t^{p, (\ell)} + \alpha_tG^{p, (\ell)}(x_t))  \right\rVert^2\\
            &= \mathbb{E}_S \Bigg \| \frac{1}{P} \sum_{p=1}^P(m_t^{p, (\ell)} + \alpha_tG^{p, (\ell)}(x_t))\\
            & \quad - S\lp\left(\frac{1}{P}\sum_{p=1}^P(m_t^{p, (\ell)} + \alpha_tG^{p, (\ell)}(x_t))\right)\\
            &\quad+ S\lp\left(\frac{1}{P}\sum_{p=1}^P(m_t^{p, (\ell)} + \alpha_tG^{p, (\ell)}(x_t))\right) \\
            & \quad - \frac{1}{P} \sum_{p=1}^P S\lp(m_t^{p, (\ell)} + \alpha_tG^{p, (\ell)}(x_t))  \Bigg \|^2\\
            &\leq (1+\gamma_1)\mathbb{E}_S\Bigg \| \frac{1}{P} \sum_{p=1}^P(m_t^{p, (\ell)} + \alpha_tG^{p, (\ell)}(x_t)) \\ 
            & \quad - S\lp\left(\frac{1}{P}\sum_{p=1}^P(m_t^{p, (\ell)} + \alpha_tG^{p, (\ell)}(x_t))\right)  \Bigg \|^2\\
            &\quad + (1+\gamma_1^{-1})\mathbb{E}_S\Bigg \| S\lp\left(\frac{1}{P}\sum_{p=1}^P(m_t^{p, (\ell)} + \alpha_tG^{p, (\ell)}(x_t))\right) \\
            & \quad - \frac{1}{P} \sum_{p=1}^P S\lp(m_t^{p, (\ell)} + \alpha_tG^{p, (\ell)}(x_t))\Bigg \|^2.
        \end{split}
    \end{equation}
    Using the compression property of $S\lp$ and the assumption, which bounds the second moment in the last term of~\eqref{eq:young_split}, we derive for all $\gamma_2 > 0$
    \begin{equation*}
        \begin{split}
            {\mathbb{E}_S}\lVert x_{t+1}\lp-\Tilde{x}_{t+1}\lp\rVert^2
            &\leq (1+\gamma_1)\left(1-\frac{1}{c\lp}\right)\left\lVert \frac{1}{P} \sum_{p=1}^P(m_t^{p, (\ell)} + \alpha_tG^{p, (\ell)}(x_t)) \right\rVert^2 \\ 
            & \quad + (1+\gamma_1^{-1}) \xi^2\alpha_t^2\lVert G\lp(x_t)\rVert^2\\
            &\leq (1+\gamma_1)\left(1-\frac{1}{c\lp}\right)\left\lVert x_t\lp - \Tilde{x}_t\lp + \alpha_t{G\lp(x_t)} \right\rVert^2 \\
            & \quad + (1+\gamma_1^{-1}) \xi^2\alpha_t^2\lVert G\lp(x_t)\rVert^2\\
            &\leq (1+\gamma_1)(1+\gamma_2)\left(1-\frac{1}{c\lp}\right)\lVert x_t\lp - \Tilde{x}_t\lp\rVert^2\\
            &\quad+ \alpha_t^2\left\{ (1+\gamma_1^{-1})\xi^2 + (1+\gamma_1)\left(1-\frac{1}{c\lp}\right)(1 + \gamma_2^{-1})\right\}\\
            & \quad \lVert G\lp(x_t)\rVert^2.
        \end{split}
    \end{equation*}
    Choosing $\gamma_1=\gamma_2 = 1/(5c\lp)$ allows us, combined with $c\lp \geq 1$, to deduce that
    \begin{equation*}
        \begin{split}
            (1+\gamma_1)(1+\gamma_2)\left(1-\frac{1}{c\lp}\right) &\leq 1 - \frac{1}{2c\lp},\\
            (1+\gamma_1^{-1}) &\leq 6c\lp,\\
            (1+\gamma_1)\left(1-\frac{1}{c\lp}\right)(1 + \gamma_2^{-1}) &\leq 7c\lp.
        \end{split}
    \end{equation*}
    By taking expectations, and using the bounds above together with $\mathbb{E}\lVert G\lp(x_t)\rVert^2\leq M\lp$, the first part of the proof is completed.
 
    For the second part, choosing $\rho = 1 - 1/(2c\lp)$ and $K = (6\xi^2+7){c\lp M\lp}$ allows the same argumentation as in the proof of Lemma~\ref{lemma:bound_on_m_error_variance}, yielding
    \begin{equation*}
        \mathbb{E}\lVert x_t\lp - \Tilde{x}_t\lp\rVert^2 \leq \frac{2\cdot(6\xi^2+7)c\lp M\lp}{1-(1-1/(2c\lp))}\alpha_t^2 = 4(6\xi^2+7)c^{(\ell)2} M\lp\alpha_t^2,
    \end{equation*}
\end{proof}
Proving the theorem follows the same structure, independent of the assumption we choose. Therefore, we continue to prove the theorem under Assumption~\ref{ass:error_variance}.
\begin{lemma}\label{lemma:iterates_bound}
    Let $f:\mathbb{R}^d\to \mathbb{R}$ be $\mu$-strongly convex, let the gradients satisfy $\mathbb{E}\lVert G\lp(x_t)\rVert^2 \leq M\lp$ for all $t\in\mathbb{N}_0$. Then, for the iterates it holds
    \begin{equation*}
        \begin{split}
            \mathbb{E}f(x_t) - f(x^*)
            &\leq \frac{1}{2\alpha_t}\left(1-\frac{\mu\alpha_t}{2}\right)\mathbb{E}\lVert\Tilde{x}_t - x^*\rVert^2 - \frac{1}{2\alpha_t}\mathbb{E}\lVert\Tilde{x}_{t+1} - x^*\rVert^2\\
            & \qquad + \sum_{\ell=1}^L {\Bigl[}\frac{1}{2}\left(\frac{1}{\alpha_tc\lp}+\mu\right)\mathbb{E}\lVert\Tilde{x}_t\lp - x_t\lp\rVert^2 + \frac{\alpha_t}{2}(1+c\lp)M\lp{\Bigr]}.
        \end{split}
    \end{equation*}
\end{lemma}
\begin{proof}
    By utilizing the recursion for $\Tilde{x}_t$ we get
    \begin{equation*}
    \begin{aligned}
        \lVert \Tilde{x}_{t+1}\lp - x^{*, (\ell)}\rVert^2 &= \lVert \Tilde{x}_t\lp - \alpha_tG\lp(x_t) - x^{*,(\ell)}\rVert^2 \\
        &= \lVert \Tilde{x}_t\lp - x^{*,(\ell)}\rVert^2 - 2\alpha_t\langle\Tilde{x}_t\lp - x^{*,(\ell)}, G\lp(x_t)\rangle + \alpha_t^2\lVert G\lp(x_t)\rVert^2.
    \end{aligned}
    \end{equation*}
    Rearranging this, we get
    \begin{equation*}
        \langle \Tilde{x}_t\lp - {x^{*,(\ell)}}, G\lp(x_t)\rangle = \frac{1}{2\alpha_t}\left(\lVert \Tilde{x}_t\lp - x^{*,(\ell)}\rVert^2 - \lVert \Tilde{x}_{t+1}\lp - x^{*,(\ell)}\rVert^2\right) + \frac{\alpha_t}{2}\lVert G\lp(x_t)\rVert^2.
    \end{equation*}
    Furthermore, we get by applying Young's inequality that
    \begin{equation*}
        \langle x_t\lp - \Tilde{x}_t\lp, G\lp(x_t)\rangle \leq \frac{1}{2}\left(\gamma\lVert {x_t\lp - \Tilde{x}_t\lp}\rVert^2 + \gamma^{-1}\lVert G\lp(x_t)\rVert^2\right).
    \end{equation*}
    Combining these, we deduce by choosing $\gamma = 1/(c\lp \alpha_t)$
    \begin{equation}\label{eq:mixed_term}
    \begin{split}
        \langle x_t\lp - x^{*,(\ell)}, G\lp (x_t)\rangle &= \langle x_t\lp - {\Tilde{x}_t\lp}, G\lp (x_t)\rangle + \langle {\Tilde{x}_t\lp} - x^{*,(\ell)}, G\lp (x_t)\rangle\\
        &{\leq} \frac{1}{2\alpha_t}\left(\lVert\Tilde{x}_t\lp - x^{*,(\ell)}\rVert^2 - \lVert\Tilde{x}_{t+1}\lp - x^{*,(\ell)}\rVert^2\right) + \frac{1}{2c\lp \alpha_t}\lVert \Tilde{x}_t\lp - x_t\lp\rVert^2\\ &\qquad + \frac{1}{2}(1+c\lp)\alpha_t\lVert G\lp(x_t)\rVert^2.
    \end{split}
    \end{equation}
 
    We now turn our attention to the objective $f$ and use its strong convexity. From that, we get
    \begin{equation}\label{eq:strong_convexity}
        f(x_t) - f(x^*) \leq \langle x_t-x^*, \nabla f(x_t)\rangle - \frac{\mu}{2}\lVert x_t - x^*\rVert^2.
    \end{equation}
    From the triangle inequality, we get
    \begin{equation*}
        \lVert \Tilde{x}_t - x^*\rVert^2\leq 2\lVert \Tilde{x}_t - x_t\rVert^2 + 2\lVert x_t - x^*\rVert^2,
    \end{equation*}
    which implies that
    \begin{equation*}
        -\lVert x_t - x^*\rVert^2 \leq \lVert \Tilde{x}_t - x_t\rVert^2 - \frac{1}{2}\lVert\Tilde{x}_t - x^*\rVert^2.
    \end{equation*}
    Applying this to equation~\eqref{eq:strong_convexity} shows that
    \begin{equation}\label{eq:summation_layers_connection_f}
        \begin{split}
            f(x_t)-f(x^*)&\leq \langle x_t-x^*, \nabla f(x_t)\rangle + \frac{\mu}{2}\lVert \Tilde{x}_t - x_t\rVert^2 - \frac{\mu}{4}\lVert\Tilde{x}_t - x^*\rVert^2\\
            &=\sum_{\ell=1}^L \langle x_t\lp - x^{*,(\ell)}, \nabla\lp f(x_t)\rangle + \frac{\mu}{2}\lVert \Tilde{x}_t\lp -x_t\lp\rVert^2 - \frac{\mu}{4}\lVert \Tilde{x}_t\lp-x^{*,(\ell)}\rVert^2.
        \end{split}
    \end{equation}
    Now, using the fact that ${\mathbb{E}_t}G\lp(x_t) = \nabla\lp f(x_t)$ and that $x_t$ and $\Tilde{x}_t$ are $\mathcal{F}_t$-measurable, so that $\mathbb{E}\langle x_t\lp - x^{*,(\ell)}, G\lp(x_t)\rangle = \mathbb{E}\langle x_t\lp - x^{*,(\ell)}, \nabla\lp f(x_t)\rangle$, the combination of Equations~\eqref{eq:summation_layers_connection_f} and \eqref{eq:mixed_term} yields
    \begin{equation*}
        \begin{split}
            \mathbb{E}f(x_t) - f(x^*)
            &\leq \sum_{\ell=1}^L{\Bigg[}\frac{1}{2\alpha_t}\left(1-\frac{\mu\alpha_t}{2}\right)\mathbb{E}\lVert \Tilde{x}_t\lp - x^{*,(\ell)}\rVert^2 - \frac{1}{2\alpha_t}\mathbb{E}\lVert\Tilde{x}_{{t+1}}\lp - x^{*,(\ell)}\rVert^2\\
            &\qquad + \frac{1}{2}\left(\frac{1}{\alpha_tc\lp} + \mu\right)\mathbb{E}\lVert\Tilde{x}_t\lp - x_t\lp\rVert^2 + \frac{\alpha_t}{2}(1+c\lp)M\lp{\Bigg]}\\
            &= \frac{1}{2\alpha_t}\left(1-\frac{\mu\alpha_t}{2}\right)\mathbb{E}\lVert\Tilde{x}_t - x^*\rVert^2 - \frac{1}{2\alpha_t}\mathbb{E}\lVert\Tilde{x}_{t+1} - x^*\rVert^2\\
            &\qquad + \sum_{\ell=1}^L {\Bigl[}\frac{1}{2}\left(\frac{1}{\alpha_tc\lp}+\mu\right)\mathbb{E}\lVert\Tilde{x}_t\lp - x_t\lp\rVert^2 + \frac{\alpha_t}{2}(1+c\lp)M\lp{\Bigr]}.
        \end{split}
    \end{equation*}
\end{proof}
 
Next, we apply the bound derived in Lemma~\ref{lemma:bound_on_m_error_variance}.
\begin{corollary}
    Let $f:\mathbb{R}^d\to \mathbb{R}$ be $\mu$-strongly convex, let the gradients satisfy $\mathbb{E}\lVert G\lp(x_t)\rVert^2 \leq M\lp$ for all $t\in\mathbb{N}_0$, and let Assumption~\ref{ass:error_variance} hold. Let the learning rate be given by $\alpha_t = 8/(\mu(t+a))$ with $a \geq 8c_\mathrm{max}$. Then, for the iterates, it holds
    \begin{equation*}
        \begin{split}
            \mathbb{E}f(x_t) - f(x^*)
            &\leq \frac{1}{2\alpha_t}\left(1-\frac{\mu\alpha_t}{2}\right)\mathbb{E}\lVert\Tilde{x}_t - x^*\rVert^2 - \frac{1}{2\alpha_t}\mathbb{E}\lVert\Tilde{x}_{t+1} - x^*\rVert^2\\
            &\qquad {+} \frac{{9}}{2}\alpha_t\sum_{\ell=1}^Lc\lp M\lp + \frac{1}{2}\alpha_t\sum_{\ell=1}^LM\lp + {4}\mu\alpha_t^2\sum_{\ell=1}^Lc^{(l)2} M\lp.
        \end{split}
    \end{equation*}
\end{corollary}
\begin{proof}
    We first show the applicability of Lemma~\ref{lemma:bound_on_m_error_variance} by proving that
    \begin{equation}\label{eq:learning_rate_schedule}
        \frac{\alpha_t^2}{\alpha_{t+1}^2}\leq \frac{4}{4-1/c_\mathrm{max}}.
    \end{equation}
    By the definition of $(\alpha_t)$, this is equivalent to
    \begin{equation*}
        \frac{(t+a+1)^2}{(t+a)^2} \leq \frac{4}{4-1/c_\mathrm{max}}.
    \end{equation*}
    By multiplying with $(t+a)^2$ and rearranging, this is equivalent to
    \begin{equation*}
        \left(1-\frac{4}{4-1/c_\mathrm{max}}\right)(t+a)^2 + 2(t+a) {+ 1} \leq 0.
    \end{equation*}
    By solving this quadratic inequality, we get that it holds if
    \begin{equation*}
        t\geq -a-1 + 4c_\mathrm{max} + 2\sqrt{4c_\mathrm{max}^2 - c_\mathrm{max}}.
    \end{equation*}
    As we have $t\geq 0$ and the right side is smaller than $0$ for $a\geq 8c_\mathrm{max}$, this equation holds, proving Equation~\eqref{eq:learning_rate_schedule}.
 
    We therefore apply Lemma~\ref{lemma:bound_on_m_error_variance} to Lemma~\ref{lemma:iterates_bound} to get that
    \begin{equation*}
        \begin{split}
            \mathbb{E}f(x_t) - f(x^*) 
            &\leq \frac{1}{2\alpha_t}\left(1-\frac{\mu\alpha_t}{2}\right)\mathbb{E}\lVert\Tilde{x}_t - x^*\rVert^2 - \frac{1}{2\alpha_t}\mathbb{E}\lVert\Tilde{x}_{t+1} - x^*\rVert^2\\
            &\qquad + \sum_{\ell=1}^L {\Bigl[}\frac{1}{2}\left(\frac{1}{\alpha_tc\lp}+\mu\right)8\alpha_t^2c^{(l)2}M\lp + \frac{\alpha_t}{2}(1+c\lp)M\lp{\Bigr]}\\
            &= \frac{1}{2\alpha_t}\left(1-\frac{\mu\alpha_t}{2}\right)\mathbb{E}\lVert\Tilde{x}_t - x^*\rVert^2 - \frac{1}{2\alpha_t}\mathbb{E}\lVert\Tilde{x}_{t+1} - x^*\rVert^2\\
            &\qquad + \frac{9}{2}\alpha_t\sum_{\ell=1}^Lc\lp M\lp + \frac{1}{2}\alpha_t\sum_{\ell=1}^LM\lp + 4\mu\alpha_t^{{2}}\sum_{\ell=1}^Lc^{(l)2} M\lp.
        \end{split}
    \end{equation*}
\end{proof}
It remains to obtain a bound on $\mathbb{E}\lVert x_0 - x^*\rVert^2$, which is derived from \citep{rakhlin2012making}.
\begin{lemma}
    Let $f$ be $\mu$-strongly convex, and $\mathbb{E}\lVert G\lp(x_0)\rVert^2\leq M\lp\, \forall \ell\in [L]$. Then we have
    \begin{equation*}
        \mathbb{E}\lVert x_0 - x^*\rVert^2 \leq \frac{4\sum_{\ell=1}^LM\lp}{\mu^2}.
    \end{equation*}
\end{lemma}
\begin{proof}
    It holds that
    \begin{equation*}
        \mathbb{E}\lVert G(x_0)\rVert^2 = \mathbb{E}\sum_{\ell = 1}^L\lVert G\lp (x_0)\rVert^2 \leq \sum_{\ell=1}^LM\lp.
    \end{equation*}
    Applying Lemma 2 from \citep{rakhlin2012making} proves the claim.
\end{proof}
With that, we prove Theorem~\ref{th:main}.
\begin{proof}[Proof of Theorem~\ref{th:main}]
    Let $e_t := \mathbb{E}(f(x_t) - f(x^*))$ and $T\in\mathbb{N}$. By multiplying with a sequence $(\delta_t)_{t=0}^{T-1}$ and summing, we get
    \begin{equation*}
        \begin{aligned}
        \sum_{t=0}^{T-1}\delta_te_t &\leq \frac{\delta_0}{2\alpha_0}\left(1-\frac{\mu\alpha_0}{2}\right)\mathbb{E}\lVert\Tilde{x}_0 - x^*\rVert^2 + \frac{1}{2}\sum_{t=1}^{T-1}\left(\frac{\delta_t}{\alpha_t}\left(1-\frac{\mu\alpha_t}{2}\right) - \frac{\delta_{t-1}}{\alpha_{t-1}}\right)\mathbb{E}\lVert\Tilde{x}_t - x^*\rVert^2\\
        & \quad - \frac{\delta_{T-1}}{2\alpha_{T-1}}\mathbb{E}\lVert\Tilde{x}_T - x^*\rVert^2 {+} \sum_{t=0}^{T-1}\delta_t\frac{9}{2}\alpha_t\sum_{\ell=1}^Lc\lp M\lp \\
        & \quad + \sum_{t=0}^{T-1}\frac{1}{2}\alpha_t\delta_t\sum_{\ell=1}^LM\lp + \sum_{t=0}^{T-1}4\mu\alpha_t^2\delta_t\sum_{\ell=1}^Lc^{(\ell)2}M\lp\\
            &\leq \frac{\delta_0}{2\alpha_0}\left(1-\frac{\mu\alpha_0}{2}\right)\mathbb{E}\lVert\Tilde{x}_0 - x^*\rVert^2 + \frac{1}{2}\sum_{t=1}^{T-1}\left(\frac{\delta_t}{\alpha_t}\left(1-\frac{\mu\alpha_t}{2}\right) - \frac{\delta_{t-1}}{\alpha_{t-1}}\right)\mathbb{E}\lVert\Tilde{x}_t - x^*\rVert^2 \\
            & \quad {+} \left(\frac{9}{2}\sum_{\ell=1}^Lc\lp M\lp {+} \frac{1}{2}\sum_{\ell=1}^LM\lp\right)\sum_{t=0}^{T-1}\delta_t\alpha_t + \left(4\mu\sum_{\ell=1}^Lc^{(\ell)2}M\lp\right)\sum_{t=0}^{T-1}\alpha_t^2\delta_t{,}
        \end{aligned}
    \end{equation*}
    where in the second step we dropped the nonpositive term $-\frac{\delta_{T-1}}{2\alpha_{T-1}}\mathbb{E}\lVert\Tilde{x}_T - x^*\rVert^2$.
    Similarly to \citep{stich2018sparsified}, we employ the sequence $\delta_t = (t+a)^2/S_T$, with $S_T =\sum_{t=0}^{T-1}(t+a)^2$. This implies that
    \begin{equation*}
        \frac{\delta_t}{\alpha_t} = \frac{\mu(t+a)^3}{8S_T}.
    \end{equation*}
    Next, we bound each term on the right side. For the first term, we observe that
    \begin{equation*}
        \frac{\delta_0}{2\alpha_0}\left(1-\frac{\mu\alpha_0}{2}\right)\mathbb{E}\lVert\Tilde{x}_0 - x^*\rVert^2 \leq \frac{\mu a^3}{16S_T}\frac{4\sum_{\ell=1}^LM\lp}{\mu^2}\leq \frac{a^3\sum_{\ell=1}^LM\lp}{4\mu S_T}.
    \end{equation*}
    After showing that the second term is nonpositive, we remove it. To this end, for all $t\in [T-1]$
    \begin{equation*}
        \begin{split}
            \frac{\delta_t}{\alpha_t}\left(1-\frac{\mu\alpha_t}{2}\right) - \frac{\delta_{t-1}}{\alpha_{t-1}} 
            &= \frac{\mu}{8S_T}\left((t+a)^3 - (t+a-1)^3 - \frac{4(t+a)^3}{t+a}\right)\\
            &= \frac{\mu}{8S_T}(-(t+a)^2-3(t+a)+1)\\
            &\leq \frac{\mu}{8S_T}(-a^2+1) \leq 0.
        \end{split}
    \end{equation*}
    For the remaining terms, bounds are derived by
    \begin{equation*}
        \sum_{t=0}^{T-1}\delta_t\alpha_t = \frac{8}{\mu S_T}\sum_{t=0}^{T-1}(t+a) = \frac{8}{\mu S_T}\frac{1}{2}T(T+2a-1)\leq\frac{4T(T+2a)}{\mu S_T}
    \end{equation*}
    and
    \begin{equation*}
        \sum_{t=0}^{T-1}\delta_t\alpha_t^2 = \frac{64}{\mu^2 S_T}\sum_{t=0}^{T-1}1 = \frac{64T}{\mu^2S_T}.
    \end{equation*}
    Putting together these bounds, we get an upper bound of
    \begin{equation*}
    \begin{aligned}
            \sum_{t=0}^{T-1}\delta_te_t
            &\leq  \frac{a^3\sum_{\ell=1}^LM\lp}{4\mu S_T} + \frac{4T(T+2a)}{\mu S_T} \left(\frac{9}{2}\sum_{\ell=1}^Lc\lp M\lp + \frac{1}{2}\sum_{\ell=1}^LM\lp\right) \\
            & \quad + \frac{256T}{\mu S_T}\left(\sum_{\ell=1}^Lc^{(\ell)2}M\lp\right).
    \end{aligned}
    \end{equation*}
    Finally, the theorem follows from applying the convexity of $f$ for $\Bar{x}_T := \sum_{t=0}^{T-1}\delta_tx_t$ as
    \begin{equation*}
        \begin{split}
            \mathbb{E}f(\Bar{x}_T) - f(x^*) &= \mathbb{E} \left(f(\sum_{t=0}^{T-1}\delta_tx_t) - f(\sum_{t=0}^{T-1}\delta_tx^*)\right)\\
            &\leq \mathbb{E}\sum_{t=0}^{T-1}(\delta_t f(x_t) - \delta_t f(x^*))\\
            &= \sum_{t=0}^{T-1}\delta_t e_t.
        \end{split}
    \end{equation*}
\end{proof}
 
\subsection{Proof of Theorem~\ref{th:smooth_function}}
\label{app:theorem2_proof}
The proof follows the proofs provided in \citep{alistarh_convergence_2018} and \citep{shi2020layerwiseadaptivegradientsparsification}, but provides a tighter upper bound by Lemma~\ref{lemma:bound_on_m_error_variance}.
 
\begin{lemma}
    Let $f:\mathbb{R}^d\to\mathbb{R}$ be $\beta$-smooth and the layer-wise stochastic gradients satisfy $\mathbb{E}\lVert G\lp (x_t)\rVert^2\leq M\lp$ for all $t\in\mathbb{N}_0$. Then, the iterates satisfy
    \begin{equation}\label{eq:bound_gradient}
        \alpha_t\mathbb{E}\lVert \nabla f(x_t)\rVert^2\leq\frac{4}{3}({\mathbb{E}f(\Tilde{x}_t) - \mathbb{E}f(\Tilde{x}_{t+1})}) +\frac{4}{3}\beta^2\alpha_t\mathbb{E}\lVert x_t - \Tilde{x}_t\rVert^2 + \frac{2}{3}\beta\alpha_t^2\sum_{\ell=1}^LM\lp.
    \end{equation}
\end{lemma}
\begin{proof}
    From the $\beta$-smoothness, we get
    \begin{equation*}
        f(\Tilde{x}_{t+1}) - f(\Tilde{x}_t)\leq \langle \Tilde{x}_{t+1} - \Tilde{x}_t, \nabla f(\Tilde{x}_t)\rangle + \frac{{\beta}}{2}\lVert \Tilde{x}_{t+1} - \Tilde{x}_t\rVert^2 = -\alpha_t\langle G(x_t),\nabla f(\Tilde{x}_t)\rangle + \frac{{\beta}\alpha_t^2}{2}\lVert G(x_t)\rVert^2.
    \end{equation*}
    Taking conditional expectation $\mathbb{E}_t$ with respect to the randomness in the stochastic gradients and using their unbiasedness proves that
    \begin{equation*}
        \mathbb{E}_tf(\Tilde{x}_{t+1}{)} - f(\Tilde{x}_t) \leq -\alpha_t\langle\nabla f(x_t), \nabla f(\Tilde{x}_t)\rangle + \frac{\beta\alpha_t^2}{2}\mathbb{E}_t\lVert G(x_t)\rVert^2.
    \end{equation*}
    Using that $-2\langle\nabla f(x_t), \nabla f(\Tilde{x}_t)\rangle = \lVert\nabla f(x_t) - \nabla f(\Tilde{x}_t)\rVert^2 - \lVert\nabla f(x_t)\rVert^2 - \lVert\nabla f(\Tilde{x}_t)\rVert^2$, we obtain
    \begin{equation*}
        \mathbb{E}_t f(\Tilde{x}_{t+1}) - f(\Tilde{x}_t) \leq \frac{\alpha_t}{2}\lVert\nabla f(x_t) - \nabla f(\Tilde{x}_t)\rVert^2 - \frac{\alpha_t}{2}\lVert\nabla f(x_t)\rVert^2 - \frac{\alpha_t}{2}\lVert\nabla f(\Tilde{x}_t)\rVert^2 + \frac{\beta\alpha_t^2}{2}\mathbb{E}_t\lVert G(x_t)\rVert^2.
    \end{equation*}
    By rearranging and applying expectation, we arrive at
    \begin{equation*}
        \begin{split}
            &\,\alpha_t\left(\mathbb{E}\lVert\nabla f(x_t)\rVert^2 + \mathbb{E}\lVert\nabla f(\Tilde{x}_t)\rVert^2 + \mathbb{E}\lVert\nabla f(x_t) - \nabla f(\Tilde{x}_t)\rVert^2 \right)\\ \leq &\, 2\left({\mathbb{E}f(\Tilde{x}_t) - \mathbb{E}f(\Tilde{x}_{t+1})}\right) +2\alpha_t\mathbb{E}\lVert\nabla f(x_t) - \nabla f(\Tilde{x}_t)\rVert^2 + \beta\alpha_t^2\sum_{\ell=1}^L M\lp.
        \end{split}
    \end{equation*}
    Noting that
    \begin{equation*}
        \lVert\nabla f(x_t)\rVert^2 \leq 2\lVert\nabla f(\Tilde{x}_t) - \nabla f(x_t)\rVert^2 + 2\lVert\nabla f({\Tilde{x}_t})\rVert^2
    \end{equation*}
    and the $\beta$-smoothness of $f$, we get
    \begin{equation*}
        \begin{split}
            \frac{3\alpha_t}{2}\mathbb{E}\lVert\nabla f({x_t})\rVert^2 &\leq 2(\mathbb{E}f(\Tilde{x}_t) - \mathbb{E}f(\Tilde{x}_{t+1})) + 2\alpha_t\mathbb{E}\lVert\nabla f(x_t) - \nabla f(\Tilde{x}_t)\rVert^2 + \beta\alpha_t^2\sum_{\ell=1}^L M\lp\\
            &\leq 2(\mathbb{E}f(\Tilde{x}_t) - \mathbb{E}f(\Tilde{x}_{t+1})) + 2{\beta^2}\alpha_t\mathbb{E}\lVert x_t - \Tilde{x}_t\rVert^2 + \beta\alpha_t^2\sum_{\ell=1}^L M\lp.
        \end{split}
    \end{equation*}
    Multiplying this equation with $2/3$ completes the proof.
\end{proof}
\begin{proof}[Proof of Theorem~\ref{th:smooth_function}]
    We apply Lemma~\ref{lemma:bound_on_m_error_variance} to Equation~\ref{eq:bound_gradient} and obtain
    \begin{equation*}
        \alpha_t\mathbb{E}\lVert \nabla f(x_t)\rVert^2\leq\frac{4}{3}(\mathbb{E}f(\Tilde{x}_t) - \mathbb{E}f(\Tilde{x}_{t+1})) + \frac{32}{3}\beta^2\alpha_t^3\sum_{\ell=1}^Lc^{(\ell)2}M\lp + \frac{2}{3}\beta\alpha_t^2\sum_{\ell=1}^LM\lp.
    \end{equation*}
    Summing these inequalities from $t=0$ to $t=T-1$ yields
    \begin{equation*}
        \sum_{t=0}^{T-1}\alpha_t\mathbb{E}\lVert \nabla f(x_t)\rVert^2\leq\frac{4}{3}(\mathbb{E}f(\Tilde{x}_0) - \mathbb{E}f(\Tilde{x}_T)) + \frac{2}{3}\beta\sum_{t=0}^{T-1}\alpha_t^2\sum_{\ell=1}^LM\lp + \frac{32}{3}\beta^2\sum_{t=0}^{T-1}\alpha_t^3\sum_{\ell=1}^Lc^{(\ell)2}M\lp.
    \end{equation*}
    Since $\Tilde{x}_0 = x_0$ and $f(x^*)\leq f(\Tilde{x}_T)$, we get
    \begin{equation*}
    \begin{aligned}
        \frac{\sum_{t=0}^{T-1}\alpha_t\mathbb{E}\lVert \nabla f(x_t)\rVert^2}{\sum_{t=0}^{T-1}\alpha_t}& \leq\frac{4(f(x_0) - f(x^*))}{3\sum_{t=0}^{T-1}\alpha_t} + \frac{2\beta\sum_{t=0}^{T-1}\alpha_t^2\sum_{\ell=1}^LM\lp}{3\sum_{t=0}^{T-1}\alpha_t} \\
        & \quad + \frac{32\beta^2\sum_{t=0}^{T-1}\alpha_t^3\sum_{\ell=1}^Lc^{(\ell)2}M\lp}{3\sum_{t=0}^{T-1}\alpha_t}.
    \end{aligned}
    \end{equation*}
\end{proof}

\newpage
\section{Layer-wise discrepancy bounds}
\label{app:layerwise_discrepancy_bounds}

\subsection{Maximum mean discrepancy}
\label{app:mmd_discrepancy_bounds}

For a compression profile $\mathbf{c}\in\mathcal C^L$, let $\widetilde f^\mathbf{c}$ be the model updated with compressed gradients with profile $\mathbf{c}$, and let $f$ be the uncompressed counterpart. Analogously, define $f_l$ and $\widetilde f_l^\mathbf{c}$ as the component functions at the $l$-th layer, where $\widetilde f_l^\mathbf{c}$ is updated corresponding to $c_l$. Define the hybrid
models
\[
F^{\mathbf{c},(l)}
:=
\widetilde f^\mathbf{c}_L\circ\cdots\circ
\widetilde f_{l+1}^\mathbf{c}
\circ
f_l\circ\cdots\circ f_1,
\qquad l=0,\ldots,L,
\]
where
\[
F^{\mathbf{c},(0)}=\widetilde f^\mathbf{c},
\qquad
F^{\mathbf{c},(L)}=f.
\]
Let $T^{\mathbf{c},(l)}$ denote the corresponding output random variable,
i.e.
\[
T^{\mathbf{c},(l)}\mid X\sim F^{\mathbf{c},(l)}(X).
\]

For each layer $l$, define
\[
\mathbf S_{\mathrm{orig},l}
=
f_l\circ\cdots\circ f_1(X) \in \mathbb{R}^{d_l},
\]
and
\[
\mathbf S_{\mathrm{comp},l}^\mathbf{c} 
=
\widetilde f_l^\mathbf{c}
\left(
f_{l-1}\circ\cdots\circ f_1(X)
\right)
\in \mathbb{R}^{d_l}.
\]

Let $\kappa_l$ denote the RBF kernel used to compute the layer-wise
MMD, with reproducing kernel Hilbert space (RKHS) $\mathcal H_l$, and let $\kappa_{\mathcal Y}$ be a
kernel on the output space with RKHS $\mathcal H_{\mathcal Y}$.

For every $l$, let
\[
\widetilde H_l^\mathbf{c}
=
\widetilde f_L^\mathbf{c}\circ\cdots\circ\widetilde f_{l+1}^\mathbf{c}
\]
denote the compressed suffix following layer $l$, and define the
pullback operator $\Phi_l^\mathbf{c}$ by 
\[
(\Phi_l^\mathbf{c} g)(\mathbf s)
:=
\mathbb E[
g(T)\mid
T\sim \widetilde H_l^\mathbf{c}(\mathbf s)
].
\]
for $s \in \mathbb{R}^{d_l}$ and $g \in \mathcal{H}_{\mathcal{Y}}$.

\begin{theorem}[Propagation of layer-wise MMD to the output]
\label{thm:layerwise-output-mmd}
For a $c \in \mathcal{C}$ and $l \in [L]$, let $\Phi_l^\mathbf{c}$ denote the pullback operator defined above. If there exists $C_l < \infty$ such that  
\[
\Phi_l^\mathbf{c} g\in\mathcal H_l, \hspace{3mm} \|\Phi_l^\mathbf{c} g\|_{\mathcal H_l}
\le
C_l\|g\|_{\mathcal H_{\mathcal Y}}
\]
for every $g\in\mathcal H_{\mathcal Y}$, $c \in \mathcal{C}$ and $l \in [L]$, then
\[
\boxed{
\mathrm{MMD}_{\kappa_{\mathcal Y}}
\left(
T,
\widetilde T^{\mathbf{c},(0)}
\right)
\le
\sum_{l=1}^L
C_l \mathrm{MMD}_{\kappa_l}
\left(
\mathbf S_{\mathrm{orig},l},
\mathbf S_{\mathrm{comp},l}^\mathbf{c}
\right).
}
\]
\end{theorem}

\begin{proof}
    By definition of the RKHS MMD, we have
    \begin{align*}
        \mathrm{MMD}_{\kappa_{\mathcal Y}}
        \left(
        T,
        \widetilde T^{\mathbf{c},(0)}
        \right)
        &=
        \sup_{g\in\mathcal H_{\mathcal Y}:\|g\|_{\mathcal H_{\mathcal Y}}\le 1}
        \left|
            \mathbb E[g(T)]
            -
            \mathbb E[g(\widetilde T^{\mathbf{c},(0)})]
        \right|\\
        &=
        \sup_{g\in\mathcal H_{\mathcal Y}:\|g\|_{\mathcal H_{\mathcal Y}}\le 1}
        \left|
            \sum_{l=1}^L
            \left(
                \mathbb E[g(T^{\mathbf{c},(l)})]
                -
                \mathbb E[g(T^{\mathbf{c},(l-1)})]
            \right)
        \right|\\
        &\le
        \sum_{l=1}^L
        \sup_{g\in\mathcal H_{\mathcal Y}:\|g\|_{\mathcal H_{\mathcal Y}}\le 1}
        \left|
            \mathbb E[g(T^{\mathbf{c},(l)})]
            -
            \mathbb E[g(T^{\mathbf{c},(l-1)})]
        \right|. \\
        &\le
        \sum_{l=1}^L
        \sup_{g\in\mathcal H_{\mathcal Y}:\|g\|_{\mathcal H_{\mathcal Y}}\le 1}
        \left|
            \mathbb E[(\Phi_l^\mathbf{c} g)(\mathbf S_{\mathrm{comp},l}^\mathbf{c})]
            -
            \mathbb E[(\Phi_l^\mathbf{c} g)(\mathbf S_{\mathrm{orig},l})]
        \right|. \\
        &\le
        \sum_{l=1}^L
        C_l
        \sup_{h_{l}\in\mathcal H_{l}:\|h_{l}\|_{\mathcal H_{l}}\le 1}
        \left|
            \mathbb E[h_{l}(\mathbf S_{\mathrm{comp},l}^\mathbf{c})]
            -
            \mathbb E[h_{l}(\mathbf S_{\mathrm{orig},l})]
        \right|. \\
        &=
        \sum_{l=1}^L
        C_l \mathrm{MMD}_{\kappa_l}
        \left(
        \mathbf S_{\mathrm{orig},l},
        \mathbf S_{\mathrm{comp},l}^\mathbf{c}
        \right).
    \end{align*}
\end{proof}

\begin{remark}[On the suffix RKHS assumption]
\label{rem:suffix-rkhs}
The assumption that the pullback of every output test function through the
compressed suffix belongs exactly to the activation RKHS,
\[
    \Phi_l^\mathbf{c} g \in \mathcal H_l,
\]
is in general not automatic. However, this assumption can be relaxed to approximate RKHS
representability. Let
\[
    \nu_l^\mathbf{c} := \frac12(P_l+Q_l^c),
\]
where $P_{l}, Q_{l}^{\mathbf{c}}$ denote the marginal distributions of $S_{\mathrm{orig}, l}$, $S^{\mathbf{c}}_{\mathrm{comp}, l}$, respectively. Suppose that, for every $g$ in the output RKHS with
$\|g\|_{\mathcal H_{\mathcal Y}}\le 1$ and every $\varepsilon>0$, there
exists $h_{g,\varepsilon}\in\mathcal H_l$ such that
\[
    \|\Phi_l^\mathbf{c} g-h_{g,\varepsilon}\|_{L_2(\nu_l^\mathbf{c})}
    \le \varepsilon
\]
and
\[
    \|h_{g,\varepsilon}\|_{\mathcal H_l}
    \le C_l(\varepsilon).
\]
Then the corresponding one-layer propagation bound becomes
\[
    \operatorname{MMD}_{k_{\mathcal Y}}
    \left(
        T^{\mathbf{c},(l)},
        T^{\mathbf{c},(l-1)}
    \right)
    \le
    C_l(\varepsilon)
    \mathrm{MMD}_{\kappa_l}
        \left(
        \mathbf S_{\mathrm{orig},l},
        \mathbf S_{\mathrm{comp},l}^\mathbf{c}
        \right)
    +2\varepsilon.
\]
Consequently, the layer-wise telescoping argument yields
\[
    \mathrm{MMD}_{\kappa_{\mathcal Y}}
        \left(
        T,
        \widetilde T^{\mathbf{c},(0)}
        \right)
    \le
    \sum_{l=1}^L
    \left[
        C_l(\varepsilon_l)
        \mathrm{MMD}_{\kappa_l}
        \left(
        \mathbf S_{\mathrm{orig},l},
        \mathbf S_{\mathrm{comp},l}^\mathbf{c}
        \right)
        +2\varepsilon_l
    \right].
\]

Assuming that $\Phi_l^c g \in L_2(\nu_l^c)$, such approximations exist for Gaussian RBF kernels, as they are dense in $L_2(\nu_l^c)$ for finite Borel measures.
However, the RKHS norm bound $C_l^c(\varepsilon)$ may increase as
$\varepsilon\downarrow 0$. The membership assumption used in the
theorem can therefore be viewed as an idealized condition under
which the approximation error vanishes and the constants
$C_l^c(\varepsilon)$ remain uniformly bounded.
\end{remark}

\hfill \break

\begin{corollary}
\label{cor:total_variation_distance}
     In the setting from Theorem \ref{thm:layerwise-output-mmd}, with $\kappa_{\mathcal{Y}}(y, y') := \delta(y, y') - \frac{1}{|\mathcal{Y}|}$ for $y, y' \in \mathcal{Y}$, the output space MMD controls the total variation distance of the marginal predicted class probabilities between $f$ and $\widetilde f^\mathbf{c}$:
    \begin{equation*}
        \boxed{
        {\mathrm{TV}(\mathbb{E}[f(X)], \mathbb{E}[\widetilde{f}^{\mathbf{c}}(X)]) \leq \frac{\sqrt{|\mathcal{Y}|}}{2}\mathrm{MMD}_{\kappa_{\mathcal Y}}
        \left(
        T,
        \widetilde T^{\mathbf{c},(0)}
        \right).
        }}
    \end{equation*}
\end{corollary}
\begin{proof}
    Let $p, \tilde{p}$ denote the marginal probabilities $\mathbb{E}[f(X)] = P(T = \cdot)$, $\mathbb{E}[\widetilde{f}^{\mathbf{c}}(X)] = P(\widetilde T^{\mathbf{c},(0)} = \cdot)$. Then,
    \begin{align*}
        {\mathrm{MMD}^{2}_{\kappa_{\mathcal Y}}
        \left(
        T,
        \widetilde T^{\mathbf{c},(0)}
        \right)} &= 
        {\left\|p - \tilde{p}\right\|^{2}_{\mathcal{H}_{\mathcal{Y}}}} \\
        &=  {\sum_{y, y'}\left(\delta(y. y') - \frac{1}{|\mathcal{Y}|}\right)\left(p(y)p(y') + \tilde{p}(y)\tilde{p}(y') - 2p(y)\tilde{p}(y')\right)} \\
        &= {\| p - \tilde{p}\|^{2}_{2}.}
    \end{align*}
    Thus,
    \begin{align*}
         {\mathrm{TV}(\mathbb{E}[f(X)], \mathbb{E}[\widetilde{f}^{\mathbf{c}}(X)])} &= {\frac{1}{2}\sum_{y}\left|\mathbb{E}[f(X)]_{y} - \mathbb{E}[\widetilde{f}^{\mathbf{c}}(X)]_{y}\right|} \\
         &= {\frac{1}{2}\left\|p - \tilde{p}\right\|_{1}} \\
         &\leq {\frac{\sqrt{|\mathcal{Y}|}}{2}\left\|p - \tilde{p}\right\|_{2}} \\
         &= {\frac{\sqrt{|\mathcal{Y}|}}{2}\mathrm{MMD}_{\kappa_{\mathcal Y}}
        \left(
        T,
        \widetilde T^{\mathbf{c},(0)}
        \right)}
    \end{align*}
\end{proof}

\subsection{Cauchy-Schwarz divergence}
\label{app:csdiv_discrepancy_bounds}

We refer to Remark 2 of~\citet{yu2024cauchy}, which says that the CS-divergence measures the cosine similarity between the mean embeddings of the marginal distributions of $S_{\mathrm{comp}}$ and $S_{\mathrm{orig}}$:  
\begin{align*}
    \mu_{\mathrm{orig}} := \mathbb{E}_{S \sim S_{\mathrm{orig}}}[\kappa(S, \cdot)], \hspace{4mm} \mu_{\mathrm{comp}} := \mathbb{E}_{S \sim S_{\mathrm{comp}}}[\kappa(S, \cdot)].
\end{align*} 
The squared MMD between the activations can be expressed as
\begin{align*}
    \mathrm{MMD}^{2}(S_{\mathrm{comp}}, S_{\mathrm{orig}}) &= \|\mu_{\mathrm{orig}}\|_{\mathcal{H}}^{2} + \|\mu_{\mathrm{comp}}\|_{\mathcal{H}}^{2} - 2\langle \mu_{\mathrm{orig}}, \mu_{\mathrm{comp}}\rangle_{\mathcal{H}} \\
    &= \|\mu_{\mathrm{orig}}\|_{\mathcal{H}}^{2} + \|\mu_{\mathrm{comp}}\|_{\mathcal{H}}^{2} \\
    &\hspace{4mm}- 2\|\mu_{\mathrm{comp}}\|_{\mathcal{H}}\|\mu_{\mathrm{orig}}\|_{\mathcal{H}}\exp(-D_{\mathrm{CS}}(S_{\mathrm{comp}}, S_{\mathrm{orig}})/2) \\
    &= (\|\mu_{\mathrm{orig}}\|_{\mathcal{H}} - \|\mu_{\mathrm{comp}}\|_{\mathcal{H}})^{2} \\
    &\hspace{4mm}
    + 2\|\mu_{\mathrm{comp}}\|_{\mathcal{H}}\|\mu_{\mathrm{orig}}\|_{\mathcal{H}}\left(1 - \exp(-D_{\mathrm{CS}}(S_{\mathrm{comp}}, S_{\mathrm{orig}})/2)\right).
\end{align*}
Thus, controlling the CS divergence between activations implies controlling the angular difference of the mean embeddings. If compression approximately preserves the norm of the mean embedding, then a small CS-divergence significantly bounds the layer-wise MMD. By inserting the above result into the layer-wise sum in~\cref{thm:layerwise-output-mmd}, we obtain a partial upper bound on the model output MMD where CS divergence controls the angular component of the above summands.

\newpage
\section{Method details}
\label{app:method_details}

\subsection{Preliminaries}
Our methods fit into a layer-wise adaptive compression framework which measures compression error on gradients to decide layer-wise compression levels, like \lgreco{}~\citep{alimohammadi2022greco}. The framework finds an optimal selection of compression levels to minimize communication overhead during distributed training while keeping model performance acceptably high.

\subsubsection{Minimizing communication cost under error bound} Let a neural network $\mathcal{M}$ with $L$ layers $\ell \in \{1, \dots, L\}$ be parameterized by $\theta = \{\theta_1, \dots, \theta_L\}$. Let $\mathcal{C}$ be a finite set of available compression configurations for all layers. We define two useful mappings to set up compression optimization for each layer $\ell$ and choice $c \in \mathcal{C}$:
\begin{itemize}
    \item A \textbf{communication cost function} $\omega(\ell, c): \Lc \times \mathcal{C} \to \mathbb{R}^+$, representing the communication volume or transmission size after compression, i.e., the size of the gradient produced from compressing a layer's gradient at a given compression level.
    \item A \textbf{compression error measure} $\delta(\ell, c): \Lc \times \mathcal{C} \to \mathbb{R}^+$, representing a chosen measure of compression error induced from compressing a layer's gradient at a given compression level.
\end{itemize}

Given a global error budget $\mathcal{E}_{\max}$ representing a maximum tolerable cumulative compression error, the objective is to select an optimal configuration profile $\mathbf{c}^* = (c_1, \dots, c_L)$ that solves \cref{eq:constrained_optimization_problem}. A critical component of this formulation is the selection of the global error budget $\mathcal{E}_{\max}$. To ensure that compression does not degrade the final model performance, \citet{alimohammadi2022greco} set $\mathcal{E}_{\max}$ to be the cumulative error of a reference compression scheme. It leveraged existing literature to identify compression parameters $c_\mathrm{ref} \in \mathcal{C}$ for specific compression schemes, i.e., quantization, sparsification, and matrix decomposition, that are empirically known to allow for full accuracy recovery across various models and datasets when $c_\mathrm{ref}$ is applied uniformly to each layer $\ell$.

By calculating the total cumulative compression error $\mathcal{E}_{\max} = \sum_{\ell=1}^L \delta(\ell, c_\mathrm{ref})$ produced by the reference configuration, \lgreco{} establishes a reference upper bound. This allows the \lgreco{} framework to explore heterogeneous compression levels across layers that may be more aggressive than the reference in some layers, provided the total error remains below the validated threshold $\mathcal{E}_{\max}$.

\subsubsection{The \lgreco{} solution strategy}

Under specific $L_2$ gradient error measurement to approximate the optimization trajectory of an uncompressed baseline without any statistical learning guarantees for learned representations from compressed updates,~\citet{alimohammadi2022greco} have proposed \lgreco{} that formulates a knapsack problem from \cref{eq:constrained_optimization_problem} by discretizing the compression errors followed by a dynamic programming. \lgreco{} runs in cycles of $T$ training steps: gradients are accumulated per layer, aggregated into a representative gradient matrix $\mathbf{G}_\ell$, and, for each layer–configuration pair, both the resulting transmission size $\omega(\ell, c)$ and error measure $\delta(\ell, c) 
= \lVert \mathbf{G}_\ell - \mathbf{\tilde{G}}_\ell^{(c)} \rVert_2^2$
are evaluated, where $\mathbf{\tilde{G}}_\ell^{(c)}$ is obtained by compressing and decompressing $\mathbf{G}_\ell$ under configuration $c$. An optimal compression profile $\mathbf{c}^*$ is then selected via dynamic programming for subsequent training steps within the error budget. 

This framework operates in cycles of $T$ training steps, where the measurement of compression errors and DP algorithm are performed at the end of each cycle. In the training steps leading up to this, gradients for each layer $\ell$ are accumulated. At the end of the cycle, the accumulated gradients are aggregated into a single representative gradient matrix $\mathbf{G}_\ell$ for each layer $\ell$. Once $\mathbf{G}_\ell$ is obtained, the compression error measurements are calculated. For every layer $\ell \in \{1, \dots, L\}$ and every available compression configuration $c_j \in \mathcal{C}$, the framework calculates the associated compression error $\delta(\ell, c_j)$ and the resulting transmission size $\omega(\ell, c_j)$, and stores the values. In the original \lgreco{} implementation, $\delta$ is calculated as the squared $L_2$ norm of the difference between the original and compressed-decompressed gradient:
\begin{equation}
    \delta(\ell, c) = \|\mathbf{G}_\ell - \mathbf{\tilde{G}}_\ell^{(c)}\|_2^2,
\end{equation}
where $\mathbf{\tilde{G}}_\ell$ is obtained by compressing $\mathbf{G}_\ell$ with configuration $c$ and subsequently decompressing it. Finally, a DP algorithm is employed using the collected compression errors and transmission sizes to select the optimal configuration vector $\mathbf{c}^*$ by solving \eqref{eq:constrained_optimization_problem}.

\subsection{Algorithmic description of \AlgNameAct{}}

An algorithmic description of \AlgNameAct{} is provided in \cref{alg:activation_profiling}.

\begin{algorithm}
\caption{Activation-based compression profile selection}
\label{alg:activation_profiling}
\begin{algorithmic}
\REQUIRE Model, parametrized $\mathbf{\Theta}$, learning rate $\eta$, cached activations $\{\mathbf{A}_{\ell-1}\}_{\ell=1}^L$, accumulated and aggregated gradients $\{\mathbf{G}_\ell\}_{\ell=1}^L$, choices $\mathcal{C}$, error measure $D$, costs $\mathbf{W}$, budget $\mathcal{E}_{\max}$.
\ENSURE Selected configuration profile $\mathbf{c}^*$.
\STATE $\mathbf{E} \leftarrow \mathbf{0}\in\mathbb{R}^{\Lc \times \mathcal{C}}$ \COMMENT{Empty compression error matrix}
\FOR{each layer $\ell = 1,\dots,L$}
    \STATE $\mathbf{\Theta}_\ell^\mathrm{orig} \leftarrow \mathbf{\Theta}_\ell - \eta \mathbf{G}_\ell; \quad \mathbf{S}_\mathrm{orig} = \Psi(f_{\mathbf{\Theta}_\ell^\mathrm{orig}}(\mathbf{A}_{\ell-1}))$
    \FOR{each $c \in \mathcal{C}$}
        \STATE $\mathbf{\Theta}_\ell^\mathrm{comp} \leftarrow \mathbf{\Theta}_\ell - \eta \mathbf{\tilde{G}}_\ell^{(c)}; \quad \mathbf{S}_\mathrm{comp} = \Psi(f_{\mathbf{\Theta}_\ell^\mathrm{comp}}(\mathbf{A}_{\ell-1}))$
        \STATE $\mathbf{E}_{\ell, c} \leftarrow {D}(\mathbf{S}_\mathrm{orig}, \mathbf{S}_\mathrm{comp})$
    \ENDFOR
\ENDFOR
\STATE $\mathbf{c}^* \leftarrow \text{DynamicProgramming}(\mathbf{E}, \mathbf{W}, \mathcal{E}_{\max})$
\STATE \textbf{return} $\mathbf{c}^*$
\end{algorithmic}
\end{algorithm}

\subsection{Error measures}
\label{app:error_measures}

We use the following measures with \AlgName{}, defined here with activation scores for \AlgNameAct{} and used equivalently directly on gradients for \AlgNameGrad{}:

\begin{itemize}
    \item \textbf{$L_2$ norm:} $D(\mathbf{S}_\mathrm{orig}, \mathbf{S}_\mathrm{comp}) := \|\mathbf{S}_\mathrm{orig} - \mathbf{S}_\mathrm{comp}\|_2$.
    \item \textbf{Cosine similarity:} We use the following calculation, which rewards strong angular alignment regardless of whether the vectors point in the same or opposite direction, and penalizes orthogonality. $D(\mathbf{S}_\mathrm{orig}, \mathbf{S}_\mathrm{comp}) := 1 - \|\frac{\mathbf{S}_\mathrm{orig} \cdot \mathbf{S}_\mathrm{comp}} {\lVert \mathbf{S}_\mathrm{orig} \rVert_2 \cdot \lVert \mathbf{S}_\mathrm{comp} \rVert_2}\|$.
    \item \textbf{Cauchy-Schwarz (CS) divergence:} We use kernel density estimation as proposed by \citet[Eq. 11]{yu2024cauchy} and estimate $D(\mathbf{S}_\mathrm{orig}, \mathbf{S}_\mathrm{comp})$ on the minibatch of activation scores ($\kappa$ is the RBF kernel function):
    \begin{equation*}
    \begin{aligned}
    D(\mathbf{S}_\mathrm{orig}, \mathbf{S}_\mathrm{comp}) &:=\log\!\Big(\frac{1}{m^{2}} \sum_{i,j=1}^{m} \kappa(\mathbf{S}_\mathrm{orig, i}, \mathbf{S}_\mathrm{orig, j})\Big) \\
    &+ \log\!\Big(\frac{1}{n^{2}} \sum_{i,j=1}^{n} \kappa(\mathbf{S}_\mathrm{comp, i}, \mathbf{S}_\mathrm{comp, j})\Big)\\
    &- 2 \log\!\Big(\frac{1}{mn} \sum_{i=1}^{m} \sum_{j=1}^{n} \kappa(\mathbf{S}_\mathrm{orig, i}, \mathbf{S}_\mathrm{comp, j})\Big).
    \end{aligned}
    \end{equation*}
    \item \textbf{Maximum mean discrepancy (MMD):}
    We follow \citet[Eq. 3]{gretton2012kerneltwosampletest} and estimate $D(\mathbf{S}_\mathrm{orig}, \mathbf{S}_\mathrm{comp})$ on the minibatch of activation scores with kernel density estimation ($\kappa$ is the RBF kernel function):
    \begin{equation*}
    \begin{aligned}
    D(\mathbf{S}_\mathrm{orig}, \mathbf{S}_\mathrm{comp}) &:=
      \frac{1}{m(m-1)}
      \sum_{i=1}^m
      \sum_{j \neq i}^m
      \kappa(\mathbf{S}_\mathrm{orig, i}, \mathbf{S}_\mathrm{orig, j}) \\
    &+
      \frac{1}{n(n-1)}
      \sum_{i=1}^{n}
      \sum_{j \neq i}^n
      \kappa(\mathbf{S}_\mathrm{comp, i}, \mathbf{S}_\mathrm{comp, j}) \\
    &-
      \frac{2}{mn}
      \sum_{i=1}^{m}
      \sum_{j=1}^{n}
      \kappa(\mathbf{S}_\mathrm{orig, i}, \mathbf{S}_\mathrm{comp, j}).
    \end{aligned}
    \end{equation*}
    \item \textbf{Kullback-Leibler (KL) divergence:} In contrast to CS divergence and MMD, we treat the activations as categorical distributions over their feature dimensions. We apply softmax on $\mathbf{S}_\mathrm{orig}$ and $\mathbf{S}_\mathrm{comp}$ followed by a logarithm on $\mathbf{S}_\mathrm{orig}$ before calculating KL divergence to avoid numerical issues during computation:
    \begin{equation*}
    D(\mathbf{S}_\mathrm{orig}, \mathbf{S}_\mathrm{comp}) := \mathrm{Softmax}(\mathbf{S}_\mathrm{comp}) \cdot \log \Big( \frac{\mathrm{Softmax}(\mathbf{S}_\mathrm{comp})}{\log\mathrm{Softmax}(\mathbf{S}_\mathrm{orig})} \Big)
    \end{equation*}
\end{itemize}

\newpage
\section{Additional results and experiment details}
\label{app:additional_results_experiment_details}

\subsection{Additional results}
\label{app:additional_results}

\cref{tab:txl_results,tab:wt103_txl_topk_results} show results for each \AlgName{} method after a set number of iterations, so \AlgName{} variants that converge faster over time may appear to have degraded performance compared to the gradient $L_2$ norm baseline. We therefore also provide our \txl{} sparsification results with values read at a given training time (4 hours of training after warm-up) rather than after 15,000 training iterations, and include new Accordion and LEGACY baseline results (\cref{tab:txl_topk_results_4h}). \cref{tab:txl_topk_results_4h} identifies one-shot and cyclic \AlgNameAct{} CosSim, and one-shot \AlgNameAct{} KLDiv, as having lower perplexity given the same training time as the cyclic gradient $L_2$ norm baseline.

Another important question for performance in communication-bound settings is how the models compare under a constraint on transmitted data volume. We show this in \cref{tab:txl_topk_results_5e9}, where results are obtained a set number of gradient elements have been communicated ($5 \times 10^{9}$ elements). \cref{tab:txl_topk_results_5e9} demonstrates that if a user's goal is to minimize perplexity while training in a heavily communication-bound setting, cyclic \AlgNameGrad{} KLDiv achieves the lowest perplexity for our given communication budget, with all \AlgName{} methods except one-shot \AlgNameGrad{} $L_2$ norm clearly surpassing the baselines, including one-shot \AlgNameAct{} CSDiv.

We provide new results for Accordion~\citep{agarwal2021accordion} and LEGACY~\citep{essoullami2026legacy} compared to selected \AlgName{} methods (\cref{tab:txl_topk_results_4h,tab:txl_topk_results_5e9}). To measure effect on a larger-scale model and more communication-bound training, we performed new experiments on \txl{}. We follow their papers and evaluate training with top-$k$ sparsification, the only scheme for which the Accordion and LEGACY papers provide experimental results and compression profile recommendations for language models. For Accordion, we use $\ell_{\mathrm{low}} = 0.99, \ell_{\mathrm{high}} = 0.02$, their recommended profiles for training LSTM (their only tested language model). LEGACY provides \txl{} results for several configurations; we selected the configuration for which they reported the lowest perplexity, namely LEGACY-L with $S_{70}L_{9.9}$. We emphasize that in contrast, \AlgName{} automatically selects a profile, removing the need for extensive search for compression profiles which both other methods rely upon.

While Accordion adapts to critical learning regimes during training to avoid performance degradation during those regimes, it applies very conservative sparsification when a regime is detected, yielding a very low compression ratio and substantially slower training performance. LEGACY-L divides layers into groups by their sizes, and requires handpicking $k$ ratios for each group. Their selected $k$ ratios reaching the lowest perplexity in their results gave a much more conservative compression ratio than the \AlgName{} methods, and had a higher perplexity than \AlgNameAct{} CosSim, both cyclic and one-shot variants, in \cref{tab:txl_topk_results_4h}.

Since Accordion and LEGACY were implemented and configured after our other experiments, their runs were run with new code and configuration with more CPU cores, which made them about $3.5\times$ faster per iteration in uncompressed warm-up (which otherwise took the same time across methods), with a lasting effect also later in training. Their results therefore show much faster throughput than what one would expect had they been tested at the same configuration as other runs. Even still, the \AlgNameAct{} CosSim variants beat both Accordion and LEGACY while at a significant disadvantage.

\cref{tab:txl_topk_significance_4h,tab:txl_topk_significance_5e9} show Welch's $t$-tests with Holm correction for the different methods against the gradient $L_2$ norm baseline, where the null hypothesis is $\Delta = 0$ for each metric compared to the corresponding gradient $L_2$ norm value. $\Delta$ is the difference of the means (method $-$ baseline), and $p_{\mathrm{Holm}}$ is in bold when below 0.05. We find that at the same given point in training time, \AlgNameAct{} CosSim, one-shot and cyclic, and \AlgNameAct{} KLDiv, one-shot, all have significantly lower perplexities and lower communication. At a fixed communication budget, all \AlgName{} methods except one-shot \AlgNameGrad{} $L_2$ norm have significantly lower perplexities than the gradient $L_2$ norm baseline.

We also provide a table of perplexity as a function of cumulative communicated bytes for all methods (\cref{tab:txl_topk_perplexity_bytes}); each communicated element takes 4 bytes (values in FP32 and indices in INT32).

\begin{table*}[t]
\centering
\caption{\txl{} top-$k$ sparsification fixed at 4 hours of training after warm-up.}
\label{tab:txl_topk_results_4h}

\resizebox{\textwidth}{!}{%
\begin{tabular}{lllcccc}
\toprule
& Selection & Error measure & Iteration & Perplexity $\downarrow$ & Comp. ratio $\uparrow$ & Comm.\ elements ($\times 10^{10}$) $\downarrow$ \\
\midrule
\multirow{5}{*}{Baseline} & \multirow{3}{*}{---} & No compression & 4713 $\pm$ 168 & 41.90 $\pm$ 0.87 & 1.0 $\pm$ 0.0 & 71.27 $\pm$ 3.22 \\
 &  & Uniform & 3322 $\pm$ 141 & 56.80 $\pm$ 1.90 & 5.0 $\pm$ 0.0 & 8.98 $\pm$ 0.54 \\
 &  & LEGACY-L & 9342 $\pm$ 446 & 35.79 $\pm$ 0.65 & 5.0 $\pm$ 0.0 & 31.78 $\pm$ 1.70 \\
 & \multirow{2}{*}{Cyclic} & Accordion & 3772 $\pm$ 19 & 49.44 $\pm$ 0.30 & 1.6 $\pm$ 0.0 & 32.77 $\pm$ 0.74 \\
 &  & $L_2$ Norm & 6410 $\pm$ 137 & 37.99 $\pm$ 0.29 & 17.9 $\pm$ 0.6 & 5.81 $\pm$ 0.15 \\

\midrule

\multirow{6}{*}{\AlgNameAct{}} & \multirow{3}{*}{Cyclic} & CosSim & 8874 $\pm$ 288 & \underline{34.71 $\pm$ 0.19} & 60.0 $\pm$ 6.8 & 2.54 $\pm$ 0.23 \\
 &  & CSDiv & 9745 $\pm$ 51 & 49.72 $\pm$ 2.74 & 100.1 $\pm$ 1.9 & 1.68 $\pm$ 0.04 \\
 &  & KLDiv & 9474 $\pm$ 171 & 38.82 $\pm$ 0.88 & 86.3 $\pm$ 7.7 & 1.89 $\pm$ 0.15 \\
\cmidrule(lr){2-7}
 & \multirow{3}{*}{One-shot} & CosSim & 9060 $\pm$ 47 & \textbf{33.81 $\pm$ 0.14} & 61.7 $\pm$ 2.9 & 2.51 $\pm$ 0.11 \\
 &  & CSDiv & 10436 $\pm$ 169 & 55.17 $\pm$ 11.49 & 446.9 $\pm$ 4.4 & \textbf{0.41 $\pm$ 0.00} \\
 &  & KLDiv & 9969 $\pm$ 349 & 35.96 $\pm$ 0.14 & 192.1 $\pm$ 37.1 & \underline{0.92 $\pm$ 0.17} \\

\midrule

\multirow{3}{*}{\AlgNameGrad{}} & Cyclic & KLDiv & 10664 $\pm$ 323 & 49.49 $\pm$ 0.69 & \textbf{450.3 $\pm$ 1.1} & \textbf{0.41 $\pm$ 0.01} \\
\cmidrule(lr){2-7}
 & \multirow{2}{*}{One-shot} & $L_2$ Norm & 6019 $\pm$ 92 & 38.43 $\pm$ 0.41 & 16.7 $\pm$ 0.3 & 5.77 $\pm$ 0.01 \\
 &  & KLDiv & 10597 $\pm$ 202 & 52.19 $\pm$ 6.24 & \underline{450.1 $\pm$ 1.0} & \textbf{0.41 $\pm$ 0.01} \\

\bottomrule
\end{tabular}%
}
\end{table*}

\begin{table*}[t]
\centering
\caption{\txl{} top-$k$ sparsification fixed at $5 \times 10^{9}$ communicated elements after warm-up.}
\label{tab:txl_topk_results_5e9}

\resizebox{\textwidth}{!}{%
\begin{tabular}{lllccc}
\toprule
& Selection & Error measure & Iteration & Perplexity $\downarrow$ & Comp. ratio $\uparrow$ \\
\midrule
\multirow{5}{*}{Baseline} & \multirow{3}{*}{---} & No compression$^{\ddagger}$ & \textit{1500 $\pm$ 0} & \textit{101.78 $\pm$ 0.60} & \textit{1.0 $\pm$ 0.0} \\
 &  & Uniform$^{\ddagger}$ & \textit{1500 $\pm$ 0} & \textit{117.14 $\pm$ 1.85} & \textit{5.0 $\pm$ 0.0} \\
 &  & LEGACY-L$^{\ddagger}$ & \textit{1500 $\pm$ 0} & \textit{105.89 $\pm$ 1.14} & \textit{5.0 $\pm$ 0.0} \\
 & \multirow{2}{*}{Cyclic} & Accordion$^{\ddagger}$ & \textit{1500 $\pm$ 0} & \textit{117.49 $\pm$ 0.67} & \textit{5.0 $\pm$ 0.0} \\
 &  & $L_2$ Norm$^{\ddagger}$ & \textit{1500 $\pm$ 0} & \textit{110.90 $\pm$ 1.88} & \textit{16.3 $\pm$ 0.2} \\

\midrule

\multirow{6}{*}{\AlgNameAct{}} & \multirow{3}{*}{Cyclic} & CosSim & 2346 $\pm$ 194 & 79.92 $\pm$ 5.15 & 51.7 $\pm$ 7.5 \\
 &  & CSDiv & 6698 $\pm$ 12 & 64.52 $\pm$ 2.99 & 218.8 $\pm$ 0.5 \\
 &  & KLDiv & 6073 $\pm$ 66 & 48.93 $\pm$ 1.29 & 194.8 $\pm$ 2.5 \\
\cmidrule(lr){2-6}
 & \multirow{3}{*}{One-shot} & CosSim & 2506 $\pm$ 72 & 77.39 $\pm$ 1.36 & 57.8 $\pm$ 2.8 \\
 &  & CSDiv & 12924 $\pm$ 88 & 49.60 $\pm$ 6.89 & \underline{457.8 $\pm$ 3.4} \\
 &  & KLDiv & 5818 $\pm$ 968 & \underline{48.45 $\pm$ 5.15} & 184.9 $\pm$ 37.2 \\

\midrule

\multirow{3}{*}{\AlgNameGrad{}} & Cyclic & KLDiv & 12968 $\pm$ 10 & \textbf{46.32 $\pm$ 0.68} & \textbf{459.5 $\pm$ 0.4} \\
\cmidrule(lr){2-6}
 & \multirow{2}{*}{One-shot} & $L_2$ Norm$^{\ddagger}$ & \textit{1500 $\pm$ 0} & \textit{110.84 $\pm$ 1.00} & \textit{16.0 $\pm$ 0.3} \\
 &  & KLDiv & 12970 $\pm$ 15 & 49.20 $\pm$ 6.63 & \textbf{459.5 $\pm$ 0.6} \\

\bottomrule
\end{tabular}%
}
\par\smallskip{\footnotesize $^{\ddagger}$ Uniform top-$k$: already at $1.93 \times 10^{10}$ communicated elements at its first validation after warm-up (step 1500). Gradient $L_2$ norm, cyclic: between $5.85 \times 10^{9}$ and $5.99 \times 10^{9}$ communicated elements. \AlgNameGrad{} $L_2$ norm, one-shot: between $5.95 \times 10^{9}$ and $6.08 \times 10^{9}$ communicated elements. Accordion: $1.93 \times 10^{10}$ communicated elements. LEGACY-L: $1.90 \times 10^{10}$ communicated elements. No compression: $9.60 \times 10^{10}$ communicated elements.}
\end{table*}

\begin{table*}[t]
\centering
\caption{Top-$k$ sparsification, fixed training time: each method against gradient $L_2$ norm, cyclic.}
\label{tab:txl_topk_significance_4h}

\resizebox{\textwidth}{!}{%
\begin{tabular}{lllccccccccc}
\toprule
& & & \multicolumn{3}{c}{Perplexity} & \multicolumn{3}{c}{Comp. ratio} & \multicolumn{3}{c}{Comm.\ elements ($\times 10^{10}$)} \\
\cmidrule(lr){4-6} \cmidrule(lr){7-9} \cmidrule(lr){10-12}
& Selection & Error measure & $\Delta$ & $p$ & $p_{\mathrm{Holm}}$ & $\Delta$ & $p$ & $p_{\mathrm{Holm}}$ & $\Delta$ & $p$ & $p_{\mathrm{Holm}}$ \\
\midrule
\multirow{4}{*}{Baseline} & \multirow{3}{*}{---} & No compression & $+$3.91 & 0.010 & 0.070 & $-$16.9 & $<$0.001 & \textbf{0.004} & $+$65.46 & $<$0.001 & \textbf{0.003} \\
 &  & Uniform & $+$18.82 & 0.003 & \textbf{0.022} & $-$12.9 & $<$0.001 & \textbf{0.005} & $+$3.17 & 0.007 & \textbf{0.013} \\
 &  & LEGACY-L & $-$2.19 & 0.015 & 0.092 & $-$12.8 & $<$0.001 & \textbf{0.005} & $+$25.97 & 0.001 & \textbf{0.004} \\
 & Cyclic & Accordion & $+$11.45 & $<$0.001 & \textbf{$<$0.001} & $-$16.3 & $<$0.001 & \textbf{0.004} & $+$26.96 & $<$0.001 & \textbf{0.001} \\

\midrule

\multirow{6}{*}{\AlgNameAct{}} & \multirow{3}{*}{Cyclic} & CosSim & $-$3.28 & $<$0.001 & \textbf{0.003} & $+$42.1 & 0.008 & \textbf{0.025} & $-$3.27 & $<$0.001 & \textbf{0.001} \\
 &  & CSDiv & $+$11.73 & 0.017 & 0.092 & $+$82.2 & $<$0.001 & \textbf{$<$0.001} & $-$4.13 & $<$0.001 & \textbf{0.001} \\
 &  & KLDiv & $+$0.84 & 0.235 & 0.706 & $+$68.5 & 0.004 & \textbf{0.020} & $-$3.92 & $<$0.001 & \textbf{$<$0.001} \\
\cmidrule(lr){2-12}
 & \multirow{3}{*}{One-shot} & CosSim & $-$4.18 & $<$0.001 & \textbf{0.003} & $+$43.9 & 0.001 & \textbf{0.006} & $-$3.30 & $<$0.001 & \textbf{$<$0.001} \\
 &  & CSDiv & $+$17.18 & 0.281 & 0.706 & $+$429.0 & 0.004 & \textbf{0.020} & $-$5.40 & $<$0.001 & \textbf{0.002} \\
 &  & KLDiv & $-$2.02 & 0.002 & \textbf{0.018} & $+$174.3 & 0.015 & \textbf{0.030} & $-$4.89 & $<$0.001 & \textbf{$<$0.001} \\

\midrule

\multirow{3}{*}{\AlgNameGrad{}} & Cyclic & KLDiv & $+$11.50 & $<$0.001 & \textbf{0.003} & $+$432.4 & $<$0.001 & \textbf{$<$0.001} & $-$5.40 & $<$0.001 & \textbf{0.002} \\
\cmidrule(lr){2-12}
 & \multirow{2}{*}{One-shot} & $L_2$ Norm & $+$0.45 & 0.338 & 0.706 & $-$1.2 & 0.055 & 0.055 & $-$0.04 & 0.656 & 0.656 \\
 &  & KLDiv & $+$14.20 & 0.058 & 0.234 & $+$432.3 & $<$0.001 & \textbf{$<$0.001} & $-$5.40 & $<$0.001 & \textbf{0.002} \\

\bottomrule
\end{tabular}%
}
\end{table*}

\begin{table*}[t]
\centering
\caption{Top-$k$ sparsification after $5 \times 10^{9}$ communicated elements after warm-up: each method against gradient $L_2$ norm, cyclic.}
\label{tab:txl_topk_significance_5e9}

\resizebox{\textwidth}{!}{%
\begin{tabular}{lllcccccc}
\toprule
& & & \multicolumn{3}{c}{Perplexity} & \multicolumn{3}{c}{Comp. ratio} \\
\cmidrule(lr){4-6} \cmidrule(lr){7-9}
& Selection & Error measure & $\Delta$ & $p$ & $p_{\mathrm{Holm}}$ & $\Delta$ & $p$ & $p_{\mathrm{Holm}}$ \\
\midrule
\multirow{4}{*}{Baseline} & \multirow{3}{*}{---} & No compression$^{\ddagger}$ & $-$9.12 & 0.009 & \textbf{0.043} & $-$15.3 & $<$0.001 & \textbf{$<$0.001} \\
 &  & Uniform$^{\ddagger}$ & $+$6.24 & 0.015 & 0.060 & $-$11.3 & $<$0.001 & \textbf{$<$0.001} \\
 &  & LEGACY-L$^{\ddagger}$ & $-$5.01 & 0.025 & 0.060 & $-$11.2 & $<$0.001 & \textbf{$<$0.001} \\
 & Cyclic & Accordion$^{\ddagger}$ & $+$6.59 & 0.017 & 0.060 & $-$11.3 & $<$0.001 & \textbf{$<$0.001} \\

\midrule

\multirow{6}{*}{\AlgNameAct{}} & \multirow{3}{*}{Cyclic} & CosSim & $-$30.98 & 0.005 & \textbf{0.027} & $+$35.4 & 0.014 & \textbf{0.043} \\
 &  & CSDiv & $-$46.38 & $<$0.001 & \textbf{$<$0.001} & $+$202.5 & $<$0.001 & \textbf{$<$0.001} \\
 &  & KLDiv & $-$61.97 & $<$0.001 & \textbf{$<$0.001} & $+$178.5 & $<$0.001 & \textbf{$<$0.001} \\
\cmidrule(lr){2-9}
 & \multirow{3}{*}{One-shot} & CosSim & $-$33.51 & $<$0.001 & \textbf{$<$0.001} & $+$41.6 & 0.001 & \textbf{0.006} \\
 &  & CSDiv & $-$61.30 & 0.002 & \textbf{0.017} & $+$441.5 & $<$0.001 & \textbf{$<$0.001} \\
 &  & KLDiv & $-$62.45 & $<$0.001 & \textbf{0.007} & $+$168.7 & 0.016 & \textbf{0.043} \\

\midrule

\multirow{3}{*}{\AlgNameGrad{}} & Cyclic & KLDiv & $-$64.57 & $<$0.001 & \textbf{$<$0.001} & $+$443.2 & $<$0.001 & \textbf{$<$0.001} \\
\cmidrule(lr){2-9}
 & \multirow{2}{*}{One-shot} & $L_2$ Norm$^{\ddagger}$ & $-$0.06 & 0.968 & 0.968 & $-$0.3 & 0.308 & 0.308 \\
 &  & KLDiv & $-$61.70 & 0.002 & \textbf{0.017} & $+$443.3 & $<$0.001 & \textbf{$<$0.001} \\

\bottomrule
\end{tabular}%
}
\par\smallskip{\footnotesize $^{\ddagger}$ Already past the budget at the first validation after warm-up (iteration 1500), so read there: no compression at $9.60 \times 10^{10}$ communicated elements; Accordion at $1.93 \times 10^{10}$; LEGACY-L at $1.90 \times 10^{10}$; uniform top-$k$ at $1.93 \times 10^{10}$; gradient $L_2$ norm, cyclic at $5.85 \times 10^{9}$ to $5.99 \times 10^{9}$; \AlgNameGrad{} $L_2$ norm, one-shot at $5.95 \times 10^{9}$ to $6.08 \times 10^{9}$.}
\end{table*}

\begin{table*}[t]
\centering
\caption{Top-$k$ sparsification: validation perplexity after a number of communicated bytes (number of communicated elements in parenthesis).}
\label{tab:txl_topk_perplexity_bytes}

\resizebox{\textwidth}{!}{%
\begin{tabular}{lllcccc}
\toprule
& & & \multicolumn{4}{c}{Perplexity $\downarrow$ after communicating} \\
\cmidrule(lr){4-7}
& Selection & Error measure & 4\,GB ($10^{9}$) & 40\,GB ($10^{10}$) & 400\,GB ($10^{11}$) & 4\,TB ($10^{12}$) \\
\midrule
\multirow{5}{*}{Baseline} & \multirow{3}{*}{---} & No compression & $\ddagger$ & $\ddagger$ & 99.96 $\pm$ 0.60 & 37.27 $\pm$ 0.21 \\
 &  & Uniform & $\ddagger$ & $\ddagger$ & 53.67 $\pm$ 0.13 & $\dagger$ \\
 &  & LEGACY-L & $\ddagger$ & $\ddagger$ & 54.22 $\pm$ 0.33 & $\dagger$ \\
 & \multirow{2}{*}{Cyclic} & Accordion & $\ddagger$ & $\ddagger$ & 58.92 $\pm$ 0.05 & $\dagger$ \\
 &  & $L_2$ Norm & $\ddagger$ & 88.28 $\pm$ 0.54 & \textbf{29.29 $\pm$ 0.05} & $\dagger$ \\

\midrule

\multirow{6}{*}{\AlgNameAct{}} & \multirow{3}{*}{Cyclic} & CosSim & $\ddagger$ & 54.93 $\pm$ 4.28 & $\dagger$ & $\dagger$ \\
 &  & CSDiv & 126.71 $\pm$ 4.62 & 56.62 $\pm$ 2.55 & $\dagger$ & $\dagger$ \\
 &  & KLDiv & 139.21 $\pm$ 5.33 & \underline{44.14 $\pm$ 0.72} & $\dagger$ & $\dagger$ \\
\cmidrule(lr){2-7}
 & \multirow{3}{*}{One-shot} & CosSim & $\ddagger$ & 52.39 $\pm$ 0.72 & $\dagger$ & $\dagger$ \\
 &  & CSDiv & \textbf{122.76 $\pm$ 4.87} & $\dagger$ & $\dagger$ & $\dagger$ \\
 &  & KLDiv & 133.70 $\pm$ 2.74 (2/3) & \textbf{35.00 $\pm$ 2.26} & $\dagger$ & $\dagger$ \\

\midrule

\multirow{3}{*}{\AlgNameGrad{}} & Cyclic & KLDiv & 125.88 $\pm$ 2.28 & $\dagger$ & $\dagger$ & $\dagger$ \\
\cmidrule(lr){2-7}
 & \multirow{2}{*}{One-shot} & $L_2$ Norm & $\ddagger$ & 88.04 $\pm$ 0.52 & \underline{31.09 $\pm$ 0.13} & $\dagger$ \\
 &  & KLDiv & \underline{123.82 $\pm$ 1.81} & $\dagger$ & $\dagger$ & $\dagger$ \\

\bottomrule
\end{tabular}%
}
\par\smallskip{\footnotesize $\ddagger$ Already past this budget at the first validation after warm-up (iteration 1500). \\
$\dagger$ Training ended before this budget. (2/3): only two of the three runs are read at this budget; the third was already past it at its first validation after warm-up.}
\end{table*}

\begin{table*}[ht]
\centering
\caption{Results for selected \AlgName{} variants with low-rank approximation training \txl{} on \wikitext{}, on 8 nodes with 2 GPUs each. All results are reported from a single run and use cyclic selection. The best results are highlighted in bold, and the second best results are underlined.}
\label{tab:txl_results_8n2g}

\resizebox{\textwidth}{!}{%
\begin{tabular}{llcccc}
\toprule
& Error measure & Perplexity $\downarrow$ & Comp. ratio $\uparrow$ & Total time (s) $\downarrow$ & $\Delta$Time \\
\midrule

Baseline
& Gradient $L_2$ Norm & \underline{28.12} & 23.3 & 23663 & --- \\

\midrule

\multirow{2}{*}{\AlgNameAct{}}
& CosSim & \textbf{28.01} & 16.2 & 23854 & \timeup{0.8\%} \\
& KLDiv  & 28.42 & \underline{37.6} & \textbf{21739} & \timedown{8.1\%} \\

\midrule

\AlgNameGrad{}
& KLDiv & 28.47 & \textbf{51.3} & \underline{22326} & \timedown{5.7\%} \\

\bottomrule
\end{tabular}%
}
\end{table*}

\begin{table*}[ht]
\centering
\caption{Results for \AlgName{} with low-rank approximation training \rneighteen{} on \cifar{}. The best results are highlighted in bold. Results for Accordion~\citep{agarwal2021accordion} and LEGACY~\citep{essoullami2026legacy} are presented from \citet[Table 3]{essoullami2026legacy} for comparison. We achieve increased compression ratio at similar accuracy recovery compared to the baselines, with lowered training time for one-shot methods.}
\label{tab:cifar_rn18_results}

\resizebox{\textwidth}{!}{%
\begin{tabular}{lllcccc}
\toprule
& Selection
& \makecell{Comp. error\\measure}
& Top-1 acc. $\uparrow$ & Comp. ratio $\uparrow$ & Total time (s) $\downarrow$ & $\Delta$Time \\
\midrule

\multirow{4}{*}{Baseline}
& --- & Uniform
& 75.55 $\pm$ 0.31 & 72.2 $\pm$ 0.0 & 2052 $\pm$ 6 & \timedown{6.2\%} \\
& --- & Accordion
& 75.11 & --- & --- & --- \\
& --- & LEGACY
& 75.55 & --- & --- & --- \\
& Cyclic & $L_2$ Norm (\lgreco{})
& 75.36 $\pm$ 0.14 & 108.4 $\pm$ 0.7 & 2188 $\pm$ 9 & --- \\

\midrule

\multirow{12}{*}{\AlgNameAct{}}
& \multirow{5}{*}{Cyclic}
& $L_2$ Norm & 74.97 $\pm$ 0.32 & 115.9 $\pm$ 3.2 & 2240 $\pm$ 11 & \timeup{2.4\%} \\
& & CosSim   & 75.30 $\pm$ 0.21 & 119.6 $\pm$ 4.6 & 2363 $\pm$ 15 & \timeup{8.0\%} \\
& & CSDiv    & 75.11 $\pm$ 0.36 & 121.5 $\pm$ 0.8 & 2284 $\pm$ 5 & \timeup{4.4\%} \\
& & KLDiv    & 75.01 $\pm$ 0.19 & 124.8 $\pm$ 2.0 & 2234 $\pm$ 10 & \timeup{2.1\%} \\
& & MMD      & 75.31 $\pm$ 0.41 & 123.4 $\pm$ 3.9 & 2277 $\pm$ 11 & \timeup{4.1\%} \\
\cmidrule(lr){2-7}
& \multirow{5}{*}{One-shot}
& $L_2$ Norm & 75.23 $\pm$ 0.18 & 90.8 $\pm$ 4.2 & 2077 $\pm$ 19 & \timedown{5.1\%} \\
& & CosSim   & 75.46 $\pm$ 0.13 & 94.2 $\pm$ 4.9 & 2178 $\pm$ 18 & \timedown{0.5\%} \\
& & CSDiv    & 75.30 $\pm$ 0.18 & 98.6 $\pm$ 4.4 & 2069 $\pm$ 4 & \timedown{5.4\%} \\
& & KLDiv    & 75.12 $\pm$ 0.25 & 105.7 $\pm$ 0.5 & 2072 $\pm$ 14 & \timedown{5.3\%} \\
& & MMD      & 75.24 $\pm$ 0.43 & 84.5 $\pm$ 2.9 & 2075 $\pm$ 14 & \timedown{5.2\%} \\

\midrule

\multirow{11}{*}{\AlgNameGrad{}}
& \multirow{4}{*}{Cyclic}
& CosSim   & 75.26 $\pm$ 0.24 & 105.2 $\pm$ 0.7 & 2313 $\pm$ 26 & \timeup{5.7\%} \\
& & CSDiv  & 75.10 $\pm$ 0.09 & 122.5 $\pm$ 2.4 & 2230 $\pm$ 7 & \timeup{1.9\%} \\
& & KLDiv & 74.95 $\pm$ 0.25 & 134.0 $\pm$ 0.2 & 2169 $\pm$ 11 & \timedown{0.9\%} \\
& & MMD & 75.60 $\pm$ 0.33 & 126.5 $\pm$ 4.4 & 2247 $\pm$ 14 & \timeup{2.7\%} \\
\cmidrule(lr){2-7}
& \multirow{5}{*}{One-shot}
& $L_2$ Norm & 75.34 $\pm$ 0.05 & 106.1 $\pm$ 1.7 & 2076 $\pm$ 12 & \timedown{5.1\%} \\
& & CosSim   & \textbf{75.84 $\pm$ 0.38} & 93.4 $\pm$ 1.0 & 2178 $\pm$ 19 & \timedown{0.5\%} \\
& & CSDiv    & 74.97 $\pm$ 0.24 & \textbf{136.0 $\pm$ 0.0} & \textbf{2025 $\pm$ 20} & \timedown{7.4\%} \\
& & KLDiv    & 75.16 $\pm$ 0.22 & 134.6 $\pm$ 1.4 & 2049 $\pm$ 10 & \timedown{6.4\%} \\
& & MMD      & 74.99 $\pm$ 0.32 & 112.5 $\pm$ 9.5 & 2074 $\pm$ 9 & \timedown{5.2\%} \\

\bottomrule
\end{tabular}%
}
\end{table*}

\paragraph{Layer-wise adaptive low-rank approximation with ResNet models.}
We apply \AlgName{} for layer-wise adaptive low-rank approximation when training \rneighteen{} on \cifar{} (\cref{tab:cifar_rn18_results}). Overall, most adaptive variants, especially those based on information-theoretic and kernel measures, substantially improve the \textit{compression ratio} relative to the gradient $L_2$-norm and uniform compression baselines, while remaining within about $0.5\%$ top-1 \textit{accuracy} of these baselines and within about $1\%$ of the no-compression model. One-shot variants generally achieve compression comparable to their cyclic counterparts, with some measures giving slightly higher and others slightly lower compression, but without clear loss in accuracy. Because one-shot selection avoids repeated evaluations, it consistently reduces wall-clock training time relative to the cyclic gradient $L_2$ norm baseline, and in some cases even undercuts the uniform baseline. Even with higher compression ratios, we did not measure significantly lowered training times on \rneighteen{} experiments beyond time savings from one-shot error measurements. We attribute this to \rneighteen{} being a relatively small model (12M parameters), making the communication bottleneck so small that timing gains become marginal. Nevertheless, these results show that \AlgName{} can substantially increase low-rank compression ratios while maintaining baseline-level accuracy, and that one-shot selection can achieve similar gains with limited runtime overhead.

We also use \AlgName{} with low-rank approximation when training \rnfifty{} on \imagenet{}. Due to limited computational resources, we only evaluate a subset of measures, but the trends closely mirror those observed for \rneighteen{} on \cifar{}: our cyclic variants increase \textit{compression ratio} compared to both baselines while maintaining \textit{accuracy} and \textit{training time} close to them. One-shot variants generally match or slightly improve baseline accuracies at similar or slightly lower compression, and achieve among the lowest total training times reported. Though this is a larger-scale setting than with \rneighteen{}/\cifar{}, the model size is at a significantly smaller scale (26M parameters) than \txl{} (192M parameters), limiting the potential for as significant timing gains as we observe in \cref{tab:txl_results}.

\begin{table*}[ht]
\centering
\caption{Results for \AlgName{} with low-rank approximation for training \rnfifty{} on \imagenet{}.}
\label{tab:imagenet_rn50_results}

\setlength{\tabcolsep}{4pt}
\resizebox{\textwidth}{!}{%
\begin{tabular}{lllccccc}
\toprule
& Selection & Measure & Top-1 acc. $\uparrow$ & Top-5 acc. $\uparrow$ & Ratio $\uparrow$ & Time (s) $\downarrow$ & $\Delta$Time \\
\midrule

\multirow{2}{*}{Baseline}
& --- & Uniform
& 75.16 $\pm$ 0.43 & 92.34 $\pm$ 0.27 & 66.54 $\pm$ 0.00 & 22290 $\pm$ 10 & \timeup{1.11\%} \\
& Cyclic & $L_2$ Norm
& 75.30 $\pm$ 0.30 & 92.48 $\pm$ 0.12 & 96.66 $\pm$ 0.45 & 22045 $\pm$ 31 & --- \\

\midrule

\multirow{5}{*}{\AlgNameAct{}}
& \multirow{3}{*}{Cyclic}
& CosSim & \textbf{75.64 $\pm$ 0.01} & 92.71 $\pm$ 0.07 & 97.93 $\pm$ 0.46 & 22319 $\pm$ 129 & \timeup{1.24\%} \\
& & CSDiv & 75.33 $\pm$ 0.03 & 92.35 $\pm$ 0.06 & \textbf{109.28 $\pm$ 2.53} & 22228 $\pm$ 58 & \timeup{0.83\%} \\
& & MMD   & 75.06 $\pm$ 0.16 & 92.33 $\pm$ 0.11 & 104.76 $\pm$ 1.26 & 22258 $\pm$ 46 & \timeup{0.97\%} \\
\cmidrule(lr){2-8}
& \multirow{2}{*}{One-shot}
& CosSim & 75.42 $\pm$ 0.08 & 92.51 $\pm$ 0.10 & 92.06 $\pm$ 6.74 & 22185 $\pm$ 89 & \timeup{0.64\%} \\
& & CSDiv & 75.41 $\pm$ 0.43 & 92.55 $\pm$ 0.22 & 93.37 $\pm$ 0.93 & 22037 $\pm$ 22 & \timedown{0.04\%} \\

\midrule

\AlgNameGrad{}
& One-shot
& $L_2$ Norm & 75.60 $\pm$ 0.15 & \textbf{92.73 $\pm$ 0.04} & 94.25 $\pm$ 5.58 & \textbf{22034 $\pm$ 3} & \timedown{0.05\%} \\

\bottomrule
\end{tabular}%
}
\end{table*}

\begin{figure}[h]
    \centering
    \includegraphics[width=\linewidth]{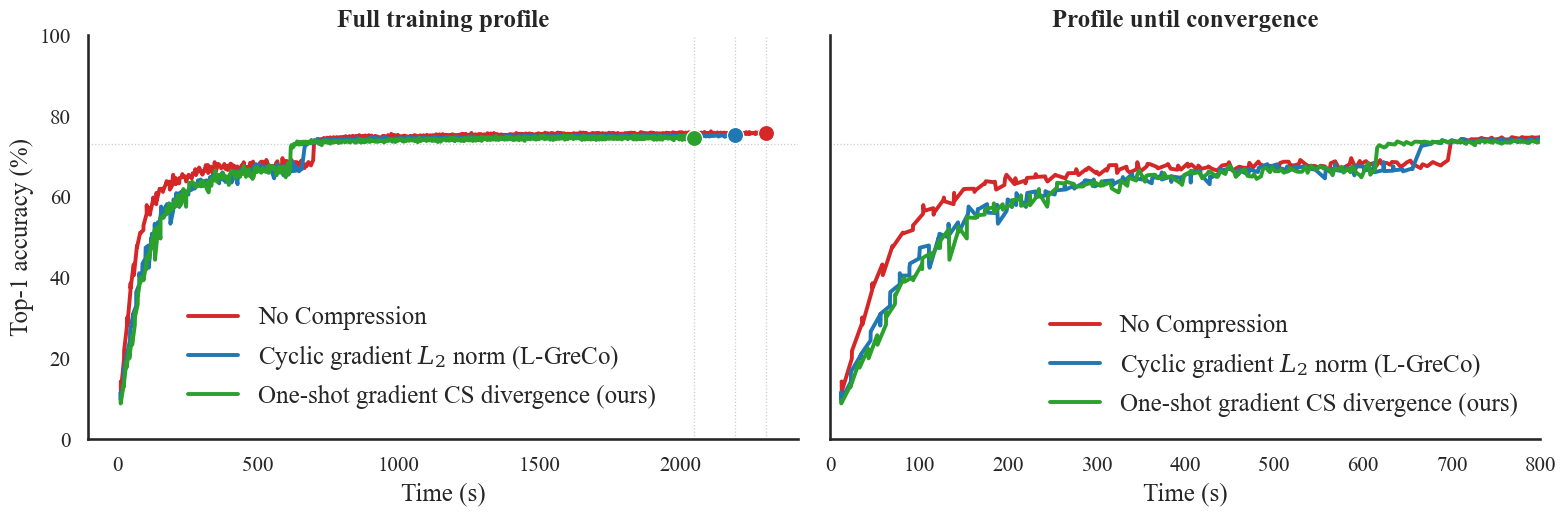}
    \caption{Validation accuracy over time during ResNet18/CIFAR-100 training with \psgd{}. We achieve faster wall-clock convergence with one-shot gradient CS divergence (ours) against no compression and the cyclic gradient $L_2$ norm baseline.}
    \label{fig:acc_time}
\end{figure}

\begin{table*}[ht]
\centering
\caption{Results for \AlgName{} with sparsification and unbiased quantization to train \rneighteen{} on \cifar{}. Almost every method more than doubles compression ratio with similar accuracy for sparsification. MMD achieves some increased compression with unbiased quantization at comparable accuracy to baselines.}
\label{tab:cifar_rn18_topk_qsgd_results}

\setlength{\tabcolsep}{4pt}
\resizebox{\textwidth}{!}{%
\begin{tabular}{lllcccc}
\toprule
\multirow{2}{*}{}
& \multirow{2}{*}{Selection}
& \multirow{2}{*}{Measure}
& \multicolumn{2}{c}{Top-$k$ sparsification}
& \multicolumn{2}{c}{Unbiased quantization} \\
\cmidrule(lr){4-5} \cmidrule(lr){6-7}
& & &
Top-1 Acc. $\uparrow$ & Ratio $\uparrow$ &
Top-1 Acc. $\uparrow$ & Ratio $\uparrow$ \\
\midrule

\multirow{2}{*}{Baseline}
& --- & Uniform
& 74.43 $\pm$ 0.34 & 47.97 $\pm$ 0.00
& 74.50 $\pm$ 0.24 & 7.88 $\pm$ 0.00 \\
& Cyclic & $L_2$ Norm
& 74.16 $\pm$ 0.05 & 101.16 $\pm$ 3.71
& \textbf{75.45 $\pm$ 0.44} & 11.02 $\pm$ 0.03 \\

\midrule

\multirow{10}{*}{\AlgNameAct{}}
& \multirow{5}{*}{Cyclic}
& $L_2$ Norm & 73.87 $\pm$ 0.59 & 204.93 $\pm$ 3.91 & 74.41 $\pm$ 0.44 & 12.80 $\pm$ 0.23 \\
& & CosSim   & 74.40 $\pm$ 0.07 & 187.23 $\pm$ 40.94 & 73.69 $\pm$ 0.27 & 14.56 $\pm$ 0.11 \\
& & CSDiv    & 73.74 $\pm$ 0.28 & 231.23 $\pm$ 74.09 & 72.62 $\pm$ 0.19 & 15.00 $\pm$ 0.02 \\
& & KLDiv    & 73.70 $\pm$ 0.29 & 254.15 $\pm$ 51.09 & 73.56 $\pm$ 0.22 & 14.66 $\pm$ 0.10 \\
& & MMD      & 74.03 $\pm$ 0.61 & 206.35 $\pm$ 9.78 & 72.35 $\pm$ 0.48 & \textbf{15.04 $\pm$ 0.04} \\
\cmidrule(lr){2-7}
& \multirow{5}{*}{One-shot}
& $L_2$ Norm & 74.42 $\pm$ 0.01 & 268.96 $\pm$ 15.24 & 74.74 $\pm$ 0.42 & 12.22 $\pm$ 0.04 \\
& & CosSim   & 74.22 $\pm$ 0.57 & \textbf{337.17 $\pm$ 10.48} & 73.99 $\pm$ 0.73 & 13.63 $\pm$ 1.15 \\
& & CSDiv    & 74.20 $\pm$ 0.32 & 302.32 $\pm$ 0.00 & 74.33 $\pm$ 0.20 & 13.80 $\pm$ 0.33 \\
& & KLDiv    & 74.41 $\pm$ 0.19 & 319.48 $\pm$ 14.69 & 74.49 $\pm$ 0.40 & 12.61 $\pm$ 0.67 \\
& & MMD      & 73.98 $\pm$ 0.40 & 305.82 $\pm$ 7.29 & 74.19 $\pm$ 0.16 & 13.94 $\pm$ 0.18 \\

\midrule

\multirow{9}{*}{\AlgNameGrad{}}
& \multirow{4}{*}{Cyclic}
& CosSim   & 74.25 $\pm$ 0.42 & 202.31 $\pm$ 2.38 & 73.58 $\pm$ 0.11 & 14.09 $\pm$ 0.01 \\
& & CSDiv  & 74.49 $\pm$ 0.45 & 292.36 $\pm$ 7.96 & 72.40 $\pm$ 0.01 & 14.91 $\pm$ 0.20 \\
& & KLDiv  & 74.29 $\pm$ 0.35 & 175.21 $\pm$ 19.17 & 74.65 $\pm$ 0.16 & 10.23 $\pm$ 0.15 \\
& & MMD    & 74.19 $\pm$ 0.11 & 215.80 $\pm$ 15.32 & 75.20 $\pm$ 0.15 & 11.33 $\pm$ 0.03 \\
\cmidrule(lr){2-7}
& \multirow{5}{*}{One-shot}
& $L_2$ Norm & 74.49 $\pm$ 0.49 & 311.67 $\pm$ 9.38 & 74.99 $\pm$ 0.49 & 10.43 $\pm$ 0.16 \\
& & CosSim   & 74.31 $\pm$ 0.56 & 215.66 $\pm$ 0.35 & 73.75 $\pm$ 0.20 & 14.10 $\pm$ 0.01 \\
& & CSDiv    & 74.04 $\pm$ 0.19 & 306.54 $\pm$ 4.06 & 72.65 $\pm$ 0.33 & 14.90 $\pm$ 0.03 \\
& & KLDiv    & \textbf{74.50 $\pm$ 0.56} & 269.10 $\pm$ 3.13 & 75.06 $\pm$ 0.18 & 9.97 $\pm$ 0.04 \\
& & MMD      & 74.32 $\pm$ 0.20 & 252.93 $\pm$ 1.38 & 74.92 $\pm$ 0.23 & 11.46 $\pm$ 0.08 \\

\bottomrule
\end{tabular}%
}
\end{table*}

\paragraph{Layer-wise adaptive sparsification and unbiased quantization with \rneighteen{} on \cifar{}.}
We use \AlgName{} with layer-wise adaptive sparsification and unbiased quantization when training \rneighteen{} on \cifar{}. To obtain the results in \cref{tab:cifar_rn18_topk_qsgd_results}, we compress gradients but communicate reconstructed (full-precision) tensors, meaning the compression ratio does not affect timing gains, only accuracy recovery. We therefore omit timing results in \cref{tab:cifar_rn18_topk_qsgd_results} and focus solely on accuracy recovery and obtained compression ratio. With CS divergence and MMD on activations for sparsification, we use default kernel bandwidths (Appendix~\ref{app:experiment_details}). For KL divergence, the error measure values were often too small and insensitive to compression configurations, so we rescale them to obtain more outspread error values. For sparsification with gradient-space KL divergence, we normalize $\mathbf{G}$ and $\mathbf{\tilde{G}}$ by $\max(\mathrm{std}(\mathbf{G}), \mathrm{std}(\mathbf{\tilde{G}}))$. For unbiased quantization, we apply the same normalization scheme for KL divergence in both gradient and activation space, and additionally scale up gradient norms for activation-space MMD, KL, and CS divergence. Timing results are omitted here, since we only simulate compression and do not evaluate timing gains from the compression.

For sparsification, most cyclic variants more than double the gradient $L_2$ norm baseline \textit{compression ratio} and substantially outperform uniform sparsification, while keeping top-1 \textit{accuracy} within about $0.5$ percentage points of the uniform baseline. One-shot variants typically push compression even further, often well beyond the gradient $L_2$ norm baseline, while maintaining accuracy essentially on par with baselines. For unbiased quantization, the achievable compression range is smaller, but most adaptive variants still improve the \textit{compression ratio} over uniform and gradient $L_2$ norm baselines, with accuracy that is generally close to the best baselines. Across sparsification and quantization, as with low-rank approximation, \AlgName{} finds higher-compression configurations at near-baseline accuracy, demonstrating its effectiveness as a general layer-wise adaptive compression framework.

\begin{table*}[ht]
\centering
\caption{Results for \AlgName{} with error propagation-aware compression profile selection, training \rneighteen{} on \cifar{} with low-rank approximation, using the 4$\times$4 GH200 GPU setup. All values are obtained from 3 runs except the baseline (1 run).}
\label{tab:compounding_error_results}
\begin{tabular}{lccc}
\toprule
Method & \makecell{Compounding\\error-aware} & Val. acc. (\%) $\uparrow$ & Comp. rate $\uparrow$ \\
\midrule
Cyclic \AlgNameGrad{} $L_2$ Norm (baseline) & $\times$ & 74.13 & 108.12 \\
\midrule
\multirow{2}{*}{Cyclic \AlgNameAct{} $L_2$ Norm}
& $\times$ & 74.51 $\pm$ 0.41 & 116.25 $\pm$ 3.37 \\
& $\checkmark$ & 74.24 $\pm$ 0.25 & 114.51 $\pm$ 5.41 \\
\midrule
\multirow{2}{*}{Cyclic \AlgNameAct{} CSDiv}
& $\times$ & 73.85 $\pm$ 0.47 & 126.17 $\pm$ 3.71 \\
& $\checkmark$ & 74.28 $\pm$ 0.15 & 121.26 $\pm$ 1.77 \\
\midrule
\multirow{2}{*}{One-shot \AlgNameAct{} $L_2$ Norm}
& $\times$ & \textbf{74.85 $\pm$ 0.14} & 90.79 $\pm$ 4.23 \\
& $\checkmark$ & 73.98 $\pm$ 0.49 & 90.25 $\pm$ 4.85 \\
\midrule
\multirow{2}{*}{One-shot \AlgNameAct{} CSDiv}
& $\times$ & 74.17 $\pm$ 0.30 & 93.81 $\pm$ 4.81 \\
& $\checkmark$ & 74.26 $\pm$ 0.33 & 84.52 $\pm$ 1.79 \\
\bottomrule
\end{tabular}
\end{table*}

\paragraph{Error propagation-aware variant of \AlgName{}.} We provide results from running a selection of \AlgName{} methods on \rneighteen{}/\cifar{} with low-rank approximation, using the error-propagation aware version of \AlgName{}. We do not observe consistent significant changes between all compounding error-aware and non-aware variants. Since this variant entails some more computational complexity and memory cost than the non-propagation-aware variant (from storing a copy of each layer during simulated uniform compression, and one more forward pass to obtain activations), we find it more beneficial to use the original \AlgName{} variant, as we do in other experiments.

\begin{table}[ht]
\centering
\caption{No-compression results for all models and datasets.}
\label{tab:no_comp_baselines}
\resizebox{\columnwidth}{!}{%
\begin{tabular}{lccccc}
\toprule
Model / Dataset &
\makecell{Top-1\\Acc. $\uparrow$} &
\makecell{Top-5\\Acc. $\uparrow$} &
\makecell{Perplexity\\$\downarrow$} &
\makecell{Total\\Time (s) $\downarrow$} \\
\midrule
\rneighteen{} / \cifar{}   & 76.03 $\pm$ 0.18 & --- & --- & 2291 $\pm$ 13 \\
\rnfifty{} / \imagenet{}   & 76.26 $\pm$ 0.19 & 92.85 $\pm$ 0.21 & --- & 21403 $\pm$ 21 \\
\txl{} / \wikitext{}       & --- & --- & 27.32 $\pm$ 0.03 & 58234 $\pm$ 2634 \\
\bottomrule
\end{tabular}%
}
\end{table}

\subsection{Computation and memory overhead}

\paragraph{Timing breakdown.}
We measure profile selection overhead as a fraction of total training wall-clock time, separating error-table construction from the dynamic programming solver. Tables~\ref{tab:overhead-error} and~\ref{tab:overhead-dp} report both, contrasting once per epoch cyclic profile selection with one-shot selection. 

The DP solver contributes well under 1\% of total training time in every setting. Error-table construction is the dominant cost, and activation-based measures roughly double it relative to the gradient-$L_2$ baseline in the cyclic regime, reflecting the additional simulated SGD step and forward pass per candidate configuration. \psgd{}'s error-table cost is consistently higher than that of top-$k$ and QSGD because each candidate rank requires several power iterations and a full low-rank reconstruction, whereas top-$k$ and QSGD evaluate each candidate with a single sort or quantize/dequantize. Costs are markedly higher on ResNet-18/CIFAR-100 than on ResNet-50/ImageNet, as the smaller per-step training cost on CIFAR-100 amplifies the fraction attributable to fixed-cost periodic work. These overheads remain in the same regime as those reported by \citet[Table~1]{alimohammadi2022greco}. 

One-shot profile selection eliminates this overhead almost entirely. Across all compressors and measures, error-table cost drops by roughly two orders of magnitude, bringing activation-based variants below the cost of cyclic gradient-$L_2$ profile selection despite the richer error measurement.

\begin{table}[h]
\centering
\caption{Error-table construction time as a percentage of total
training wall-clock time on ResNet-18/CIFAR-100. Reported as
cycle / one-shot. Numbers are from a single representative run per configuration.}
\label{tab:overhead-error}
\begin{tabular}{lccc}
\toprule
Compressor & Gradient $L_2$ & Activation CSDiv & Activation CosSim \\
\midrule
PowerSGD  & 4.81\% / 0.02\%  & 8.10\% / 0.03\%   & 6.80\% / 0.03\% \\
top-$k$   & 0.18\% / $<$0.01\% & 1.15\% / 0.01\% & 0.74\% / 0.01\% \\
QSGD      & 0.49\% / $<$0.01\% & 2.78\% / 0.02\% & 1.30\% / 0.01\% \\
\bottomrule
\end{tabular}
\end{table}

\begin{table}[h]
\centering
\caption{DP solver time as a percentage of total training wall-clock
time, for PowerSGD profile selection. Reported as cycle / one-shot. Numbers are from a single representative run per configuration.}
\label{tab:overhead-dp}
\begin{tabular}{lccc}
\toprule
Setup & Gradient $L_2$ & Activation CSDiv & Activation CosSim \\
\midrule
ResNet-18/CIFAR-100 & 0.84\% / $<$0.01\%  & 0.77\% / $<$0.01\% & 0.79\% / $<$0.01\% \\
ResNet-50/ImageNet  & 0.02\% / $<$0.01\% & 0.02\% / $<$0.01\% & 0.02\% / $<$0.01\% \\
\bottomrule
\end{tabular}
\end{table}

\paragraph{Memory cost.}

Let $d$ be the number of model parameters, and for a tensor $\mathbf{A}$ let $|\mathbf{A}|$ denote its number of elements. In particular, $|\mathbf{A}_{\ell-1}|$ and $|\mathbf{A}_\ell|$ are the sizes of the input and output of layer $\ell$ for the minibatch $\mathcal{B}$ defined in \cref{sec:methods}.

Throughout training, every worker holds an $O(d)$ error-feedback buffer when the compressor is biased. Uniform compression and the cyclic gradient $L_2$ norm baselines hold the same buffer, so \AlgName{} adds nothing here. Additional memory is needed only around profile selection, and only on the one worker that performs it. For the gradient $L_2$ norm baseline and \AlgNameGrad{}, this is $O(d)$, while for \AlgNameAct{} it is $O\big(d + \sum_{\ell=1}^{L} |\mathbf{A}_{\ell-1}|\big)$. The first term is the accumulated gradient and, for \AlgName{}, the parameter snapshot taken at the start of the accumulation window, which is used to calculate the simulated updates. The second term is the cache of layer inputs $\mathbf{A}_{\ell-1}$ for all layers. The cache is the main difference in terms of memory usage between \AlgNameGrad{} and \AlgNameAct{}. It scales with the layer input sizes $|\mathbf{A}_{\ell-1}|$, which grow linearly with $|\mathcal{B}|$, rather than with $d$. The profiling minibatch size, the number of samples used during the simulated forward pass, defaults to the full local training batch and can be reduced to a subset to control memory.

These buffers are allocated at the start of the gradient-accumulation window before a selection, and released once the error table is built. One-shot selection therefore uses them once, after warm-up, while cyclic selection uses them once per cycle. The cost does not grow with the number of workers, because the buffers reside on one worker and cover only its local batch. It also does not grow with the number of candidate configurations $|\mathcal{C}|$, since \cref{alg:activation_profiling} evaluates one layer-configuration pair at a time and keeps only its scalar error $\mathbf{E}_{\ell,c}$.

We have run an ablation on \txl{}/\psgd{} where we read out the used memory for the no-compression, uniform, and gradient $L_2$ norm baselines, one \AlgNameGrad{} method, and one \AlgNameAct{} method, at up to 4 steps: 1) warm-up, 2) initial gradient accumulation, 3) profile selection, and 4) a few iterations of compressed training. No-compression training only trains normally (as in warm-up), and uniform compression skips steps 2 and 3. We ran warm-up for 100 iterations, gradient accumulation for 10 iterations with profile selection directly afterwards (as described in Appendix~\ref{app:experiment_details}), and compressed training for 40 iterations. The results are presented in~\cref{tab:txl_psgd_memory_head} and~\cref{tab:txl_psgd_memory_others}, one for the head GPU where gradient accumulation and profile selection occurs, and one for the maximum value from all the other GPUs.

\begin{table*}[t]
\centering
\caption{\txl{} low-rank approximation: peak GPU memory occupied by tensors (GB) per training step, head GPU.
Grad.\ acc.: gradient accumulation. Profile sel.: profile selection. Compressed: compressed training.}
\label{tab:txl_psgd_memory_head}
\begin{tabular}{lllcccc}
\toprule
& Selection & Error measure & Warm-up & Grad.\ acc. & Profile sel. & Compressed \\
\midrule
\multirow{3}{*}{Baseline} & \multirow{2}{*}{---} & No compression & 7.57 & --- & --- & --- \\
 &  & Uniform & 7.57 & --- & --- & 9.46 \\
 & Cyclic & $L_2$ Norm & 7.57 & 10.99 & 11.21 & 9.43 \\
\midrule
\AlgNameAct{} & Cyclic & CosSim & 7.57 & 11.80 & 13.68 & 9.43 \\
\midrule
\AlgNameGrad{} & Cyclic & CosSim & 7.57 & 10.99 & 12.31 & 9.43 \\
\bottomrule
\end{tabular}
\end{table*}

\begin{table*}[t]
\centering
\caption{\txl{} low-rank approximation: peak GPU memory occupied by tensors (GB) per training step, maximum over the other GPUs.
Grad.\ acc.: gradient accumulation. Profile sel.: profile selection. Compressed: compressed training.}
\label{tab:txl_psgd_memory_others}
\begin{tabular}{lllcccc}
\toprule
& Selection & Error measure & Warm-up & Grad.\ acc. & Profile sel. & Compressed \\
\midrule
\multirow{3}{*}{Baseline} & \multirow{2}{*}{---} & No compression & 7.57 & --- & --- & --- \\
 &  & Uniform & 7.57 & --- & --- & 9.46 \\
 & Cyclic & $L_2$ Norm & 7.57 & 9.46 & 9.46 & 9.43 \\
\midrule
\AlgNameAct{} & Cyclic & CosSim & 7.57 & 9.46 & 9.46 & 9.43 \\
\midrule
\AlgNameGrad{} & Cyclic & CosSim & 7.57 & 9.46 & 9.46 & 9.43 \\
\bottomrule
\end{tabular}
\end{table*}

On all GPUs, we observe a $\sim$2GB increase in used memory between compressed and uncompressed training for all methods. The non-head GPUs stay at this level for all tested compression methods. During the gradient accumulation window on the head GPU, both the gradient $L_2$ norm baseline and the measured \AlgNameGrad{} variant increase memory usage by an additional $\sim$1.6GB on top of that, while the \AlgNameAct{} variant increases by $\sim$2.4GB. This discrepancy can be attributed to the size of the additional cached input for \AlgNameAct{} which is stored at the start of this window. We can thus estimate its memory size to be at $\sim$800MB for our batch size and setup. From the gradient accumulation window, the gradient $L_2$ norm baseline uses only another $\sim$200MB for profile selection, while the \AlgNameGrad{} variant adds $\sim$1.3GB, and the \AlgNameAct{} variant adds $\sim$1.9GB. The difference between \AlgNameAct{} and \AlgNameGrad{} during profile selection is about 600MB, which we attribute to the simulated update of the largest layer of \txl{}.

\subsection{Hyperparameters and configuration details}
\label{app:experiment_details}

For both ResNet-18/CIFAR-100 and ResNet-50/ImageNet we follow the training recipes used by \citet[Section 5.1, Appendix B, Appendix C]{alimohammadi2022greco}, with hyperparameters matching those in their published codebase. Their ResNet-18/CIFAR-100 setup builds on the PowerSGD reference codebase~\citep{vogels2019powersgd}, while their ResNet-50/ImageNet recipe is adapted from the NVIDIA Training Examples benchmark PyTorch reference~\citep{nvidia2020dle}. We use the same data augmentation pipelines as~\citet{alimohammadi2022greco}, detailed
below. The full hyperparameter listings are given in Tables~\ref{tab:hp-rn18} and~\ref{tab:hp-rn50}.

\begin{table}[h]
\centering
\caption{Training hyperparameters for ResNet-18/CIFAR-100.}
\label{tab:hp-rn18}
\begin{tabular}{ll}
\toprule
Parameter & Value \\
\midrule
Number of workers   & 16 \\
Optimizer           & SGD with momentum \\
Global batch size   & 256 \\
Momentum            & 0.9 \\
Base LR             & 0.1 \\
LR schedule         & Step decay by $\times 0.2$ at epochs 60, 120, 160 \\
Epochs              & 200 \\
Weight decay        & $10^{-4}$ \\
\bottomrule
\end{tabular}
\end{table}

For CIFAR-100 we apply standard data augmentation: a $32 \times 32$
random crop with 4-pixel zero padding, followed by a random horizontal
flip. Each channel is normalized using the
per-channel mean $(0.5071, 0.4865, 0.4409)$ and standard deviation
$(0.2673, 0.2564, 0.2762)$ computed on the CIFAR-100 training set.

\begin{table}[h]
\centering
\caption{Training hyperparameters for ResNet-50/ImageNet.}
\label{tab:hp-rn50}
\begin{tabular}{ll}
\toprule
Parameter & Value \\
\midrule
Number of workers   & 16 \\
Optimizer           & SGD with momentum \\
Global batch size   & 4096 \\
Momentum            & 0.875 \\
LR warmup           & Linear for 8 epochs, starting from 0.256 \\
LR schedule         & Cosine \\
Epochs              & 90 \\
Weight decay        & $1/32768$ \\
Label smoothing     & 0.1 \\
\bottomrule
\end{tabular}
\end{table}

For ImageNet we use the standard ResNet-50 augmentation pipeline:
a random resized crop to $224 \times 224$ with scale range
$[0.08, 1.0]$, followed by a
random horizontal flip. Each channel is normalized using the standard
ImageNet means $(0.485, 0.456, 0.406)$ and standard deviations
$(0.229, 0.224, 0.225)$.

For \rneighteen{} on \cifar{}, the warm-up time before gradients are accumulated for compression error estimation includes 10 iterations of uncompressed training, then uniform compression with the default compression configuration until the first adjustment. We chose this to be lower than the convention of following the LR warmup schedule~\citep{alimohammadi2022greco} as we observed that both options converged similarly in this setup, meaning we could spend fewer iterations at no compression without sacrificing accuracy recovery. For \rnfifty{} on \imagenet{}, the compression warm-up is aligned with the linear LR warm-up of 8 epochs, following the convention of beginning compression once the optimizer has reached its base learning rate.

\paragraph{Transformer-XL on WikiText-103.}
For \txl{} on \wikitext{} we likewise follow the training recipe of
\citet{alimohammadi2022greco}, trained in FP32 with hyperparameters matching their
published codebase with the exceptions of 16 workers instead of 8 and 15,000 total steps instead of 40,000, as listed in Table~\ref{tab:hp-txl}, and use the same pre-processing tools and tokenizers~\citep{nvidia2020dle}. We report test perplexity
after the last training step.

\begin{table}[h]
\centering
\caption{Training hyperparameters for Transformer-XL/WikiText-103.}
\label{tab:hp-txl}
\begin{tabular}{ll}
\toprule
Parameter & Value \\
\midrule
Number of workers   & 16 \\
Optimizer           & LAMB \\
Global batch size   & 256 \\
LR warmup           & Linear for 1000 steps \\
LR schedule         & Cosine to $10^{-3}$ \\
Training steps      & 15{,}000 \\
Weight decay        & 0 \\
\bottomrule
\end{tabular}
\end{table}

The compression warm-up is aligned with the LR warm-up of 1000 iterations, after which the first profile is selected once 10 gradients have been accumulated. Cyclic variants, including the gradient $L_2$ norm baseline, re-select the profile every 5000 iterations. For activation-based measures, the cached input to each layer is capped at 1024 tokens, and the KDE-based measures (CS divergence, MMD) subsample to at most 4096 rows before forming kernel matrices, using the same rows for the original and compressed activations.

In our experiments, once all compression errors are calculated but before the dynamic programming, we rescale the compression error matrix ($\mathbf{E}$ in \cref{alg:activation_profiling}) with min-max normalization:
\begin{equation*}
    \mathbf{E}_{i,j}^\mathrm{norm} = \frac{\mathbf{E}_{i,j} - \mathrm{min}(\mathbf{E})}{\mathrm{max}(\mathbf{E}) - \mathrm{min}(\mathbf{E})}
\end{equation*}
for each element $\mathbf{E}_{i,j}$ in $\mathbf{E}$. We do this for numerical stability, and for spreading out error estimates on a common scale. In our reported results, we apply normalization on our methods, and not for the gradient $L_2$ norm baselines as it is not part of the original \lgreco{} algorithm~\citep{alimohammadi2022greco}. We also tested the gradient $L_2$ norm baseline on \rneighteen{} and no significant effect from applying the error table normalization (see~\cref{tab:minmax_norm_ablation}).

\begin{table}[h]
\centering
\caption{Effect of min-max normalization on \AlgName{} with low-rank approximation (\psgd{}) training \rneighteen{} on \cifar{}, with the 4$\times$4 GH200 GPU setup.}
\label{tab:minmax_norm_ablation}
\begin{tabular}{lccc}
\toprule
& Val. acc. $\uparrow$ & Comp. ratio $\uparrow$ & Total time (s) $\downarrow$ \\
\midrule
Without min-max (baseline) & 73.93 & 109.04 & 10043 \\
With min-max (normalized)  & 74.38 & 107.94 & 10050 \\
\bottomrule
\end{tabular}
\end{table}

For convolutional layers, the simulated forward pass uses each layer's actual stride, padding, dilation, and grouping, recorded at hook registration time and reused via \texttt{F.conv2d}.

For low-rank approximation and unbiased quantization, we use the parameter ranges of \citet{alimohammadi2022greco}. For layer-wise top-$k$ sparsification, we restrict to the following subset of parameter values as our parameter range in ResNet experiments: $\{0.001, 0.005, 0.01, 0.05, 0.1\}$. For \txl{}, we expand the parameter range to $\mathcal{C} = \{0.0001, 0.0005, 0.001, 0.005, 0.01, 0.05, 0.1, 0.5, 1\}$

For KDE-based measures (CS divergence, MMD), unless otherwise stated for specific experiments, we set the kernel bandwidth $\sigma$ via the median heuristic~\citep{gretton2012kerneltwosampletest}. Otherwise, we use default kernel bandwidths as follows. For CS divergence, we have set it to $\sigma = 10$. For default MMD, we use the following bandwidths with an RBF kernel: $\{10, 15, 20, 50\}$. For median pairwise distance-adjusted MMD, we use the following multipliers for bandwidths: $\{0.25, 0.5, 1.0, 2.0, 4.0\}$.

\paragraph{Hardware details.}  
Experiments on \cifar{} and \imagenet{} have been run on 4 nodes of 4 Nvidia L4 GPUs each, using NCCL. Measured inter-GPU and inter-node bandwidth is 36 Gbps with \verb|nccl-tests|, higher than the 13–16 Gbps (inter-GPU) and 10 Gbps (inter-node) reported by \citet{alimohammadi2022greco}, so communication is less of a bottleneck for models of this size, and timing gains from compression are expected to be smaller. For much larger models, where the gradient element count increases with the parameter count, communication dominates the step time and the gains grow accordingly. Their setup uses Nvidia RTX 3090 GPUs (35 FP32 TFLOPS) vs.\ 30 FP32 TFLOPS for L4, making computation relatively more expensive in this setup. Experiments with Transformer-XL on WikiText-103 have been run on 4 nodes with 4 Nvidia GH200 GPUs each, also using NCCL. Measured intra-node bandwidth is 1480 Gbps, while inter-node bandwidth is only 5.4 Gbps. In this setup, inter-node communication is more of a bottleneck and timing gains from compression are more pronounced. Their RTX 3090 GPUs are also slower than the GH200 (67 FP32 TFLOPS), making computation relatively cheaper in this setup.

\end{document}